\documentclass[10pt,twocolumn,letterpaper]{article}

\usepackage[pagenumbers]{cvpr}

\usepackage[table]{xcolor}
\usepackage[dvipsnames]{xcolor}
\usepackage{makecell}
\usepackage{float}
\usepackage{booktabs}
\usepackage{multirow}
\usepackage{natbib}
\usepackage{enumitem}

\usepackage{amsmath}
\usepackage{amssymb}
\usepackage{amsthm}

\theoremstyle{definition}
\newtheorem{proposition}{Proposition}

\definecolor{patchgreen}{RGB}{220,239,214}
\newcommand{\improved}[1]{\cellcolor{patchgreen}#1}

\definecolor{cvprblue}{rgb}{0.21,0.49,0.74}
\usepackage[pagebackref,breaklinks,colorlinks,allcolors=cvprblue]{hyperref}

\def\confName{CVPR}
\def\confYear{2027}

\title{Mosaic: Improving Out-of-Distribution Detection in Vision Transformers with Patch Representations}

\author{
Md Tawheedul Islam Bhuian \quad Md Farhan Shadiq \quad Rahim Hossain \quad Kyoung-Don Kang \\
State University of New York at Binghamton\\
{\tt\small \{mislambhuian, mshadiq, rhossain, kang\}@binghamton.edu}
}

\newcommand{\ours}{Mosaic\xspace}

\begin{document}
\maketitle
\begin{abstract}
Out-of-distribution (OOD) detection is critical for reliable deployment of vision models in safety-sensitive applications. Existing post-hoc OOD detectors primarily rely on global representations from the penultimate layer, potentially missing distributional information retained in patch tokens. We first examine this gap using class-conditional Mahalanobis distances and find that global and patch representations detect partly different OOD samples at matched in-distribution acceptance. Motivated by this, we introduce \ours, a post-hoc OOD detector that aggregates patch-token representations into an image descriptor, models its class-conditional geometry separately, and combines Mahalanobis distances computed in global and patch feature spaces, without modifying the pretrained backbone. Extensive experiments across vision transformer architectures and pretraining objectives show that \ours consistently improves OOD detection, reducing average FPR95 by 4.84 and 4.86 percentage points over the global-feature baseline under class-balanced and long-tailed calibration, respectively. 
\end{abstract}
    
\section{Introduction}
\label{sec:intro}

Deep neural networks can produce confident predictions on inputs that differ substantially from their training distribution~\citep{hendrycks2017baseline}. Detecting such out-of-distribution (OOD) inputs is important for reliable deployment, particularly in safety-critical applications such as medical diagnosis and autonomous driving~\citep{yang2024generalized,lu2025out}. Post-hoc OOD detectors address this problem using pretrained models without modifying their parameters or requiring OOD examples. Their effectiveness therefore depends on whether the available representations retain information that distinguishes in-distribution (ID) from OOD inputs.

Most feature-based OOD detectors rely on a global image representation. For example, Mahalanobis detection measures the distance from an input feature to the nearest ID class distribution~\citep{lee2018simple}, while Mahalanobis++ applies feature normalization before estimating these distributions~\citep{mueller2025mahalanobisPP}. However, a representation optimized for image classification need not retain features useful for OOD detection. An OOD input may appear close to an ID class in global feature space even when its patch features exhibit atypical patterns of ID. This raises a specific question: \emph{Can class-conditional evidence from patch representations detect OOD inputs that global features miss?} 

\begin{figure}[t]
    \centering
    \includegraphics[width=\columnwidth]{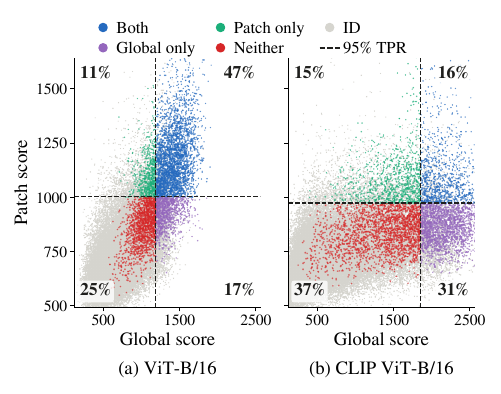}
    \caption{\textbf{Patch and global features provide complementary OOD evidence.} Using ImageNet-1K as ID and NINCO as OOD, the axes show squared Mahalanobis distances (higher indicates greater OOD evidence). Solid lines mark thresholds, which are calibrated separately to accept 95\% of ID validation images (\textcolor{gray}{gray}). OOD detections are patch-only (\textcolor{green!50!black}{green}), global-only (\textcolor{purple!50!black}{purple}), both (\textcolor{blue}{blue}), or neither (\textcolor{red}{red}). Percentages are relative to all NINCO images.}
    \label{fig:patch_complements_ninco}
\end{figure}

Vision Transformers (ViTs)~\citep{dosovitskiy2020image} represent images as sequences of patch tokens. Self-attention contextualizes each token while retaining its association with a spatial region~\citep{raghu2021vision}. Previous analyses have identified class-relevant information in patch tokens~\citep{raghu2021vision,joseph2025prisma}, including cases in which individual tokens detect the correct class despite an incorrect prediction using global representation~\citep{vilas2023analyzing}. Although classification performance does not translate to detecting distribution shifts, these findings motivate studying patch features for OOD detection. 

Figure~\ref{fig:patch_complements_ninco} directly compares global and pooled-patch Mahalanobis distances. With separate thresholds set to accept 95\% of ID validation images, each branch detects NINCO OOD images missed by the other. Figures~\ref{fig:patch_fpr_grid_in1k_vitb16}--\ref{fig:patch_fpr_grid_inlt_vitb16} in Appendix~\ref{sec:addresults} extend the comparison. These establish \emph{complementary OOD detection}. Together, they motivate a detector that combines global and patch evidence rather than replacing global features with patch features.

We introduce \ours{}, a post-hoc detector that improves OOD evidence through \emph{class-conditional geometry of an aggregated patch descriptor}. We apply channel-wise max pooling to final layer-normalized patch tokens. Unlike spatial averaging, max pooling retains a strong response even when it occurs in only a few patches. Different from per-position anomaly scoring or local concept matching, this yields a single image-level descriptor from patch representations and models its distribution independently for each ID class. The representation removes explicit spatial correspondence to complement the global feature rather than to localize anomalies.

For both global and patch descriptors, \ours{} applies $\ell_2$ normalization and fits class means with a regularized covariance shared across ID classes. Their negative minimum Mahalanobis distances are summed without any weights. This allows each descriptor to select its nearest class independently. Consequently, our contribution is not proposing a distance metric or pooling in isolation, but \emph{unifies complementary global and aggregated-patch class-conditional evidence} into a single post-hoc detector.

\noindent\textbf{Contributions.}
\begin{itemize}[leftmargin=*, labelindent=0pt, itemindent=0pt]
    \item We establish that class-conditional patch and global feature distances make complementary OOD detection decisions at matched ID acceptance, and characterize the patch evidence spatially and geometrically (Figure~\ref{fig:patch_complements_ninco}; Section~\ref{sec:patch_analysis}).
    
    \item We propose \ours{}, which models a patch descriptor with class-conditional Mahalanobis scoring alongside the global representation. It requires no backbone updates, OOD calibration samples, or learned fusion weights (Section~\ref{sec:method}).
    
    \item Combining global and patch-level evidence improves several distance-based detectors (Tables~\ref{tab:patch_complementarity_across_maha_variants} and~\ref{tab:patch_complementarity_across_maha_variants_lt}). Across 50 vision transformer checkpoints, \ours{} lowers the five-dataset mean FPR95 over global Mahalanobis++ by 4.84 and 4.86 percentage points under class-balanced and long-tailed calibration (Section~\ref{sec:exp}).

\end{itemize}

\section{Related Work}
\label{sec:related_work}

OOD detection methods broadly include training-based and
training-free approaches~\citep{yang2024generalized}.
Training-based methods improve OOD discrimination through
outlier synthesis~\citep{tao2023non},
prototype learning~\citep{lu2024learning}, or feature
normalization~\citep{regmi2024t2fnorm,Haas2023ExploringSH}.
We focus on post-hoc detection, which uses a frozen
pretrained backbone without additional training or OOD
examples.

\textbf{Output- and Activation-Based Methods.}
MSP~\citep{hendrycks2017baseline},
MaxLogits and KL-Matching~\citep{hendrycks2022scaling},
and ODIN~\citep{liang2018enhancing} derive ID confidence
from classifier outputs.
Energy~\citep{liu2020energy} uses log-sum-exp scoring,
while GEN~\citep{liu2023gen} uses generalized entropy.
Activation-based methods modify or assess feature
responses: ReAct~\citep{sun2021react} clips large
activations; ASH~\citep{djurisic2023extremely}
prunes and rescales activations;
SCALE~\citep{xu2024scaling} and
AdaSCALE~\citep{regmi2026adascale} extend activation
rescaling; and CEA~\citep{azizmalayeri2024extreme}
measures extreme activations.
ViM~\citep{wang2022vim} incorporates residuals outside
an ID principal subspace, while KPCA~\citep{fang2024kpcaood} uses kernel-space
residuals. NNGuide~\citep{park2023nearest} adjusts
energy scores using nearest-neighbor similarity.

\textbf{Feature-Based and Geometric Methods.}
KNN~\citep{sun2022knn} measures distances to normalized
ID features while fDBD~\citep{liu2024fast} normalizes by the deviation from the training-feature mean. Mahalanobis detection~\citep{lee2018simple}
models class-conditional features with a tied covariance,
while Relative Mahalanobis~\citep{ren2021simple}
subtracts a class-agnostic distance.
Mahalanobis++~\citep{mueller2025mahalanobisPP}
applies $\ell_2$ normalization, and radially scaled
Mahalanobis~\citep{janiak2025geometry} adjusts feature
norms using ID geometry.
MahaVar~\citep{kim2026mahavarooddetectionclasswise}
incorporates variation across class-wise distances.
X-Mahalanobis~\citep{xmahalanobis2025} aggregates global features across multiple layers using variance weighting. NECO~\citep{neco2024} and NCI~\citep{liu2025detecting} apply neural-collapse subspace and feature--classifier alignment, respectively. 

\textbf{Spatial Statistics and Local Evidence.}
Gram-based detection~\citep{SastryOore2020} measures
deviations in feature correlations across layers.
For industrial anomaly detection,
PaDiM~\citep{defard2021padim} fits spatially indexed
Gaussian models of CNN features, while
PatchCore~\citep{RothEtAl2022} compares local features
against a memory bank of nominal patches.
Global--local OOD scoring has also been explored.
GL-MCM~\citep{miyai2025glmcm} also combines global and local evidence by
visual--text concept matching with vision--language model whose patch features are aligned with text. CoOD~\citep{liu2026cood} decomposes images into components to assess local appearance shifts and compositional inconsistencies.

\textbf{Positioning Relative to Prior Work.} \ours differs in both representation and score formulation. Rather than scoring individual spatial positions, local concept matches, or compositions, it models the \emph{class-conditional covariance geometry} of an aggregated patch descriptor and combines its Mahalanobis evidence with the global representation. Unlike multilayer methods, \ours uses global and patch features from the penultimate layer.
\section{Method}
\label{sec:method}

\begin{figure}[t]
\centering
\includegraphics[width=\linewidth]{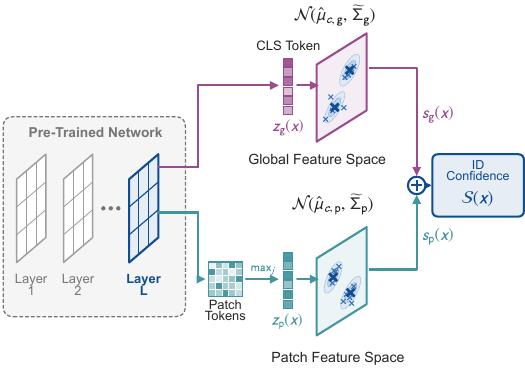}
\caption{\textbf{Overview of \ours.} A frozen backbone provides a global descriptor and patch tokens, which are channel-wise aggregated to form patch descriptor. Each descriptor is normalized and modeled using its own class means and tied covariance estimated from ID data. The branches independently select their nearest ID classes; their distances are summed to give ID confidence.}
\label{fig:patchmaha-overview}
\end{figure}

\textbf{Preliminaries.} Let the calibration set $\mathcal{D}=\{(x_i,y_i)\}_{i=1}^{N}$ contain
$N$ number of ID samples from $C$ classes, with $y_i\in\{1,\ldots,C\}$, and
$N_c$ is the number of samples in class $c$. We consider a pre-trained Vision Transformer (ViT) backbone \(\mathcal F=g\circ h\), where \(h\) denotes the feature extractor and \(g\) denotes the classification head.

Given an input image \(x\), the ViT partitions it into \(M\) non-overlapping patches and processes their embeddings, together with a global token for classification. The feature extractor produces a sequence of \(d\)-dimensional token representations,
\[
h(x)=[\mathbf Z_{\mathrm p}(x);\mathbf z_{\mathrm g}(x)]
\in\mathbb R^{(M+1)\times d},
\]
where \(\mathbf z_{\mathrm g}(x)\in\mathbb R^d\) denotes global embedding, representing global information. It is obtained from the classification token (e.g., ViT and DeiT) or by globally averaging patch tokens (e.g., SwinT, BEiT), depending on the architecture. \(\mathbf Z_{\mathrm p}(x)=[\mathbf z_{\mathrm p}^{(1)}(x);\ldots;\mathbf z_{\mathrm p}^{(M)}(x)]\in\mathbb R^{M\times d}\) denotes the collection of patch-token embeddings.
Throughout this paper, the subscripts \(\mathrm g\) and \(\mathrm p\) refer to global and patch representations, respectively.

\subsection{Global and Patch Representations}
\label{sec:patch_representation}

The global representation $f_{\mathrm g}(x)\in\mathbb R^{d}$ forms the
input feature vector for the classification head. 
For the patch representation, let $p_j(x)\in\mathbb R^d$ denote the
$j$-th layer-normalized patch embedding from the penultimate layer,
for $j=1,\ldots,M$. We exclude classification and other prefix tokens.
We form a compact patch descriptor by taking the maximum in each
feature dimension:
\begin{equation}
    \label{eq:patch_max_pool}
    f_{\mathrm p}(x)
    =\bigl[\max_{1\le j\le M}p_{j,k}(x)\bigr]_{k=1}^{d}
    \in\mathbb R^d.
\end{equation}

Max pooling retains the strongest response in each channel even if it
occurs at only one token. Increasing that response by $\delta>0$, with
all other responses fixed, raises the corresponding coordinate of
$f_{\mathrm p}(x)$ by $\delta$ and the channel mean by $\delta/M$
(Appendix~\ref{app:max-pooling}).

Finally, we $\ell_2$-normalize the representations:
\begin{equation}
    z_b(x)=\frac{f_b(x)}{\|f_b(x)\|_2},
    \qquad b\in\{\mathrm g,\mathrm p\},
    \label{eq:descriptor_normalization}
\end{equation}
where $z_{\mathrm g}(x)$ and $z_{\mathrm p}(x)$ are the normalized global
and patch descriptors. 

\subsection{Class-Conditional Mahalanobis Scoring}
\label{sec:mahalanobis_scoring}

For each representation $b\in\{\mathrm g,\mathrm p\}$, we estimate the class mean $\hat{\mu}_{c,b}$ for each ID class $c$ and a tied covariance matrix $\hat{\Sigma}_b$ shared across classes:
\begin{equation}
    \begin{aligned}
        \hat{\mu}_{c,b}
        &= \frac{1}{N_c}\sum_{i:y_i=c} z_b(x_i), \\
        \hat{\Sigma}_b
        &= \frac{1}{N}\sum_{i=1}^{N}
        \bigl(z_b(x_i)-\hat{\mu}_{y_i,b}\bigr)
        \bigl(z_b(x_i)-\hat{\mu}_{y_i,b}\bigr)^\top.
    \end{aligned}
    \label{eq:class_mean_tied_cov}
\end{equation}

The two representations have separate means and covariances. We apply Ledoit--Wolf shrinkage~\citep{ledoit2004well} to analytically well-condition covariance inversion without introducing extra hyperparameters when the empirical estimate is ill-conditioned or rank deficient (e.g., when $N-C<d$). 
We denote the regularized estimate by $\widetilde\Sigma_b$. For a test image, we define $r_{c,b}(x)=z_b(x)-\hat\mu_{c,b}$. 
The ID confidence score for each representation is its negative minimum squared Mahalanobis distance (the higher, the more ID-like):
\begin{equation}
    s_b(x)
    =-\min_{1\le c\le C}
       r_{c,b}(x)^\top\widetilde\Sigma_b^{-1}r_{c,b}(x).
    \label{eq:representation_score}
\end{equation}

For a given global descriptor, the distribution of patch descriptors
can differ between ID and OOD inputs. By the KL chain rule, the joint
OOD-to-ID divergence equals the global divergence plus the conditional
patch divergence averaged over OOD global descriptors
(Proposition~\ref{prop:conditional-information}).

\subsection{Score Aggregation}
\label{sec:score_aggregation}

The two class-conditional distances quantify different aspects of the same image: the global branch measures image-level feature atypicality, while the pooled-patch branch measures atypicality of strong patch responses. Motivated by the complementary detections in Figure~\ref{fig:patch_complements_ninco}, we combine them with uniform fusion:
\begin{equation}
    S(x)=s_g(x)+s_p(x).
    \label{eq:score}
\end{equation}
Each branch independently selects its nearest ID class without requiring both to agree on that class. This rule admits a likelihood interpretation.

In the auxiliary Gaussian model of Proposition~\ref{prop:fusion}, the
branches are independent, each with a uniform class prior and a fixed
covariance shared across classes. The joint log-density of the descriptors
and their class indices equals a constant $K$ minus half the sum of the
two squared Mahalanobis distances. Its maximum is $K+\tfrac12 S(x)$,
attained when each branch selects its own nearest ID class. 

\subsection{Calibration and Inference}
\label{sec:inference}
The pretrained backbone remains frozen, and all detector statistics ({Eq.}~\ref{eq:class_mean_tied_cov}) are estimated from labeled ID data without OOD examples.
\section{Experiments}
\label{sec:exp}

\subsection{Experimental Setup}
\label{sec:exp_setup}

\textbf{Benchmarks.}
Following OpenOOD~\citep{zhang2024openood}, we evaluate detectors calibrated on either class-balanced ImageNet-1K~\citep{russakovsky2015imagenet} or long-tailed ImageNet-LT~\citep{liu2019large}. Our primary benchmarks comprise two near-OOD datasets, SSB-Hard~\citep{vaze2022openset} and NINCO~\citep{bitterwolf2023ninco}, and three far-OOD datasets, iNaturalist~\citep{VanHornetal2018}, Textures~\citep{cimpoi2014describing}, and OpenImage-O~\citep{wang2022vim}. Additional far-OOD evaluations on Places~\citep{huang2021mos}, ImageNet-O~\citep{hendrycks2021nae}, and SUN~\citep{sundatabase} appear in the appendix.

\textbf{Backbones and baselines.}
We evaluate 50 publicly available transformer checkpoints from \texttt{timm}~\citep{rw2019timm}, covering ViT~\citep{dosovitskiy2020image}, DeiT~\citep{pmlr-v139-touvron21a}, BEiT~\citep{bao2022beit}, Swin~\citep{liu2022Swinv2}, and EVA-02~\citep{fang2024eva}, with supervised~\citep{steiner2022how}, self-supervised, and vision--language pretraining~\citep{radford21clip, cherti2023reproducible}.
Our principal baselines are feature-based methods: KNN~\citep{sun2022knn}, Mahalanobis~\citep{lee2018simple}, Mahalanobis++~\citep{mueller2025mahalanobisPP}, Relative Mahalanobis~\citep{ren2021simple}, 
ReAct~\citep{sun2021react}, fDBD~\citep{liu2024fast}, NECO~\citep{neco2024}, NCI~\citep{liu2025detecting}, ViM~\citep{wang2022vim}, NNGuide~\citep{park2023nearest}, and KPCA~\citep{fang2024kpcaood}. Extended comparisons with MSP~\citep{hendrycks2017baseline}, MaxLogits and KL-Matching~\citep{hendrycks2022scaling}, Energy~\citep{liu2020energy}, GEN~\citep{liu2023gen}, ODIN~\citep{liang2018enhancing}, SCALE~\citep{xu2024scaling}, and AdaSCALE~\citep{regmi2026adascale} are reported in the appendix. 
We omit Radially Scaled Mahalanobis~\citep{janiak2025geometry} and MahaVar~\citep{kim2026mahavarooddetectionclasswise} as public implementations are unavailable.
Appendix~\ref{sec:implementation} describes the implementations and baseline configurations.

\textbf{Metrics.}
We primarily report FPR95 (\%, lower is better); AUROC results appear in the appendix. For an ID-confidence score $\mathcal{S}(x)$, the threshold $\tau$ accepts 95\% of ID validation samples, i.e., $P(\mathcal{S}(x)\geq\tau\mid x\in\mathcal{D}_{\mathrm{ID}})=0.95$. FPR95 is the fraction of OOD samples incorrectly accepted as ID at this threshold. All reported differences use percentage points (pp).

\subsection{Complementary Patch Evidence}
\label{sec:patch_analysis}

\begin{figure*}[t]
\centering
\includegraphics[width=\textwidth]{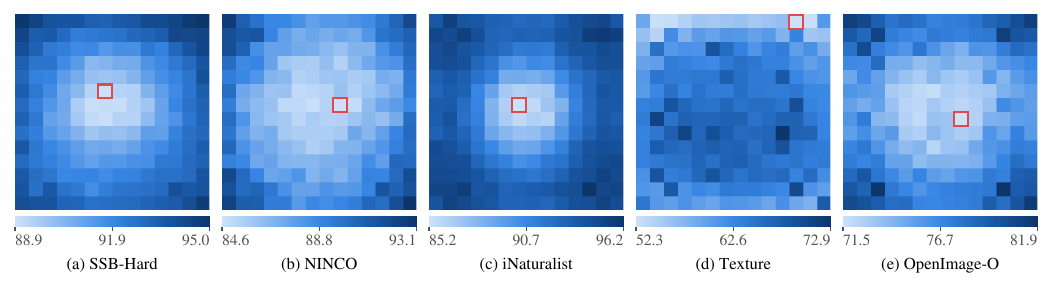}
\caption{\textbf{Spatial variation in single-patch OOD performance.}
  ViT-B/16 with ImageNet-1K calibration.
  Each cell reports FPR95 (\%, lower is better) for a Mahalanobis detector
  fitted separately at that patch position.
  Red boxes mark the best positions; darker shading indicates higher FPR95.}
\label{fig:patch_fpr_grid_in1k_main}
\end{figure*}

\subsubsection{Constructing the Patch Descriptor}

\textbf{OOD evidence across patch positions.}
Patch tokens preserve local information that can differ from the global representation. Classification diagnostics in Appendix~\ref{app:patch_spatial} show that individual patch tokens retain class-discriminative information. To assess their OOD performance, we extract the penultimate-layer patch tokens of ViT-B/16, $\ell_2$-normalize them, and fit a separate class-conditional Mahalanobis detector at each spatial position using labeled ID samples.

Figure~\ref{fig:patch_fpr_grid_in1k_main} shows substantial OOD discrimination from individual patches, but with performance that varies by grid position and dataset. Central patches tend to be more informative on object-centric benchmarks, whereas boundary patches are relatively informative on Textures. This motivates a descriptor that aggregates evidence across locations rather than relying on a fixed patch position.

\textbf{Spatial aggregation.}
Table~\ref{tab:patch_pooling} compares channel-wise mean, min, and max pooling without global-score fusion to assess our independently motivated choice of max pooling, rather than to select the pooling operator using the evaluation benchmarks.
For context, "Patch-wise avg." reports the mean FPR95 across detectors fitted separately at each spatial position, rather than the performance of a single aggregated detector.
Max pooling achieves the lowest five-dataset mean FPR95 on both ViT-B/16 (35.34\%) and CLIP ViT-B/16 (54.88\%), improving upon mean and min pooling by 12.03 and 1.36~pp on ViT-B/16, and 3.44 and 3.07~pp on CLIP ViT-B/16, respectively.
Although not consistently best on every dataset, these results support our choice of max pooling.
The substantially higher average FPR95 of individual patch-position detectors further suggests the benefit of aggregating spatial evidence before calibration and scoring.
Appendix~\ref{app:pooling_sensitivity} examines the spatial contributions to the pooled descriptor, sensitivity to dominant responses, and local averaging before max pooling.

\begin{table}[t]
\centering
\small
\setlength{\tabcolsep}{2.5pt}
\caption{\textbf{Patch-descriptor aggregation without global-score fusion.} ImageNet-1K ID; FPR95 (\%, lower is better). "Patch-wise avg." averages the performance of separate patch-position detectors.
}
\label{tab:patch_pooling}
\begin{tabular}{@{}lrrrrrr@{}}
\toprule
Method & NIN & SSB & TxT & OpO & iNat & Avg \\
\midrule
\multicolumn{7}{@{}l}{\textit{ViT-B/16}} \\
\quad Patch-wise avg.
& 87.94 & 92.14 & 63.14 & 76.03 & 92.39 & 82.33 \\
\quad Mean
& 58.76 & 73.60 & \underline{14.30} & 29.11 & 61.07 & 47.37 \\
\quad Min
& \underline{44.72} & \underline{64.37} & \textbf{14.05} & \textbf{26.99} & \underline{33.37} & \underline{36.70} \\
\quad \textbf{Max (ours)}
& \textbf{42.11} & \textbf{61.65} & 16.41 & \underline{28.17} & \textbf{28.36} & \textbf{35.34} \\
\midrule
\multicolumn{7}{@{}l}{\textit{CLIP ViT-B/16}} \\
\quad Patch-wise avg.
& 85.98 & 93.56 & 66.71 & 81.94 & 94.32 & 84.50 \\
\quad Mean
& \textbf{67.46} & 86.94 & \textbf{18.14} & \textbf{43.81} & 75.23 & 58.32 \\
\quad Min
& 71.79 & \underline{85.99} & 19.48 & 48.19 & \underline{64.32} & \underline{57.95} \\
\quad \textbf{Max (ours)}
& \underline{68.09} & \textbf{84.90} & \underline{18.72} & \underline{44.21} & \textbf{58.45} & \textbf{54.88} \\
\bottomrule
\end{tabular}
\end{table}

\subsubsection{Testing Complementarity to Global Features}

\textbf{Different detections at matched ID acceptance.}
A useful patch descriptor need not outperform the global descriptor on its own: it should also detect OOD samples that the global detector misses. We test this directly on ViT-B/16 by fitting separate Mahalanobis detectors to the $\ell_2$-normalized global and patch descriptor and thresholding each score at 95\% ID acceptance. 
Figure~\ref{fig:patch_complements_ninco} shows that the two branches make nonidentical detection decisions, including NINCO samples detected only by the patch branch. Thus, the patch descriptor contains OOD evidence absent from the global detector's decisions at the same operating point. Appendix~\ref{app:complimentarity} extends the analysis across five OOD datasets, both calibration distributions. Appendix~\ref{app:qualitative_examples} provides qualitative examples.

\textbf{Improvement across scoring methods.}
To evaluate whether this complementarity improves OOD detection, we augment four non-parametric and parametric feature-based methods with an additional patch score, keeping the global branch of each method as its baseline. Specifically, we add a patch-level confidence score to each baseline's global score. This patch score is computed on the normalized patch descriptor using nearest-neighbor distance for KNN and Mahalanobis distance for the parametric Gaussian baselines. Table~\ref{tab:patch_complementarity_across_maha_variants} reports the comparisons.

\definecolor{patchgreen}{RGB}{220,239,214}

\begin{table*}[t]
\centering
\caption{ \textbf{Patch complementarity across distance-based OOD methods.} FPR95 (\%, lower is better) with ImageNet-1K calibration. ``+ Patch'' row adds confidence scores from the $\ell_2$-normalized patch descriptor to preceding global-only baseline. \colorbox{patchgreen}{Green} marks improvement over the baseline.}
\label{tab:patch_complementarity_across_maha_variants}
\footnotesize
\renewcommand{\arraystretch}{1.15}
\setlength{\tabcolsep}{2pt}
\begin{tabular}{lccccc|c|ccccc|c|ccccc|c|ccccc|c}
\toprule
Model & \multicolumn{6}{c}{ViT-B/16} & \multicolumn{6}{c}{CLIP ViT-B/16} & \multicolumn{6}{c}{DeiT-3-B/16} & \multicolumn{6}{c}{EVA-02-Ti/14} \\
\cmidrule(lr){2-7}\cmidrule(lr){8-13}\cmidrule(lr){14-19}\cmidrule(lr){20-25}
Dataset & NIN & SSB & TxT & OpO & iNat & Avg & NIN & SSB & TxT & OpO & iNat & Avg & NIN & SSB & TxT & OpO & iNat & Avg & NIN & SSB & TxT & OpO & iNat & Avg \\
\midrule
KNN~\cite{sun2022knn} & 67.7 & 82.2 & 32.4 & 48.1 & 38.6 & 53.8 & 65.7 & 80.3 & 37.3 & 32.0 & 23.3 & 47.7 & 80.3 & 90.0 & 58.8 & 66.8 & 70.8 & 73.3 & 74.5 & 86.7 & 49.9 & 50.4 & 40.0
& 60.3 \\
\quad{+ Patch} & \improved62.5 & \improved79.4 & \improved24.7 & \improved39.5 & \improved31.9 &
\improved47.6 & \improved64.3 & \improved80.1 & \improved30.3 & \improved29.7 & \improved21.8 &
\improved45.2 & \improved79.1 & \improved89.5 & \improved53.3 & \improved64.4 & \improved68.5 &
\improved70.9 & \improved72.8 & \improved86.0 & \improved41.2 & \improved47.2 & \improved36.4 &
\improved56.7 \\
\midrule[1.5pt]
Maha~\cite{lee2018simple} & 31.9 & 58.0 & 20.3 & 12.8 & 2.1 & 25.0 & 59.3 & 73.2 & 41.2 & 25.6 & 12.9 & 42.4 & 68.8 & 83.5 & 58.9 & 42.0 & 27.0 & 56.0 & 66.4 & 80.1 & 47.6 & 39.1 & 19.9 & 50.6 \\
\quad{+ Patch} & \improved25.8 & \improved54.0 & \improved10.5 & \improved11.7 & 2.3 & \improved20.9 & \improved53.6 & \improved72.1 & \improved24.7 & \improved20.2 & \improved10.5 & \improved36.2 & \improved66.6 & \improved82.6 & \improved50.1 & \improved38.9 & \improved25.0 & \improved52.6 & \improved58.1 & \improved74.6 & \improved29.1 & \improved31.5 & \improved13.6 & \improved41.4 \\

rMaha~\cite{ren2021simple} & 36.7 & 61.5 & 34.7 & 16.4 & 3.0 & 30.5 & 57.9 & 72.6 & 44.3 & 28.4 & 16.1 & 43.9 & 64.2 & 79.8 & 56.9 & 38.5 & 21.9 & 52.3 & 66.4 & 79.5 & 51.1 & 41.2 & 23.2 & 52.3 \\
\quad{+ Patch} & \improved26.9 & \improved55.7 & \improved13.2 & \improved13.8 & 3.3 & \improved22.6 & \improved49.4 & \improved70.3 & \improved20.3 & \improved20.3 & \improved12.2 & \improved34.5 & \improved61.4 & \improved78.5 & \improved44.4 & \improved34.5 & \improved20.1 & \improved47.8 & \improved56.3 & \improved72.7 & \improved30.1 & \improved32.5 & \improved15.2 & \improved41.3 \\

\midrule 

Maha++~\cite{mueller2025mahalanobisPP}
& 36.1 & 62.4 & 20.5 & 15.9 & 3.5 & 27.7
& 53.9 & 69.1 & 35.5 & 23.1 & {10.3} & {38.4}
& {62.5} & {77.3} & 52.2 & 38.9 & 21.1 & 50.4
& {64.5} & {78.0} & 41.8 & {36.7} & {17.4} & {47.7} \\

\quad{+ Patch} 
& \improved{{27.8}} & \improved{{56.1}} & \improved{{10.5}} & \improved{{13.1}} & \improved{3.2} & \improved{{22.1}}
& \improved{{46.9}} & \improved{{67.6}} & \improved{{18.0}} & \improved{{17.4}} & \improved{{8.2}} & \improved{{31.6}} 
& \improved{{59.6}} & \improved{{76.2}} & \improved{{39.9}} & \improved{{34.7}} & \improved{{19.5}} & \improved{{46.0}}
& \improved{{56.2}} & \improved{{72.3}} & \improved{{26.9}} & \improved{{30.3}} & \improved{{12.2}} & \improved{{39.6}} \\

\bottomrule
\end{tabular}
\end{table*}

Patch augmentation improves KNN in all 20 evaluated dataset--backbone combinations, lowering the average FPR95 by 2.4--6.2 pp across backbones. The reported mean FPR95 improvements for Maha, rMaha, and Maha++ range from 3.4--9.2, 4.5--11.0, and 4.4--8.1 pp, respectively. Notably, adding Patch improves performance in 78 out of 80 individual method–backbone–OOD dataset combinations, with consistent improvements across all 16 method–backbone average scores. Table~\ref{tab:patch_complementarity_across_maha_variants_lt} in the Appendix reports the comparisons under ImageNet-LT calibration, where gains over X-Mahalanobis~\citep{xmahalanobis2025} indicate that OOD evidence from patch descriptors remains useful even when representations from multiple global layers are already incorporated.

\subsubsection{Choosing the Global--Patch Fusion Rule}

Table~\ref{tab:fusion_rules} compares each branch with different ways of combining their confidence scores. Max and min select the larger or smaller branch confidence, respectively. The block-diagonal Gaussian model sums global and patch Mahalanobis distances \emph{within each class} before minimizing over ID classes; the full-joint Gaussian instead estimates a tied covariance for the concatenated descriptors. Our uniform fusion minimizes the distance in each branch \emph{separately} and sums the resulting negative distances, without requiring a shared nearest ID class.

\begin{table}[t]
\centering
\small
\setlength{\tabcolsep}{1.5pt}
\caption{\textbf{Global--patch fusion strategies.} ImageNet-1K ID; FPR95 (\%, lower is better).}
\label{tab:fusion_rules}
\begin{tabular}{@{}lrrrrrr@{}}
\toprule
Method & NIN & SSB & TxT & OpO & iNat & Avg \\
\midrule
\multicolumn{7}{@{}l}{\textit{ViT-B/16}} \\
\quad Global only
& 36.09 & 62.37 & 20.47 & 15.92 & 3.55 & 27.68 \\
\quad Patch only
& 42.11 & 61.65 & 16.41 & 28.17 & 28.36 & 35.34 \\
\quad Max
& 35.31 & 59.72 & 12.56 & 17.20 & 4.58 & 25.87 \\
\quad Min
& 29.29 & 56.59 & 13.24 & 18.48 & 12.81 & 26.08 \\
\quad Block-Diag. Gaussian
& \underline{28.20} & \underline{56.45} & \underline{10.68} & \underline{13.38} & \underline{3.25} & \underline{22.39} \\
\quad Full Joint Gaussian
& 31.79 & 56.68 & 11.84 & 15.04 & 3.65 & 23.80 \\
\quad\shortstack[l]{\textbf{Uniform Fusion (ours)}}
& \textbf{27.80} & \textbf{56.06} & \textbf{10.47} & \textbf{13.12} & \textbf{3.21} & \textbf{22.13} \\
\midrule
\multicolumn{7}{@{}l}{\textit{CLIP ViT-B/16}} \\
\quad Global only
& 53.89 & 69.13 & 35.47 & 23.15 & 10.32 & 38.39 \\
\quad Patch only
& 68.09 & 84.90 & 18.72 & 44.21 & 58.45 & 54.88 \\
\quad Max
& 52.56 & 71.21 & \underline{16.49} & 22.32 & 11.32 & 34.78 \\
\quad Min
& 53.92 & 75.65 & \textbf{16.45} & 28.09 & 32.80 & 41.38 \\
\quad Block-Diag. Gaussian
& \underline{47.02} & 67.76 & 18.99 & \underline{18.02} & \textbf{7.69} & \underline{31.90} \\
\quad Full Joint Gaussian
& 47.61 & \textbf{66.64} & 22.34 & 18.67 & \underline{8.01} & 32.65 \\
\quad\shortstack[l]{\textbf{Uniform Fusion (ours)}}
& \textbf{46.93} & \underline{67.64} & 17.97 & \textbf{17.43} & 8.17 & \textbf{31.63} \\
\bottomrule
\end{tabular}
\end{table}

Uniform fusion yields the lowest mean FPR95 on both ViT-B/16 and CLIP ViT-B/16: 22.13\% and 31.63\%, respectively, compared with 27.68\% and 38.39\% for global-only detection. Its advantage over block-diagonal Gaussian fusion is smaller (0.26 and 0.27 pp), so the results establish a modest empirical preference. Full-joint Gaussian fusion is worse on average in these settings. Appendix~\ref{app:fusion_weights} examines sensitivity to branch weights and covariance-based explanations. We use uniform fusion for the final detector.

\subsubsection{Geometry of Global and Patch Representations.}
\label{subsec:representation-diagostics}

\textbf{Class-conditional geometry.}
Both global and patch descriptors exclusively detect OOD samples. To understand it, we compare neural-collapse statistics of their normalized ID representations. For branch $b$, let $\widetilde\Sigma_b$ be its tied within-class covariance and define the between-class covariance as
\[
\widetilde\Sigma_{B,b}=\frac{1}{C}\sum_{c=1}^C
(\hat\mu_{c,b}-\hat\mu_b)(\hat\mu_{c,b}-\hat\mu_b)^\top,
\]
where $\hat\mu_b$ is the overall feature mean. We report
$\mathrm{NC1}_b=\operatorname{Tr}(\widetilde\Sigma_b\widetilde\Sigma_{B,b}^{-1})/C$
and the within-class variance ratio
$r_{W,b}=\operatorname{Tr}(\widetilde\Sigma_b)/\operatorname{Tr}(\widetilde\Sigma_b+\widetilde\Sigma_{B,b})$.
We also measure nearest-class-center (NCC) accuracy and NC4, the disagreement rate between NCC and the network's classifier.

\begin{table}[t]
\centering
\small
\setlength{\tabcolsep}{3pt}
\caption{\textbf{Class-geometry of global and pooled patch descriptors.} With ImageNet-1K calibration. NC1 and $r_W$ use training data; NCC and NC4 use validation data.}
\label{tab:neural_collapse_main}
\begin{tabular}{@{}lrrrr@{}}
\toprule
Representation
& NC1 
& \shortstack{$r_W$ (\%)}
& \shortstack{NCC Acc.(\%)}
& \shortstack{NC4(\%)} \\
\midrule
\multicolumn{5}{@{}l}{\textit{ViT-B/16}} \\
\quad Global & 14.15 & 49.6 & 81.1 & 10.0 \\
\quad Patch  & 34.61 & 53.0 & 74.9 & 19.1 \\
\midrule
\multicolumn{5}{@{}l}{\textit{CLIP ViT-B/16}} \\
\quad Global & 3.85  & 38.6 & 83.9 & 7.0  \\
\quad Patch  & 32.18 & 63.8 & 75.5 & 19.5 \\
\bottomrule
\end{tabular}
\end{table}

As Table~\ref{tab:neural_collapse_main} shows, patch NC1 exceeds the global value by approximately $2.4\times$ on ViT-B/16 and $8.4\times$ on CLIP ViT-B/16, and the patch representations have larger within-class variance fractions. The global descriptors also give higher NCC accuracy and lower NC4. These observations indicate stronger class concentration and closer classifier agreement in global features, whereas pooled patch descriptors retain more within-class variation. They are diagnostics of different ID geometry, not direct proof that patch features improve OOD detection.

\textbf{Spectral structure of exclusive detections.} To relate the retained within-class variation to complementary OOD evidence, we examine where exclusive detections deviate from their nearest ID class. We use ViT-B/16 with ImageNet-1K as ID and NINCO as OOD, thresholding each branch separately at 95\% ID acceptance. Patch-only detections are NINCO inputs detected by the patch branch but missed by the global branch. Global-only detections are defined conversely. We analyze each group in the covariance eigenbasis of the branch that detects it.

For branch $b$, let $(u_{b,i},\widetilde\lambda_{b,i})$ be the eigen-pairs of the regularized within-class covariance $\widetilde\Sigma_b$ used by the detector, ordered by decreasing eigenvalue, with orthonormal eigenvectors $u_{b,i}$. The variance-scaled residual energy in direction $i$ is
\[
e_{b,i}(x)=\frac{\bigl[u_{b,i}^{\top}
\bigl(z_b(x)-\hat\mu_{c_b(x),b}\bigr)\bigr]^2}{\widetilde\lambda_{b,i}},
\]
where $c_b(x)$ is the nearest class selected using the same regularized covariance in Eq.~\ref{eq:representation_score}. Thus, $\sum_{i=1}^{d}e_{b,i}(x)=-s_b(x)$. For visualization, following the ID-referenced spectral analysis of~\citet{janiak2025geometry}, we divide each direction's energy by its mean on ImageNet-1K validation images, then rescale each spectral profile to have unit mean across directions. This separates the distribution of deviations across the spectrum from their overall magnitude: values above 1 indicate directions with an above-average share of ID-relative energy. The horizontal axis compares variance ranks within each representation. Two branches have distinct eigen-bases.

\begin{figure}[t]
  \centering 
  \includegraphics[width=\linewidth]{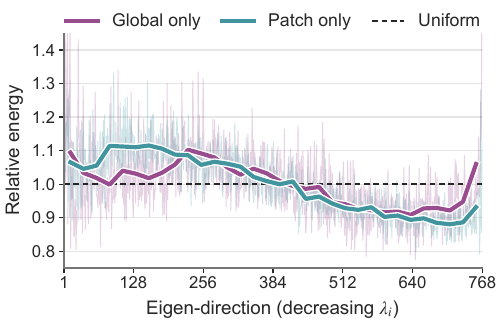}
   \caption{\textbf{Spectral structure of each descriptors' exclusive OOD detections.}
  ViT-B/16 with ImageNet-1K calibration and NINCO OOD. Both global and patch are analyzed by its own covariance eigenbasis, ordered by decreasing within-class variance. The black ``Uniform'' line denotes equal relative energy across directions. Patch-only detections exhibit greater relative concentration of energy in high-variance directions than global-only detections.}
  \label{fig:eigen_energy_main}
\end{figure}

Figure~\ref{fig:eigen_energy_main} shows that patch-only detections place relatively more energy in the high-variance of the patch spectrum, whereas global-only detections have a less pronounced concentration there in the global spectrum. This pattern persists after scaling by both within-class variance and the ID reference, so it reflects how OOD deviations are distributed relative to ID behavior. Appendix~\ref{app:subspace} tests the directions directly by scoring at each variance quartile. Together it gives a geometric interpretation of patch complementarity: directions that retain substantial variation within ID classes carry useful evidence of atypicality.  

\textbf{Gaussianity diagnostics.}
Since Mahalanobis assumes features to be Gaussian, we assess within-class residual distributions using absolute skewness, absolute excess kurtosis, and a Mardia ratio (Gaussian reference: 1). Table~\ref{tab:gaussianity_1k_global_patchmax_vit} shows low marginal skewness for both representations; the patch residuals also have smaller excess kurtosis and a Mardia ratio closer to 1 on ViT-B/16. These statistics support the use of Gaussian scoring as an approximation but do not establish multivariate normality. Appendix~\ref{app:gaussianity} includes Q--Q plots.

\begin{table}[t]
\centering
\caption{\textbf{Gaussianity diagnostics of within-class residuals of global and patch descriptors.} (ImageNet-1K ID; ViT-B/16).}
\label{tab:gaussianity_1k_global_patchmax_vit}
\small
\setlength{\tabcolsep}{2pt}
\renewcommand{\arraystretch}{1.05}
\begin{tabular}{@{}lccccc@{}}
\toprule
& \multicolumn{2}{c}{Global}
& \multicolumn{2}{c}{Patch}
& \makecell{Ideal} \\
\cmidrule(lr){2-3}
\cmidrule(lr){4-5}
Metric & Raw & $\ell_2$ & Raw & $\ell_2$
& Gaussian \\
\midrule
Abs. skew $\downarrow$
& 0.019 & 0.018 & 0.013 & 0.013 & 0 \\
Abs. excess kurt. $\downarrow$
& 0.439 & 0.440 & 0.179 & 0.171 & 0 \\
Mardia ratio $\rightarrow 1$
& 1.116 & 1.111 & 1.044 & 1.040 & 1 \\
\bottomrule
\end{tabular}
\end{table}

\subsection{Comparison with State-of-the-Art Detectors}
\label{sec:results}

\begin{figure}[!t]
\centering
\begin{subfigure}[t]{0.49\columnwidth}
  \centering
  \includegraphics[width=\linewidth]{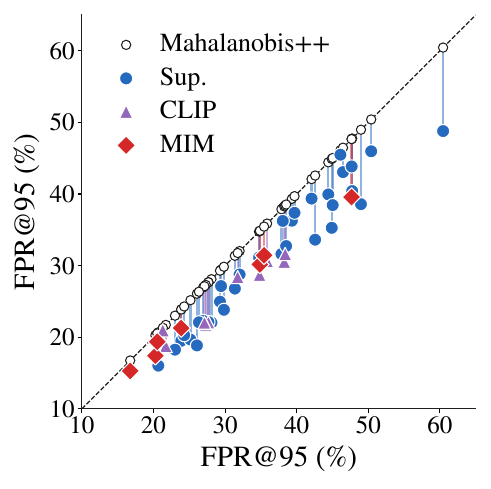}
  \caption{ImageNet-1K}
  \label{fig:teaser_in1k}
\end{subfigure}\hfill
\begin{subfigure}[t]{0.49\columnwidth}
  \centering
  \includegraphics[width=\linewidth]{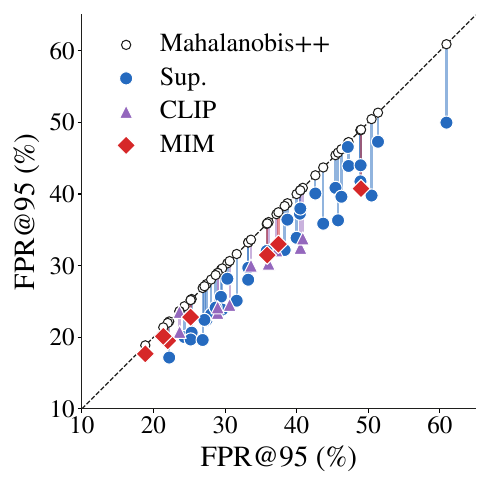}
  \caption{ImageNet-LT}
  \label{fig:teaser_lt}
\end{subfigure}
\caption{\textbf{Mahalanobis++ versus \ours across 50 checkpoints.}
Each checkpoint's paired hollow and filled markers show Mahalanobis++ and \ours, respectively, on the vertical axis. Values are mean FPR95 over the five OpenOOD datasets (lower is better). Filled markers below the diagonal indicate improvement. Panels use (a) ImageNet-1K and (b) ImageNet-LT calibration. Legend groups denote supervised pretraining (Sup.), contrastive pretraining (CLIP), and masked image modeling (MIM).}
\label{fig:teaser}
\end{figure}

\begin{table*}[t]
\centering
\caption{\textbf{OOD Detection with ImageNet-1k Calibration.} FPR95 (\%, lower is better) for four representative transformer backbones. \textbf{bold} indicates the best and \underline{underlined} the second-best. \colorbox{patchgreen}{Green} marks improvement over global-only Maha++ baseline.
}
\label{tab:openood5_in1k_fpr_4models}
\footnotesize
\renewcommand{\arraystretch}{1.15}
\setlength{\tabcolsep}{2pt}
\begin{tabular}{lccccc|c|ccccc|c|ccccc|c|ccccc|c}
\toprule
Model & \multicolumn{6}{c}{ViT-B/16}
& \multicolumn{6}{c}{CLIP ViT-B/16}
& \multicolumn{6}{c}{DeiT-3-B/16}
& \multicolumn{6}{c}{EVA-02-Ti/14} \\
\cmidrule(lr){2-7}
\cmidrule(lr){8-13}
\cmidrule(lr){14-19}
\cmidrule(lr){20-25}
Dataset & NIN & SSB & TxT & OpO & iNat & Avg
& NIN & SSB & TxT & OpO & iNat & Avg
& NIN & SSB & TxT & OpO & iNat & Avg
& NIN & SSB & TxT & OpO & iNat & Avg \\
\midrule

ReAct~\cite{sun2021react}
& 49.6 & 67.8 & 32.3 & 19.4 & 7.4 & 35.3
& 67.0 & 75.5 & 56.9 & 40.3 & 41.9 & 56.3
& 83.0 & 89.8 & 67.3 & 78.7 & 75.8 & 78.9
& 75.2 & 79.5 & 60.4 & 58.5 & 58.3 & 66.4 \\

fDBD~\cite{liu2024fast}
& 50.8 & 67.6 & 32.8 & 20.0 & 8.0 & 35.8
& 62.6 & 77.0 & 46.4 & 33.2 & 29.7 & 49.8
& 71.2 & 85.6 & 51.5 & 44.4 & 34.9 & 57.5
& 73.7 & 84.9 & 61.6 & 56.8 & 53.1 & 66.1 \\

ViM~\cite{wang2022vim}
& 38.2 & \underline{57.7} & \underline{17.6} & 14.6 & \underline{2.9} & 26.2
& 60.7 & 72.6 & 43.4 & 24.0 & 14.6 & 43.1
& 63.5 & 78.3 & \underline{41.0} & \textbf{34.4} & \textbf{17.9} & \underline{47.0}
& 67.8 & 81.5 & \underline{38.3} & 37.0 & 19.4 & 48.8 \\

NCI~\citep{liu2025detecting}
& 46.7 & 63.2 & 29.9 & 16.5 & 5.1 & 32.3
& 62.0 & 75.1 & 49.2 & 32.5 & 27.5 & 49.3
& 72.1 & 86.3 & 53.4 & 48.3 & 39.4 & 59.9
& 73.4 & 83.0 & 60.7 & 54.2 & 47.2 & 63.7 \\

NECO~\cite{neco2024}
& 38.5 & 58.4 & 24.1 & 15.7 & 3.8 & 28.1
& 54.6 & \underline{68.8} & \underline{33.3} & 26.6 & 18.5 & 40.4
& 70.8 & 80.8 & 52.4 & 55.5 & 41.2 & 60.2
& 68.0 & 78.9 & 44.1 & 41.3 & 28.1 & 52.1 \\

NNGuide~\cite{park2023nearest}
& 59.5 & 76.3 & 32.4 & 35.6 & 22.2 & 45.2
& 60.4 & 75.8 & 37.7 & 27.2 & 19.7 & 44.2
& 76.4 & 87.1 & 50.3 & 64.5 & 55.6 & 66.8
& 70.8 & 83.7 & 48.5 & 46.8 & 36.3 & 57.2 \\

KNN~\cite{sun2022knn}
& 67.7 & 82.2 & 32.4 & 48.1 & 38.6 & 53.8
& 65.7 & 80.3 & 37.3 & 32.0 & 23.3 & 47.7
& 80.3 & 90.0 & 58.8 & 66.8 & 70.8 & 73.3
& 74.5 & 86.7 & 49.9 & 50.4 & 40.0 & 60.3 \\

KPCA~\cite{fang2024kpcaood}
& 73.3 & 83.6 & 60.0 & 63.0 & 56.9 & 67.4
& 72.5 & 81.6 & 63.1 & 57.9 & 51.6 & 65.3
& 79.3 & 89.6 & 59.9 & 67.3 & 69.2 & 73.1
& 76.4 & 84.8 & 65.3 & 63.1 & 56.6 & 69.2 \\

Maha~\cite{lee2018simple}
& \underline{31.9} & 58.0 & 20.3 & \textbf{12.8} & \textbf{2.1} & \underline{25.0}
& 59.3 & 73.2 & 41.2 & 25.6 & 12.9 & 42.4
& 68.8 & 83.5 & 58.9 & 42.0 & 27.0 & 56.0
& 66.4 & 80.1 & 47.6 & 39.1 & 19.9 & 50.6 \\

\midrule

Maha++~\cite{mueller2025mahalanobisPP}
& 36.1 & 62.4 & 20.5 & 15.9 & 3.5 & 27.7
& \underline{53.9} & 69.1 & 35.5 & \underline{23.1} & \underline{10.3} & \underline{38.4}
& \underline{62.5} & \underline{77.3} & 52.2 & 38.9 & 21.1 & 50.4
& \underline{64.5} & \underline{78.0} & 41.8 & \underline{36.7} & \underline{17.4} & \underline{47.7} \\

\textbf{\ours}
& \improved{\textbf{27.8}}
& \improved{\textbf{56.1}}
& \improved{\textbf{10.5}}
& \improved{\underline{13.1}}
& \improved{3.2}
& \improved{\textbf{22.1}}
& \improved{\textbf{46.9}}
& \improved{\textbf{67.6}}
& \improved{\textbf{18.0}}
& \improved{\textbf{17.4}}
& \improved{\textbf{8.2}}
& \improved{\textbf{31.6}}
& \improved{\textbf{59.6}}
& \improved{\textbf{76.2}}
& \improved{\textbf{39.9}}
& \improved{\underline{34.7}}
& \improved{\underline{19.5}}
& \improved{\textbf{46.0}}
& \improved{\textbf{56.2}}
& \improved{\textbf{72.3}}
& \improved{\textbf{26.9}}
& \improved{\textbf{30.3}}
& \improved{\textbf{12.2}}
& \improved{\textbf{39.6}} \\

\bottomrule
\end{tabular}
\end{table*}

\begin{table*}[t]
\centering
\caption{\textbf{OOD Detection with ImageNet-LT Calibration.} FPR95 (\%, lower is better).}
\label{tab:openood5_lt_fpr_4models}
\footnotesize
\renewcommand{\arraystretch}{1.15}
\setlength{\tabcolsep}{2pt}
\begin{tabular}{lccccc|c|ccccc|c|ccccc|c|ccccc|c}
\toprule
Model & \multicolumn{6}{c}{ViT-B/16}
& \multicolumn{6}{c}{CLIP ViT-B/16}
& \multicolumn{6}{c}{DeiT-3-B/16}
& \multicolumn{6}{c}{EVA-02-Ti/14} \\
\cmidrule(lr){2-7}
\cmidrule(lr){8-13}
\cmidrule(lr){14-19}
\cmidrule(lr){20-25}
Dataset & NIN & SSB & TxT & OpO & iNat & Avg
& NIN & SSB & TxT & OpO & iNat & Avg
& NIN & SSB & TxT & OpO & iNat & Avg
& NIN & SSB & TxT & OpO & iNat & Avg \\
\midrule

ReAct~\cite{sun2021react}
& 49.6 & 67.9 & 32.3 & 19.4 & 7.4 & 35.3
& 66.8 & 75.3 & 56.7 & 40.1 & 41.7 & 56.1
& 82.7 & 89.5 & 66.6 & 78.2 & 75.1 & 78.4
& 75.2 & 79.5 & 60.3 & 58.4 & 58.2 & 66.3 \\

fDBD~\cite{liu2024fast}
& 50.8 & 67.7 & 32.8 & 20.2 & 8.0 & 35.9
& 62.6 & 77.1 & 46.4 & 33.4 & 29.6 & 49.8
& 71.1 & 85.6 & 51.3 & 44.5 & 35.1 & 57.5
& 74.1 & 85.0 & 61.9 & 57.2 & 53.5 & 66.3 \\

ViM~\cite{wang2022vim}
& 41.1 & \textbf{58.3} & \underline{19.3} & 17.1 & \underline{2.6} & 27.7
& 63.6 & 75.3 & 46.7 & 27.6 & 17.0 & 46.0
& 65.8 & 80.7 & \underline{47.6} & 40.5 & 24.7 & 51.9
& 69.8 & 82.3 & 44.1 & 41.8 & 25.9 & 52.8 \\

NCI~\citep{liu2025detecting}
& 46.8 & 63.3 & 30.3 & 16.5 & 5.1 & 32.4
& 61.8 & 75.1 & 49.2 & 32.4 & 27.1 & 49.1
& 71.9 & 86.2 & 53.2 & 48.1 & 39.2 & 59.7
& 73.4 & 82.9 & 60.8 & 54.1 & 47.3 & 63.7 \\

NECO~\cite{neco2024}
& 41.1 & 59.6 & 25.6 & 16.0 & 3.9 & 29.2
& 69.4 & 76.9 & 44.7 & 41.0 & 33.0 & 53.0
& 71.1 & 81.1 & 52.5 & 55.8 & 41.7 & 60.5
& 68.6 & 79.1 & 45.4 & 43.3 & 31.5 & 53.6 \\

NNGuide~\cite{park2023nearest}
& 68.4 & 80.4 & 36.6 & 49.2 & 41.4 & 55.2
& 69.8 & 80.5 & 42.5 & 35.1 & 26.5 & 50.9
& 76.4 & 86.4 & 50.0 & 64.0 & 56.8 & 66.7
& 81.2 & 87.3 & 53.8 & 61.2 & 51.6 & 67.0 \\

KNN~\cite{sun2022knn}
& 65.0 & 82.4 & 38.3 & 43.7 & 24.9 & 50.8
& 66.7 & 81.7 & 43.3 & 37.3 & 31.5 & 52.1
& 79.6 & 89.7 & 57.3 & 65.6 & 70.5 & 72.5
& 75.6 & 86.4 & 58.1 & 56.0 & 51.2 & 65.5 \\

KPCA~\cite{fang2024kpcaood}
& 81.9 & 87.9 & 72.0 & 75.6 & 70.9 & 77.7
& 78.0 & 85.2 & 69.6 & 66.2 & 62.3 & 72.3
& 80.7 & 90.1 & 62.4 & 68.8 & 71.2 & 74.6
& 80.6 & 87.3 & 71.4 & 69.6 & 65.3 & 74.8 \\

Maha~\cite{lee2018simple}
& \underline{35.1} & 60.2 & 21.6 & \underline{15.0} & \textbf{2.1} & \underline{26.8}
& 61.6 & 75.8 & 43.0 & 27.4 & 14.3 & 44.4
& 69.3 & 84.6 & 59.5 & 42.6 & 27.9 & 56.8
& 67.9 & 80.9 & 49.4 & 40.2 & 20.7 & 51.8 \\

\midrule

Maha++~\cite{mueller2025mahalanobisPP}
& 39.2 & 64.8 & 22.0 & 18.5 & 3.5 & 29.6
& \underline{57.5} & \underline{72.8} & \underline{37.6} & \underline{25.0} & \underline{11.3} & \underline{40.9}
& \underline{63.2} & \underline{79.5} & 52.6 & \underline{39.2} & \underline{22.3} & \underline{51.4}
& \underline{65.9} & \underline{78.9} & \underline{43.8} & \underline{38.0} & \underline{18.2} & \underline{49.0} \\

\textbf{\ours}
& \improved{\textbf{31.0}}
& \improved{\underline{58.4}}
& \improved{\textbf{11.7}}
& \improved{\textbf{14.9}}
& \improved{3.4}
& \improved{\textbf{23.9}}
& \improved{\textbf{50.2}}
& \improved{\textbf{71.2}}
& \improved{\textbf{19.5}}
& \improved{\textbf{18.8}}
& \improved{\textbf{9.3}}
& \improved{\textbf{33.8}}
& \improved{\textbf{61.0}}
& \improved{\textbf{78.4}}
& \improved{\textbf{41.1}}
& \improved{\textbf{35.4}}
& \improved{\textbf{20.7}}
& \improved{\textbf{47.3}}
& \improved{\textbf{58.0}}
& \improved{\textbf{73.6}}
& \improved{\textbf{28.5}}
& \improved{\textbf{31.2}}
& \improved{\textbf{12.5}}
& \improved{\textbf{40.8}} \\

\bottomrule
\end{tabular}
\end{table*}

We evaluate \ours, a framework built upon Mahalanobis++, against established OOD detection methods. The resulting detector uniformly aggregates the global Mahalanobis++ score with a Mahalanobis score computed from the normalized patch descriptor.

\textbf{Representative backbones.}
Tables~\ref{tab:openood5_in1k_fpr_4models} and~\ref{tab:openood5_lt_fpr_4models} report results for ViT-B/16, CLIP ViT-B/16, DeiT-3-B/16, and EVA-02-Ti/14 using ImageNet-1K and ImageNet-LT calibration, respectively. Among the compared detectors, \ours obtains the lowest five-dataset mean FPR95 for every backbone under both calibration settings. Relative to global-only Mahalanobis++, its FPR95 improves in all 40 dataset--backbone--calibration combinations, with backbone-level mean reductions of 4.4--8.1 pp under ImageNet-1K and 4.1--8.2 pp under ImageNet-LT. It also achieves the lowest per-dataset FPR95 among the compared methods in 16 of 20 ImageNet-1K settings and 18 of 20 ImageNet-LT settings. 

\textbf{Additional Results.}
We further compare \ours with the global-only Mahalanobis++ baseline on all 50 checkpoints. Figure~\ref{fig:teaser} shows that the mean FPR95 over the OpenOOD datasets decreases for every checkpoint under both calibrations. The mean FPR95 reductions are 4.84 and 4.86 pp, respectively. Extended results in Appendix~\ref{app:extended_benchmark} (Tables~\ref{tab:benchmark_fpr95_imgnet1k}--\ref{tab:benchmark_auroc_imgnetlt}) show the best overall averages for both metrics among the compared methods. On additional far-OOD datasets (Appendix~\ref{app:additional_farood}), \ours lowers FPR95 relative to Mahalanobis++ in all 12 evaluations, reducing the mean FPR95 by 2.43--6.33\,pp across primary backbones. 
\ours also transfers beyond ImageNet-1K fine-tuned ViTs. Without ImageNet-1K fine-tuning (Appendix~\ref{app:applicability_pretrained_backbones}), it reduces mean FPR95 from 42.58\% to 26.49\% (16.09\,pp) on ImageNet-21K ViT-B/16. Considering each position of the final CNN feature map as a patch token (Appendix~\ref{app:applicability_cnn}), \ours reduces mean FPR95 by 5.91\,pp on ConvNeXt-B (23.92\% to 18.01\%) and by 1.41\,pp on ResNet-50 (53.19\% to 51.78\%). 
Under a paired bootstrap (Appendix~\ref{app:statistical_tests}), \ours improves over Mahalanobis++ in all 10 settings across ViT-B/16 and CLIP ViT-B/16, significantly in 9, and its mean FPR95 reductions of 5.55 and 6.76\,pp are significant at $p<0.001$.
Finally, \ours adds only 0.7\% inference latency over Mahalanobis++ and requires 10.4\,MB of storage, compared with 5.2\,MB for Mahalanobis++ and 3.67\,GB for a KNN feature bank (Appendix~\ref{app:computational_cost}).

\section{Limitations}
\label{app:limitations}

We establish global--patch complementarity empirically. Additionally, \ours{} is designed for image-level OOD scoring rather than local patch anomaly detection, and does not assume descriptor independence, exact Gaussianity, or optimality in equal weighting.

\section{Conclusion}
\label{sec:conclusion}

We introduced \ours{}, a post-hoc OOD detector that combines global and pooled patch representations through class-conditional Mahalanobis scoring. By exploiting complementary OOD evidence of both, \ours{} consistently improves detection across 50 transformer checkpoints under both class-balanced and long-tailed calibration. These results highlight the value in geometry of patch-level representations for feature-based OOD detection.

\clearpage
\section*{LLM Usage Statement}

Generative AI tools (e.g. ChatGPT/Codex/Gemini) were used for language editing, coding and LaTeX restructuring. All scientific claims, equations, experimental results, statistical tests, and bibliographic entries were checked by the authors against the experiment artifacts and cited sources. No AI system selected experimental outcomes or replaced human verification of the reported numbers.

{
    \small
    \bibliographystyle{ieeenat_fullname}
    \bibliography{main}
}

\clearpage
\maketitlesupplementary
\appendix

\renewcommand{\dblfloatpagefraction}{0.5}

\section{Theoretical Analysis and Scope}
\label{sec:theoretical}
\subsection{Aggregation of Patch Representations}
\label{app:max-pooling}

\paragraph{Max versus average pooling.}
Let $P=(p_1,\dots,p_M)$ be the patch representations, and let
$F_{\max}$ and $F_{\mathrm{avg}}$ denote channel-wise max and mean
pooling. $F_{\max}$ depends only on which vectors occur, so
expressing a response at more token positions leaves it unchanged,
whereas $F_{\mathrm{avg}}$ shifts toward that response. Adding a token $u$ to $P$ gives $P^+=(p_1,\dots,p_M,u)$ and
\[
\begin{aligned}
F_{\max}(P^+)-F_{\max}(P) &= \bigl(u-F_{\max}(P)\bigr)_+,\\
F_{\mathrm{avg}}(P^+)-F_{\mathrm{avg}}(P) &= \frac{u-F_{\mathrm{avg}}(P)}{M+1},
\end{aligned}
\]
where $(v)_+=\max(v,0)$ is applied channel-wise.
A response at a single token can therefore move the max-pooled
descriptor by its full margin, while its effect on the average
shrinks with $M$. Because tokens are contextualized, such a response
may still reflect information from elsewhere in the image.
Table~\ref{tab:patch_pooling} compares pooling operators, and Table~\ref{tab:patch_drop} and Figure~\ref{fig:window-size} (Appendix~\ref{app:pooling_sensitivity}) test whether retaining single-token responses matters for OOD detection.

\subsection{Conditional Patch Information Beyond Global Features}
\label{app:conditional-patch-information}

\ours augments the global descriptor with a patch descriptor from the same frozen backbone. Its empirical gains
raise two distinct questions: whether patch features can contain OOD
information absent from global features, and whether the particular
sum of independently minimized Mahalanobis distances can exploit
that information. 

Let $X$ denote a random input, and let $Z_{\mathrm g}=z_{\mathrm g}(X)$ and
$Z_{\mathrm p}=z_{\mathrm p}(X)$ be the normalized global and patch descriptors in
Eq.~\eqref{eq:descriptor_normalization}, respectively. 
Since both descriptors are defined on the same input, the pair
$(Z_{\mathrm g},Z_{\mathrm p})$ always has a joint distribution.
We analyze this joint distribution without modeling it; the empirical analysis below estimates its decomposition under a Gaussian working model. 
We denote their joint ID distribution by $P_{\mathrm{gp}}$ and a candidate OOD distribution by $Q_{\mathrm{gp}}$. The corresponding marginals are $P_{\mathrm g}$ and
$Q_{\mathrm g}$, and the conditional patch distributions are
$P_{\mathrm{p}|\mathrm g}$ and $Q_{\mathrm{p}|\mathrm g}$.

\begin{proposition}[Conditional information in patch descriptors]
\label{prop:conditional-information}
Assume $Q_{\mathrm{gp}}\ll P_{\mathrm{gp}}$ and
$D_{\mathrm{KL}}(Q_{\mathrm{gp}}\|P_{\mathrm{gp}})<\infty$.
For a global descriptor value $z_{\mathrm g}$, define
\begin{equation}
\kappa(z_{\mathrm g})
=
D_{\mathrm{KL}}\!\left(
 Q_{\mathrm{p}|\mathrm g}(\cdot\mid z_{\mathrm g})
 \,\middle\|\,
 P_{\mathrm{p}|\mathrm g}(\cdot\mid z_{\mathrm g})
\right).
\label{eq:conditional-patch-kl}
\end{equation}
Then
\begin{equation}
\begin{aligned}
D_{\mathrm{KL}}(Q_{\mathrm{gp}}\|P_{\mathrm{gp}})
&=D_{\mathrm{KL}}(Q_{\mathrm g}\|P_{\mathrm g})\\
&\quad+
\mathbb E_{Z_{\mathrm g}\sim Q_{\mathrm g}}
 [\kappa(Z_{\mathrm g})].
\end{aligned}
\label{eq:patch-kl-chain}
\end{equation}
The conditional contribution is nonnegative. It is zero if and only if
\[
Q_{\mathrm{p}|\mathrm g}(\cdot\mid z_{\mathrm g})
=
P_{\mathrm{p}|\mathrm g}(\cdot\mid z_{\mathrm g})
\quad\text{for }Q_{\mathrm g}\text{-almost every }z_{\mathrm g}.
\]
Thus, the joint KL divergence strictly exceeds the global KL divergence
when the conditional patch distributions differ on a set of positive
$Q_{\mathrm g}$ probability.
\end{proposition}

\begin{proof}
This is the chain rule for KL divergence; we include the argument
for completeness.
Since $Q_{\mathrm{gp}}\ll P_{\mathrm{gp}}$, the marginals satisfy
$Q_{\mathrm g}\ll P_{\mathrm g}$, and the conditionals satisfy
$Q_{\mathrm{p}|\mathrm g}(\cdot\mid z_{\mathrm g})
\ll P_{\mathrm{p}|\mathrm g}(\cdot\mid z_{\mathrm g})$
for $Q_{\mathrm g}$-almost every $z_{\mathrm g}$.
Let $r_{\mathrm g} = \mathrm dQ_{\mathrm g}/\mathrm dP_{\mathrm g}$ and let
$r_{\mathrm{p}|\mathrm g}(\cdot\mid z_{\mathrm g})$ be the
Radon--Nikodym derivative of
$Q_{\mathrm{p}|\mathrm g}(\cdot\mid z_{\mathrm g})$ with respect to
$P_{\mathrm{p}|\mathrm g}(\cdot\mid z_{\mathrm g})$.
Then, $Q_{\mathrm{gp}}$-almost everywhere,
\[
\frac{\mathrm dQ_{\mathrm{gp}}}{\mathrm dP_{\mathrm{gp}}}
(z_{\mathrm g},z_{\mathrm p})
= r_{\mathrm g}(z_{\mathrm g})\,
  r_{\mathrm{p}|\mathrm g}(z_{\mathrm p}\mid z_{\mathrm g}).
\]
Take logarithms and expectations under $Q_{\mathrm{gp}}$.
The first factor contributes
$D_{\mathrm{KL}}(Q_{\mathrm g}\,\|\,P_{\mathrm g})$.
For the second, the inner expectation over
$Z_{\mathrm p}\sim Q_{\mathrm{p}|\mathrm g}(\cdot\mid Z_{\mathrm g})$
equals $\kappa(Z_{\mathrm g})$, so it contributes
$\mathbb E_{Z_{\mathrm g}\sim Q_{\mathrm g}}[\kappa(Z_{\mathrm g})]$.
This gives Eq.~\eqref{eq:patch-kl-chain}.
Both terms are nonnegative and their sum is finite, so each is finite.
Because $\kappa\ge 0$, its expectation vanishes if and only if
$\kappa(Z_{\mathrm g})=0$ for $Q_{\mathrm g}$-almost every
$z_{\mathrm g}$, which by the equality condition of KL divergence
holds if and only if the conditional distributions coincide there.
The strict inequality follows.
\end{proof}

\paragraph{Interpretation.}
If $Q_{\mathrm g}=P_{\mathrm g}$ but
$\mathbb E_{Q_{\mathrm g}}[\kappa(Z_{\mathrm g})]>0$,
every detector using only the global descriptor sees identical ID
and OOD input distributions, whereas the pair of descriptors retains
a distributional difference.
For example, a candidate shift may preserve the distribution of global
descriptors while changing which localized patch responses occur at a
given global descriptor.
The conditional term isolates this additional distributional
difference after accounting for the global representation.
The identity requires neither Gaussianity nor independence of the
descriptors. Figure~\ref{fig:examples} visualizes illustrative examples.

\paragraph{Empirical analysis.}
We estimate both terms of Eq.~\eqref{eq:patch-kl-chain} for ViT-B/16 on ImageNet-1K under the Gaussian working model of Section~\ref{sec:mahalanobis_scoring}, using a tied Ledoit--Wolf covariance on the joint descriptor $(Z_{\mathrm g},Z_{\mathrm p})$. Each OOD group consists of the images predicted as one ImageNet class and is compared with
that class's validation images. As a yardstick, we use neighboring ImageNet class pairs with matched global divergence ($\kappa_{\mathrm{ref}}$). Table~\ref{tab:conditional-kl-sets} shows that the conditional patch term is approximately zero for two halves of the same class but accounts for 23--31\% of the joint divergence on every OOD dataset. At equal global divergence, OOD groups carry $1.3$--$2.0\times$ the conditional term of neighboring ImageNet classes, and 76--100\% of groups exceed it. Under this Gaussian estimate, patch descriptors therefore differ from ID beyond what the global descriptor predicts, and more so for OOD inputs than for semantic shifts within ImageNet.

\begin{table}[t]
\renewcommand{\thetable}{A1}
\centering
\small
\setlength{\tabcolsep}{3pt}
\caption{\textbf{Chain-rule decomposition} (nats; ViT-B/16, ImageNet-1K ID). Means over groups;
Share $=\mathbb E[\kappa]/\mathrm{KL}_{\mathrm{gp}}$; $\mathbb E[\kappa]/\kappa_{\mathrm{ref}}$: median ratio to
neighboring ImageNet (IN) class pairs at matched $\mathrm{KL}_{\mathrm g}$ (95\% CI); ${>}1$: fraction of groups above it. Small negative values reflect estimation noise.}
\label{tab:conditional-kl-sets}
\resizebox{\columnwidth}{!}{%
\begin{tabular}{@{}lrrrrcr@{}}
\toprule
& $\mathrm{KL}_{\mathrm{gp}}$ & $\mathrm{KL}_{\mathrm g}$ & $\mathbb E[\kappa]$ & Share
& $\mathbb E[\kappa]/\kappa_{\mathrm{ref}}$ & ${>}1$ \\
\midrule
IN1k, Same class     & $-0.02$ & $0.02$ & $-0.05$ & --   & --                             & --    \\
IN1k, Nearest class  & 248.5   & 197.2  & 51.3    & 21\% & --                             & --    \\
\midrule
NIN        & 349.5 & 251.6 & 97.9  & 28\% & 1.64 {\scriptsize[1.50, 1.79]} & 93\%  \\
SSB     & 185.4 & 142.4 & 42.9  & 23\% & 1.29 {\scriptsize[1.23, 1.35]} & 76\%  \\
TxT     & 217.2 & 149.7 & 67.5  & 31\% & 1.96 {\scriptsize[1.85, 2.28]} & 100\% \\
OpO  & 247.8 & 177.8 & 70.0  & 28\% & 1.50 {\scriptsize[1.36, 1.54]} & 87\%  \\
iNat  & 396.8 & 272.0 & 124.9 & 31\% & 1.88 {\scriptsize[1.77, 2.06]} & 100\% \\
\bottomrule
\end{tabular}}
\end{table}
\addtocounter{table}{-1}

\subsection{Likelihood Interpretation of Uniform Fusion}
\label{app:uniform-score-theory}

The following result gives a probabilistic interpretation
of the unweighted sum in Section~\ref{sec:score_aggregation}.
Introduce an auxiliary factorized Gaussian working model over
$u_{\mathrm g},u_{\mathrm p}\in\mathbb R^d$, with independent,
uniform class indices $J_{\mathrm g},J_{\mathrm p}$; it ignores the
dependence analyzed in Appendix~\ref{app:conditional-patch-information}. Its density is
\begin{equation}
\begin{aligned}
    &p_{\mathrm{aux}}(u_{\mathrm g},u_{\mathrm p},J_{\mathrm g}=c_{\mathrm g},J_{\mathrm p} 
    =c_{\mathrm p}) \\ 
& = \frac{1}{C^2}\prod_{b\in\{\mathrm g,\mathrm p\}}
  \mathcal N(u_b;\hat\mu_{c_b,b},\tilde\Sigma_b).
\label{eq:theory-joint-model}
\end{aligned}
\end{equation}

The branch means and class-tied positive-definite covariances are
fixed after calibration. 
This auxiliary density is defined on ambient feature space and
evaluated at the normalized descriptors; it is not asserted to be
their actual joint distribution.

\begin{proposition}[Likelihood interpretation of uniform fusion]
\label{prop:fusion}
Under the auxiliary model in Eq.~\eqref{eq:theory-joint-model},
\begin{equation}
\begin{aligned}
&\max_{c_{\mathrm g},c_{\mathrm p}}
 \log p_{\mathrm{aux}}(z_{\mathrm g}(x),z_{\mathrm p}(x),
 J_{\mathrm g}=c_{\mathrm g},J_{\mathrm p}=c_{\mathrm p})\\
&\qquad=K+\tfrac12 S(x),
\end{aligned}
\label{eq:uniform_likelihood}
\end{equation}
where $S(x)=s_{\mathrm g}(x)+s_{\mathrm p}(x)$ and
$K$ does not depend on $x$.
\end{proposition}

\begin{proof}
For two $d$-dimensional descriptors, the Gaussian log-density gives
\begin{equation}
\begin{aligned}
&\log p_{\mathrm{aux}}(z_{\mathrm g}(x),z_{\mathrm p}(x),
 J_{\mathrm g}=c_{\mathrm g},J_{\mathrm p}=c_{\mathrm p})\\
&\quad=K-\tfrac12\bigl[
 d_{\mathrm g}(x,c_{\mathrm g})+
 d_{\mathrm p}(x,c_{\mathrm p})\bigr],
\end{aligned}
\label{eq:theory-component-loglik}
\end{equation}
where $d_b(x,c)=r_{c,b}(x)^\top\widetilde\Sigma_b^{-1}r_{c,b}(x)$ and
\begin{equation}
K=-2\log C-d\log(2\pi)
-\frac12\sum_{b\in\{\mathrm g,\mathrm p\}}
 \log\det\widetilde\Sigma_b.
\label{eq:theory-constant}
\end{equation}
Let $D_b(x)=\min_c d_b(x,c)=-s_b(x)$.
Since each class index appears only in its own branch distance,
\begin{equation}
\begin{aligned}
&\max_{c_{\mathrm g},c_{\mathrm p}}\log p_{\mathrm{aux}}(\cdots)\\
&\quad=K-\tfrac12\bigl[D_{\mathrm g}(x)+D_{\mathrm p}(x)\bigr]
 =K+\tfrac12 S(x).
\end{aligned}
\label{eq:theory-max-component}
\end{equation}
\end{proof}

\paragraph{Interpretation.}
Uniform fusion ranks inputs by the auxiliary log-density of the
descriptor pair at its best-fitting class indices $(c_{\mathrm g},c_{\mathrm p})$.
Because each index enters only its own branch distance, the
maximization separates: each branch selects its nearest class mean
under $\widetilde\Sigma_b$, and $S(x)$ adds the two minimum distances.
The branches may therefore select different classes for the same
input; $J_{\mathrm g}$ and $J_{\mathrm p}$ act as scoring indices, while calibration fits
both branches with the same observed ID labels.
The identity holds exactly for the fixed means and regularized
covariances of Eq.~\eqref{eq:theory-joint-model}.
The choice of unit weights is examined empirically in
Appendix~\ref{app:fusion_weights}: equal weighting captures most of
the gain (Fig.~\ref{fig:fusion-weight}), and the estimated
branch scales are nearly equal (Table~\ref{tab:fusion_ablation}).

\section{Empirical Analysis of Patch Representations}
\label{sec:addresults}

\subsection{Patch-wise Classification and OOD Performance}
\label{app:patch_spatial}

\begin{figure}[t]
\centering
\begin{subfigure}[t]{0.49\columnwidth}
  \centering
  \includegraphics[width=\linewidth]{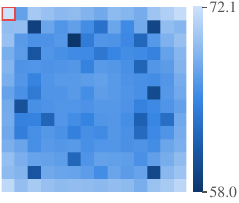}
\end{subfigure}\hfill
\begin{subfigure}[t]{0.49\columnwidth}
  \centering
  \includegraphics[width=\linewidth]{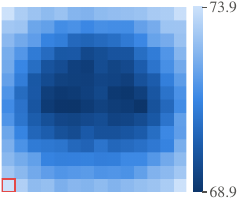}
\end{subfigure}
\caption{\textbf{Class information retained at individual patch positions.} Top-1 accuracy (\%) on ImageNet-1K validation images. We fit a Gaussian classifier to each penultimate-layer patch token representation. \textit{Left:} ViT-B/16, \textit{Right:} CLIP ViT-B/16. The red box marks the highest-accuracy position. Darker shading indicates lower accuracy.}
\label{fig:patch_acc_grid}
\end{figure}

\begin{figure*}[t]
\centering
\includegraphics[width=\textwidth]{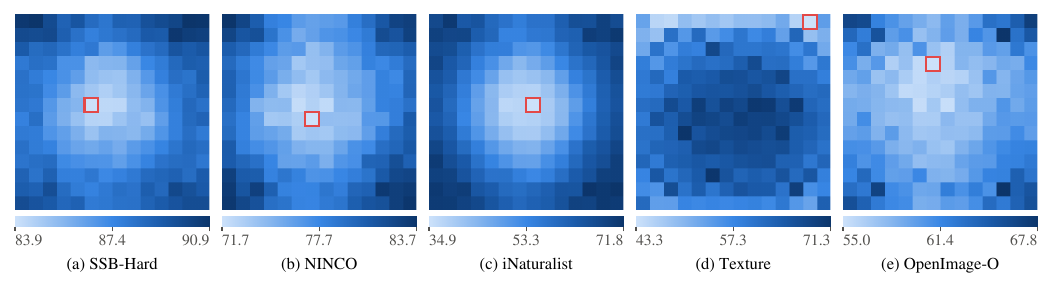}
\caption{\textbf{OOD detection performance of individual patch positions.} ViT-B/16 with ImageNet-LT calibration.
Each cell reports FPR95 (\%, lower is better) for a Mahalanobis detector fitted separately at that patch position. Red boxes mark the lowest-FPR95 positions. Darker shading indicates higher FPR95.}
\label{fig:patch_fpr_grid_in1k}
\end{figure*}

Building on the spatial analysis in Section~\ref{sec:patch_analysis}, Figure~\ref{fig:patch_acc_grid} demonstrates the class-discriminative information retained at individual patch representations. On ViT-B/16, a Gaussian classifier at each spatial location achieves 57.96--72.06\% top-1 accuracy on ImageNet-1K validation images, compared with 81.62\% for the classification token. On CLIP ViT-B/16, per-patch classification achieves 68.9--73.9\% top-1 accuracy on ImageNet-1K validation images, compared with 84.18\% for the classification token. Individual patch representations therefore retain substantial class information. Figure~\ref{fig:patch_fpr_grid_in1k} complements the ImageNet-1K spatial map in Figure~\ref{fig:patch_fpr_grid_in1k_main} with results under ImageNet-LT calibration.

\subsection{Sensitivity of Aggregating Patch Representation.}
\label{app:pooling_sensitivity}

\ours uses max pooling that selects the strongest response in each feature dimension, allowing patches at different spatial locations to contribute to the patch descriptor. We examine how broadly these contributions are distributed. For ViT-B/16 on ImageNet-1K ID samples, an average of 176.7 out of 196 patches contribute at least one channel-wise maximum. The two patches contributing the most together account for only 4.9\% of channels. In Table~\ref{tab:patch_drop}, we further test sensitivity to these top-contributing patches. We remove top-contributing patches across both training and evaluation sets. Removing top-2 patches retains average FPR95 largely unchanged (35.34\% vs 35.91\%).  

\begin{figure}[t]
\centering
\includegraphics[width=\columnwidth]{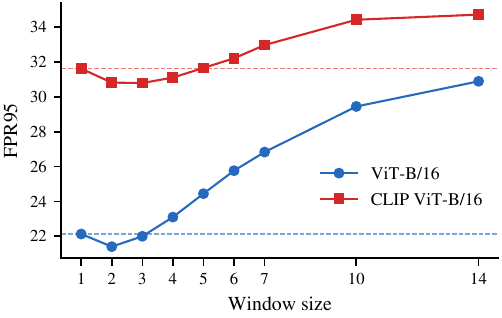}
\caption{\textbf{Effect of spatial averaging before max pooling.} FPR95 (\%, lower is better) with ImageNet-1K calibration. We average tokens within each $p\times p$ window at stride 1, then apply channel-wise max pooling and aggregate the resulting patch score with the global score. On the $14\times14$ token grid, $p=1$ recovers \ours and $p=14$ gives global mean pooling of patch tokens.
Dashed lines show each backbone's \ours baseline.}
\label{fig:window-size}
\end{figure}

Furthermore, we evaluate how aggregating within local windows before max pooling performs.
We first average each $p\times p$ window (stride 1) of the $14\times14$ token grid, then take the channel-wise maximum across the resulting descriptors. We evaluate the patch score together with the global score. Thus, $p=1$ recovers \ours, while $p=14$ uses a mean-pooled patch descriptor. Figure~\ref{fig:window-size} shows the lowest FPR95 at $p=2$ on ViT-B/16 (21.40\%) and at $p=3$ on CLIP ViT-B/16 (30.80\%), compared with 22.13\% and 31.63\% at $p=1$. Mean pooling performs worst, at 30.90\% and 34.73\%. We retain $p=1$ to avoid selecting a window size using OOD validation data.

\begin{table}[t]
\centering
\small
\setlength{\tabcolsep}{2pt}
\caption{\textbf{Sensitivity to removing dominant patches.} Patch-only FPR95 (\%, lower is better) for ViT-B/16 with
ImageNet-1K calibration. Top-$k$ removes, from each image, the $k$ patches contributing the highest numbers of channel-wise maxima before pooling. Removal is applied to calibration and evaluation images, and the detector is refitted. ``None'' retains all patches.}
\label{tab:patch_drop}
\begin{tabular}{@{}lrrrrrr@{}}
\toprule
Removed Patches & NIN & SSB & TxT & OpO & iNat & Avg \\
\midrule
\multicolumn{7}{@{}l}{\textit{ViT-B/16}} \\
\quad None
& \textbf{42.11} & \textbf{61.65} & \textbf{16.41} & \textbf{28.17} & \textbf{28.36} & \textbf{35.34} \\
\quad Top-2
& 42.19 & 62.09 & 16.59 & 28.68 & 29.98 & 35.91 \\
\quad Top-10
& 43.07 & 62.58 & 16.50 & 28.70 & 30.61 & 36.29 \\

\bottomrule
\end{tabular}
\end{table}

\subsection{Eigen-Subspace Analysis of OOD Evidence}
\label{app:subspace}
\begin{table}[t]
\centering
\small
\setlength{\tabcolsep}{3pt}
\caption{\textbf{Detection from eigen-subspaces of the deployed detectors.}
Mean FPR95 (\%, $\downarrow$) over the five OpenOOD datasets with ImageNet-1K as ID, scoring with one quartile of
the covariance eigen-directions (Q1: highest within-class variance; 192 directions each).
Global\,+\,Patch: full global score plus the patch score restricted to the column's directions (Full: \ours).
Rand.: 192 random directions (mean of three seeds). Bold: best quartile per row.}
\label{tab:subspace_ablation}
\begin{tabular}{@{}lrrrrrr@{}}
\toprule
Representation & Full & Q1 & Q2 & Q3 & Q4 & Rand. \\
\midrule
\multicolumn{7}{@{}l}{\textit{ViT-B/16}} \\
\quad Global & 27.68 & 60.51 & 45.81 & 32.35 & \textbf{27.63} & 33.62 \\
\quad Patch  & 35.34 & \textbf{39.04} & 42.04 & 45.93 & 56.99 & 40.92 \\
\midrule
\quad Global\,+\,Patch & 22.13 & \textbf{23.93} & 25.46 & 24.27 & 25.23 & 24.64 \\
\midrule[1.5pt]
\multicolumn{7}{@{}l}{\textit{CLIP ViT-B/16}} \\
\quad Global & 38.39 & 49.46 & \textbf{37.65} & 42.01 & 45.48 & 41.13 \\
\quad Patch  & 54.88 & \textbf{46.73} & 61.89 & 71.96 & 78.49 & 59.36 \\
\midrule
\quad Global\,+\,Patch & 31.63 & \textbf{34.20} & 35.35 & 36.37 & 36.98 & 35.64 \\
\bottomrule
\end{tabular}
\end{table}

We test which covariance directions carry each detector's OOD evidence. Using the directional energies before the plotting normalizations in Section~\ref{subsec:representation-diagostics}, $-s_b(x)=\sum_{i=1}^{d} e_{b,i}(x)$, where each $e_{b,i}(x)$ uses the regularized eigenvalue $\widetilde\lambda_{b,i}$. Restricting this sum to a subset of directions isolates their evidence. We split the 768 eigen-directions of $\widetilde\Sigma_b$ into quartiles Q1 (largest regularized eigenvalues) to Q4 (smallest) and score every image in both branches using one quartile at a time. The nearest class is fixed by the full detector, and each threshold is re-calibrated at 95\% ID TPR.

Table~\ref{tab:subspace_ablation} reports mean FPR95 over the five OpenOOD datasets with ImageNet-1K as ID. In the global branch, Q1 is the weakest quartile for both ViT-B/16 and CLIP ViT-B/16 (60.51\% and 49.46\%), performing worse than the corresponding random controls (33.62\% and 41.13\%). The strongest global quartile differs between backbones: Q4 numerically matches the full global score on ViT-B/16 (27.63\% versus 27.68\%), whereas Q2 performs best on CLIP ViT-B/16 (37.65\%). Thus, global OOD discrimination is not uniformly concentrated in the lowest-variance directions, although the highest-variance quartile is consistently the least effective.

The patch branch exhibits a clearer ordering: FPR95 increases monotonically from Q1 to Q4, from 39.04\% to 56.99\% on ViT-B/16 and from 46.73\% to 78.49\% on CLIP ViT-B/16. Q1 also outperforms the corresponding random controls (40.92\% and 59.36\%). For CLIP ViT-B/16, Q1 improves upon the full patch score by 8.15~pp, demonstrating that including additional directions need not improve standalone patch discrimination.

The fusion results evaluate whether these eigenspaces provide evidence complementary to global scoring. Adding the Q1 patch score reduces global-only FPR95 from 27.68\% to 23.93\% on ViT-B/16 and from 38.39\% to 34.20\% on CLIP ViT-B/16. Q1 yields the lowest fused FPR95 among the quartiles on both backbones and improves upon the random controls by 0.71 and 1.44~pp, respectively. Nevertheless, \ours remains strongest, achieving 22.13\% and 31.63\%, respectively. Notably, on CLIP ViT-B/16, the full patch score produces better fusion despite its weaker standalone performance relative to Q1. These results identify high-variance patch directions as a useful source of complementary OOD evidence, while emphasizing the use of the full patch score under the evaluated uniform-fusion rule.

\subsection{Complementary OOD Detection}
\label{app:complimentarity}

\begin{figure*}[t]
\centering
\includegraphics[width=\textwidth]{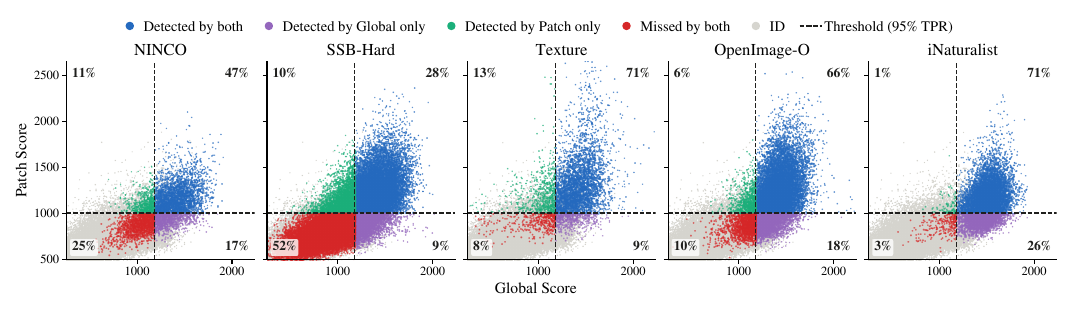}
\caption{\textbf{Complementary global and patch detections in ViT-B/16.} ImageNet-1K calibration. Each point represents an image sample, gray points are ID images, and colored points are OOD images from the indicated dataset.
The axes show positive squared Mahalanobis distances (higher is more OOD like). Solid threshold lines separately accept 95\% of ID validation images. Green: detected only by the patch descriptor; purple: only by the global; blue: by both; red: by neither. Quadrant percentages are fractions of all OOD images in the corresponding dataset.}
\label{fig:patch_fpr_grid_in1k_vitb16}
\end{figure*}

\begin{figure*}[t]
\centering
\includegraphics[width=\textwidth]{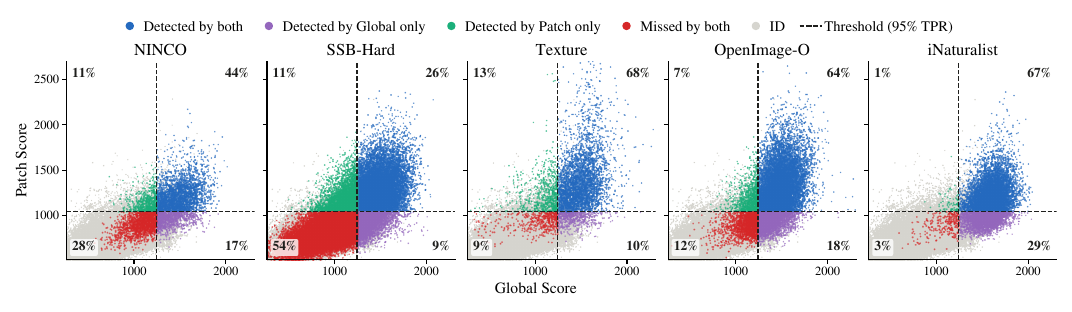}
\caption{\textbf{Complementary global and patch detections in ViT-B/16.} ImageNet-LT calibration.}
\label{fig:patch_fpr_grid_inlt_vitb16}
\end{figure*}

Figures~\ref{fig:patch_fpr_grid_in1k_vitb16}, and~\ref{fig:patch_fpr_grid_inlt_vitb16} extend the complementary detection analysis presented in Section~\ref{sec:patch_analysis} to all five OOD datasets. Each score is thresholded separately to accept 95\% of ID validation images. The upper-left and lower-right quadrants contain OOD inputs detected exclusively by the patch and global scores, respectively. The reported percentages are relative to all OOD inputs in each dataset. Under ImageNet-1K calibration, patch-exclusive detections account for 13\% of Texture images. Under ImageNet-LT calibration, they account for 11\% of NINCO and 13\% of Texture images on ViT-B/16. Table~\ref{tab:patch_complementarity_across_maha_variants_lt} shows OOD detection performance with patch augmentation for ImageNet-LT. The complementary detection patterns of patch descriptors therefore extend across OOD datasets and calibrations.

\begin{table*}[t]
\centering
\caption{Patch complementarity across parametric and non-parametric distance-based OOD methods with ImageNet-LT as ID. FPR95 ($\downarrow$, \%). + Patch adds confidence scores computed on the patch representation to each baseline. \colorbox{patchgreen}{Green} indicates improvement over the baseline.}
\label{tab:patch_complementarity_across_maha_variants_lt}
\footnotesize
\renewcommand{\arraystretch}{1.15}
\setlength{\tabcolsep}{2pt}
\begin{tabular}{lccccc|c|ccccc|c|ccccc|c|ccccc|c}
\toprule
Model & \multicolumn{6}{c}{ViT-B/16} & \multicolumn{6}{c}{CLIP ViT-B/16} & \multicolumn{6}{c}{DeiT-3-B/16} & \multicolumn{6}{c}{EVA-02-Ti/14} \\
\cmidrule(lr){2-7}\cmidrule(lr){8-13}\cmidrule(lr){14-19}\cmidrule(lr){20-25}
Dataset & NIN & SSB & TxT & OpO & iNat & Avg & NIN & SSB & TxT & OpO & iNat & Avg & NIN & SSB & TxT & OpO & iNat & Avg & NIN & SSB & TxT & OpO & iNat & Avg \\
\midrule
KNN~\cite{sun2022knn} & 65.0 & 82.4 & 38.3 & 43.7 & 24.9 & 50.8 & 66.7 & 81.7 & 43.3 & 37.3 & 31.5 & 52.1 & 79.6 & 89.7 & 57.3 & 65.6 & 70.5 & 72.5 & 75.6 & 86.4 & 58.1 & 56.0 & 51.2 & 65.5 \\
\quad{+ Patch} & \improved{62.5} & \improved{80.5} & \improved{32.0} & \improved{37.2} & \improved{21.5} & \improved{46.8} & \improved{65.0} & \improved{81.2} & \improved{36.5} & \improved{34.6} & \improved{29.7} & \improved{49.4} & \improved{78.4} & \improved{89.3} & \improved{52.3} & \improved{63.4} & \improved{68.5} & \improved{70.4} & \improved{73.8} & \improved{85.5} & \improved{50.6} & \improved{52.0} & \improved{46.8} & \improved{61.8} \\
\midrule[1.5pt]
Maha~\cite{lee2018simple} & 35.1 & 60.2 & 21.6 & 15.0 & 2.1 & 26.8 & 61.6 & 75.8 & 43.0 & 27.4 & 14.3 & 44.4 & 69.3 & 84.6 & 59.5 & 42.6 & 27.9 & 56.8 & 67.9 & 80.9 & 49.4 & 40.2 & 20.7 & 51.8 \\
\quad{+ Patch} & \improved{32.7} & 60.4 & \improved{15.4} & \improved{12.6} & 2.2 & \improved{24.7} & \improved{58.6} & 76.8 & \improved{30.9} & \improved{24.8} & \improved{13.7} & \improved{40.9} & 69.8 & 84.9 & \improved{58.4} & \improved{42.5} & 29.2 & 57.0 & \improved{62.7} & \improved{77.9} & \improved{37.9} & \improved{34.7} & \improved{16.1} & \improved{45.9} \\

\midrule
Maha++~\cite{mueller2025mahalanobisPP} & 39.2 & 64.8 & 22.0 & 18.5 & 3.5 & 29.6 & 57.5 & 72.8 & 37.6 & 25.0 & 11.3 & 40.9 & 63.2 & 79.5 & 52.6 & 39.2 & 22.3 & 51.4 & 65.9 & 78.9 & 43.8 & 38.0 & 18.2 & 49.0 \\
\quad{+ Patch} & \improved{31.0} & \improved{58.4} & \improved{11.7} & \improved{14.9} & \improved{3.4} & \improved{23.9} & \improved{50.2} & \improved{71.2} & \improved{19.5} & \improved{18.8} & \improved{9.3} & \improved{33.8} & \improved{61.0} & \improved{78.4} & \improved{41.1} & \improved{35.4} & \improved{20.7} & \improved{47.3} & \improved{58.0} & \improved{73.6} & \improved{28.5} & \improved{31.2} & \improved{12.5} & \improved{40.8} \\
\midrule
rMaha++~\cite{ren2021simple} & 39.2 & 64.8 & 22.0 & 18.6 & 3.5 & 29.6 & 57.4 & 72.8 & 37.6 & 24.9 & 11.3 & 40.8 & 62.2 & 78.3 & 51.3 & 39.3 & 22.0 & 50.6 & 65.9 & 78.9 & 43.8 & 38.0 & 18.2 & 49.0 \\
\quad{+ Patch} & \improved{31.0} & \improved{58.4} & \improved{11.7} & \improved{14.9} & \improved{3.4} & \improved{23.9} & \improved{49.7} & \improved{70.8} & \improved{19.0} & \improved{18.4} & \improved{9.0} & \improved{33.4} & \improved{59.2} & \improved{77.1} & \improved{39.3} & \improved{35.1} & \improved{20.3} & \improved{46.2} & \improved{57.9} & \improved{73.6} & \improved{28.5} & \improved{31.2} & \improved{12.4} & \improved{40.7} \\

\midrule[1.5pt]
X-Maha~\cite{xmahalanobis2025} & 33.9 & 64.9 & 7.9 & 15.0 & 3.1 & 25.0 & 56.2 & 78.1 & 27.7 & 28.4 & 13.8 & 40.9 & 69.0 & 83.7 & 49.7 & 55.2 & 38.0 & 59.1 & 62.4 & 79.9 & 19.1 & 31.2 & 19.4 & 42.4 \\
\quad{+ Patch} & \improved{31.0} & \improved{59.4} & \improved{6.9} & 15.7 & 4.2 & \improved{23.4} & \improved{49.2} & \improved{76.4} & \improved{13.4} & \improved{21.2} & \improved{11.8} & \improved{34.4} & \improved{64.4} & \improved{81.4} & \improved{33.3} & \improved{44.9} & \improved{32.8} & \improved{51.4} & \improved{56.5} & \improved{74.5} & \improved{15.3} & \improved{30.4} & \improved{14.5} & \improved{38.3} \\
\bottomrule
\end{tabular}
\end{table*}

\subsection{Illustrative Examples}
\label{app:qualitative_examples}

\begin{figure*}[t]
\centering
\includegraphics[width=\textwidth]{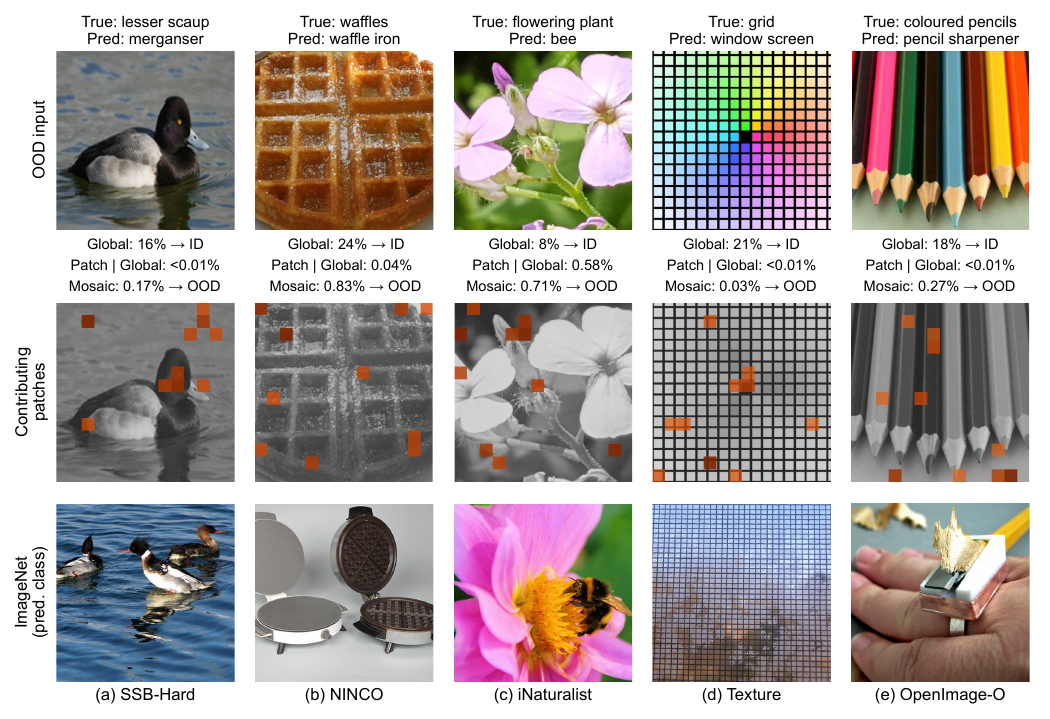}
\caption{\textbf{OOD examples missed by the global score but detected after adding patch evidence.} (ViT-B/16, ImageNet-1K as ID).
  \textbf{Top:} Input images, true classes, and classifier top-1 predictions. Below each image, we report the ID percentile for each score, defined as the fraction of ImageNet-1K validation images assigned
  a lower ID-conformity score. At the 95\%-TPR operating point, images above the 5\% threshold are considered as ID. \emph{Global} score assigns all five examples ID percentiles of 8--24\%, accepting them as ID,
  whereas combining patch evidence (\ours) detects them as OOD.
  \emph{Patch$\mid$Global} measures how atypical the patch descriptor is given the global descriptor: we predict the patch descriptor from the global descriptor using the correlation learned on ImageNet for
  the predicted class and score the part the prediction misses (the per-image analogue of $\kappa$ in Eq.~\eqref{eq:conditional-patch-kl}). All five examples fall below 0.6\%, i.e., their patch features
  are more atypical, given their global features, than those of over 99\% of ImageNet images.
  \textbf{Middle:} Contributing patches, identified as the 10 patches that contribute most to Patch$\mid$Global.
  \textbf{Bottom:} The most typical ImageNet-1K validation image of the predicted class.
  }
\label{fig:examples}
\end{figure*}

Figure~\ref{fig:examples} illustrates a few examples of complementary OOD detection studied in Section~\ref{sec:patch_analysis}. Mahalanobis++ misclassifies these OOD samples as ID. In contrast, \ours augmenting it with patch features accurately detects them as OOD. The contributing-patch maps highlight the 10 patches that contribute most to Patch$\mid$Global. They indicate where atypical patch responses occur, providing spatial context for the patch evidence.

\section{Extended OOD Detection Results}
\label{app:extended_benchmark}

This section provides the full benchmark comparisons and statistical tests supporting Section~\ref{sec:results}. Each checkpoint result is averaged over the five OpenOOD datasets.

\subsection{OpenOOD with ImageNet-1K}
\begin{table*}[p]
\centering
\caption{\textbf{FPR95 across 50 pretrained checkpoints with ImageNet-1K ID.} Each entry is the mean FPR95 (\%, lower is better) over NINCO, SSB-Hard, Textures, OpenImage-O, and iNaturalist. The final row averages over checkpoints. Bold: best, underline: second-best within each row. Abbreviations: MLS, MaxLogit; KL, KL-Matching; EN, Energy; OD, ODIN; RE, ReAct; SC, SCALE; ASC, AdaSCALE; NNG, NNGuide; M, Mahalanobis; M++, Mahalanobis++; MS, \ours.
Exact checkpoint identifiers appear in Table~\ref{tab:checkpoint_mapping}.}
\label{tab:benchmark_fpr95_imgnet1k}
\footnotesize
\renewcommand{\arraystretch}{1.10}
\setlength{\tabcolsep}{1.30pt}
\begin{tabular}{l|ccccccccccccccccccc}
\toprule
Model & MSP & MLS & KL & EN & GEN & OD & RE & SC & ASC & ViM & fDBD & NNG & NCI & NECO & KNN & KPCA & M & M++ & \textbf{MS} \\
\midrule
DeiT-T16-1k & 75.86 & 72.55 & 73.81 & 70.33 & 76.50 & 68.20 & 71.16 & 81.76 & 83.42 & 69.62 & 82.57 & 73.93 & 85.15 & \underline{55.67} & 79.30 & 84.35 & 80.90 & 60.45 & \textbf{48.79} \\
DeiT3-S16-1k@384 & 56.30 & 51.67 & 57.48 & 53.59 & 45.95 & 74.36 & 57.83 & 77.82 & 50.60 & \textbf{42.91} & 53.65 & 49.00 & 56.33 & 51.68 & 69.23 & 74.20 & 52.16 & 46.11 & \underline{45.49} \\
DeiT3-S16-22k@384 & 60.14 & 53.92 & 59.72 & 52.76 & 47.22 & 80.43 & 49.85 & 70.72 & 52.33 & 47.22 & 53.93 & 46.30 & 53.30 & 52.88 & 49.33 & 58.84 & 49.90 & \underline{42.08} & \textbf{39.36} \\
DeiT3-B16-1k & 60.47 & 61.49 & 58.41 & 74.63 & 49.42 & 75.21 & 78.94 & 64.39 & 58.77 & \underline{47.01} & 57.51 & 66.79 & 59.91 & 60.16 & 73.33 & 73.06 & 56.03 & 50.41 & \textbf{45.97} \\
DeiT3-B16-1k@384 & 59.25 & 63.89 & 56.23 & 81.95 & 45.40 & 77.63 & 88.21 & 59.75 & 60.87 & \underline{44.17} & 54.28 & 70.74 & 57.66 & 61.25 & 65.74 & 66.11 & 51.11 & 46.47 & \textbf{43.06} \\
DeiT3-B16-22k & 58.60 & 54.47 & 57.36 & 55.73 & 43.00 & 75.03 & 49.66 & 47.94 & 49.23 & 45.69 & 47.89 & 41.89 & 47.42 & 59.31 & 44.40 & 59.30 & 44.66 & \underline{34.75} & \textbf{31.14} \\
DeiT3-B16-22k@384 & 55.51 & 51.65 & 52.65 & 54.31 & 38.56 & 75.85 & 45.46 & 47.97 & 45.04 & 40.77 & 41.84 & 37.81 & 41.98 & 58.51 & 39.61 & 55.17 & 39.41 & \underline{32.03} & \textbf{28.76} \\
DeiT3-L16-1k@384 & 59.85 & 63.58 & 54.76 & 80.17 & 44.48 & 85.10 & 89.30 & 81.84 & 61.40 & 45.55 & 51.75 & 72.30 & 56.27 & 64.70 & 53.36 & 51.23 & 44.89 & \underline{39.33} & \textbf{36.27} \\
DeiT3-L16-22k@384 & 54.66 & 46.37 & 50.38 & 44.98 & 34.08 & 71.74 & 37.70 & 50.27 & 42.36 & 35.85 & 37.74 & 32.45 & 37.77 & 57.56 & 34.43 & 46.09 & 34.47 & \underline{29.44} & \textbf{27.14} \\
\midrule
ViT-T16-21k & 70.38 & 57.83 & 62.13 & 54.77 & 64.23 & 51.06 & 47.88 & 63.01 & 59.45 & 50.63 & 58.16 & 70.61 & 59.96 & 48.26 & 75.80 & 78.47 & 55.71 & \underline{47.68} & \textbf{43.85} \\
ViT-T16-21k@384 & 66.60 & 53.11 & 58.05 & 50.93 & 57.89 & 48.04 & \underline{43.25} & 61.52 & 54.04 & 44.52 & 52.77 & 67.79 & 53.83 & 44.18 & 74.27 & 75.83 & 48.19 & 44.42 & \textbf{39.94} \\
ViT-S16-1k & 64.40 & 59.66 & 60.17 & 58.58 & 61.28 & 59.66 & 60.18 & 61.11 & 64.82 & 67.67 & 64.34 & 67.95 & 59.80 & 61.56 & 70.98 & 79.44 & \underline{48.94} & 48.98 & \textbf{38.58} \\
ViT-S16-1k@384 & 60.81 & 54.07 & 56.59 & 53.00 & 55.11 & 58.68 & 54.72 & 55.27 & 59.38 & 62.10 & 59.33 & 62.44 & 53.91 & 56.43 & 66.93 & 76.34 & \underline{44.86} & 44.90 & \textbf{35.28} \\
ViT-S16-21k & 56.60 & 41.21 & 52.22 & 38.45 & 46.08 & 41.02 & 41.98 & 37.44 & 57.51 & 32.82 & 43.60 & 48.95 & 41.83 & 33.01 & 55.08 & 69.69 & 36.53 & \underline{31.37} & \textbf{26.79} \\
ViT-S16-21k@384 & 51.30 & 34.56 & 46.76 & 32.58 & 37.99 & 37.24 & 35.06 & 31.65 & 51.59 & 29.14 & 36.63 & 40.76 & 34.74 & \underline{29.08} & 51.16 & 66.51 & 32.85 & 29.29 & \textbf{24.97} \\
ViT-B8-21k & 41.18 & 29.07 & 39.78 & 28.40 & 29.91 & 33.17 & 25.80 & 30.72 & 28.76 & 27.52 & 31.08 & 41.38 & 26.64 & 25.77 & 56.93 & 68.78 & \underline{24.39} & 28.10 & \textbf{22.05} \\
ViT-B8-21k-AR2 & 58.25 & 51.08 & 55.24 & 49.18 & 41.41 & 70.85 & 38.32 & 96.18 & 42.27 & 46.62 & 46.06 & 43.29 & 46.08 & 39.05 & 49.29 & 63.19 & 44.62 & \underline{38.06} & \textbf{36.24} \\
ViT-B16-1k & 63.83 & 59.69 & 59.33 & 59.21 & 61.02 & 56.97 & 55.85 & 61.23 & 58.45 & 63.11 & 63.07 & 62.97 & 60.57 & 62.36 & 64.91 & 72.72 & 49.33 & \underline{47.75} & \textbf{40.41} \\
ViT-B16-1k@384 & 61.35 & 55.92 & 57.35 & 54.98 & 56.46 & 55.95 & 51.72 & 57.27 & 53.18 & 57.29 & 59.41 & 58.78 & 56.16 & 58.28 & 61.59 & 69.51 & 46.10 & \underline{45.03} & \textbf{38.45} \\
ViT-B16-21k & 46.08 & 34.06 & 44.25 & 33.09 & 35.98 & 35.29 & 35.32 & 30.95 & 37.83 & 26.18 & 35.84 & 45.22 & 32.29 & 28.08 & 53.81 & 67.36 & \underline{25.03} & 27.68 & \textbf{22.13} \\
ViT-B16-21k-AR2 & 54.95 & 47.00 & 57.05 & 45.36 & 42.31 & 58.38 & 40.57 & 84.89 & 44.68 & 53.63 & 50.82 & 41.45 & 46.47 & \underline{33.50} & 46.87 & 70.86 & 53.91 & 37.87 & \textbf{31.62} \\
ViT-B16-21k-MIIL & 47.45 & 38.09 & 46.78 & 34.15 & 37.53 & 45.88 & 33.82 & 34.25 & 38.33 & 37.37 & 44.07 & 36.91 & 40.10 & \underline{28.00} & 44.48 & 71.60 & 47.16 & 29.84 & \textbf{23.83} \\
ViT-B16-21k-orig & 44.13 & 32.42 & 45.13 & 29.96 & 37.84 & 35.16 & 30.12 & 29.33 & 35.89 & 28.37 & 35.13 & 34.53 & 35.12 & 28.12 & 38.02 & 65.18 & 30.45 & \underline{26.95} & \textbf{22.28} \\
ViT-B16-21k-orig@384 & 40.12 & 27.57 & 40.30 & 25.77 & 31.76 & 33.87 & 25.99 & 25.34 & 31.39 & 24.71 & 30.24 & 30.04 & 29.83 & 24.30 & 33.89 & 61.49 & 26.18 & \underline{23.89} & \textbf{19.50} \\
ViT-B16-21k@384 & 42.19 & 29.58 & 39.72 & 28.46 & 30.47 & 33.28 & 29.16 & 27.59 & 32.62 & 23.88 & 30.84 & 39.02 & 26.77 & 25.12 & 50.21 & 63.47 & \underline{22.89} & 25.17 & \textbf{19.67} \\
ViT-L16-21k & 39.71 & 29.21 & 38.34 & 28.59 & 30.02 & 29.34 & 24.33 & 31.31 & 31.52 & 22.65 & 29.64 & 40.19 & 27.07 & 26.34 & 49.84 & 65.30 & \underline{20.13} & 23.01 & \textbf{18.26} \\
ViT-L16-21k@384 & 36.87 & 24.61 & 34.79 & 24.09 & 24.71 & 27.53 & 21.16 & 25.68 & 30.44 & 19.31 & 25.05 & 34.26 & 22.29 & 22.89 & 46.30 & 62.31 & \underline{18.30} & 20.68 & \textbf{16.03} \\
ViT-L32-21k-orig@384 & 40.31 & 30.34 & 41.98 & 28.56 & 34.57 & 32.19 & 28.48 & 30.81 & 33.22 & 29.55 & 32.25 & 31.02 & 32.11 & 27.48 & 33.24 & 72.38 & 30.34 & \underline{26.07} & \textbf{18.85} \\
\midrule
CLIP-B16-L2B & 54.66 & 54.04 & 51.19 & 59.49 & 45.11 & 79.47 & 57.75 & 51.99 & 49.14 & 41.92 & 48.30 & 45.01 & 48.36 & 45.17 & 48.09 & 66.22 & 42.97 & \underline{38.27} & \textbf{30.54} \\
CLIP-B16-L2B-12k & 41.74 & 36.60 & 43.84 & 37.11 & 32.75 & 57.88 & 34.86 & 41.19 & 34.93 & 35.05 & 37.53 & 30.55 & 35.74 & \underline{26.62} & 35.03 & 67.14 & 42.85 & 27.67 & \textbf{22.09} \\
CLIP-B16-L2B-12k@384 & 40.49 & 37.88 & 42.30 & 40.89 & 31.53 & 64.44 & 36.21 & 47.27 & 34.21 & 35.26 & 35.12 & 29.79 & 33.67 & \underline{24.18} & 34.77 & 69.86 & 40.93 & 27.30 & \textbf{21.77} \\
CLIP-B16-L2B@384 & 53.63 & 53.46 & 49.18 & 59.58 & 42.23 & 83.68 & 55.73 & 49.28 & 46.09 & 37.07 & 43.34 & 38.56 & 43.70 & 40.78 & 41.33 & 60.41 & 38.15 & \underline{34.82} & \textbf{28.71} \\
CLIP-B16-WIT & 55.21 & 53.66 & 52.01 & 57.52 & 44.84 & 81.77 & 56.31 & 49.33 & 49.22 & 43.07 & 49.79 & 44.17 & 49.25 & 40.36 & 47.72 & 65.33 & 42.45 & \underline{38.39} & \textbf{31.63} \\
CLIP-B16-WIT-12k@384 & 41.12 & 36.74 & 41.65 & 37.40 & 31.87 & 61.80 & 35.56 & 43.08 & 35.03 & 36.99 & 36.97 & 29.14 & 35.35 & 29.66 & 32.05 & 64.90 & 42.33 & \underline{27.12} & \textbf{22.03} \\
CLIP-B16-WIT@384 & 55.56 & 54.68 & 51.96 & 59.14 & 44.39 & 85.77 & 56.22 & 48.05 & 47.62 & 40.30 & 47.31 & 41.50 & 46.86 & 40.54 & 44.15 & 60.97 & 39.95 & \underline{35.87} & \textbf{30.65} \\
CLIP-L14-L2B-12k@336 & 30.96 & 25.87 & 34.60 & 24.51 & 23.64 & 45.14 & 23.94 & 23.66 & 24.78 & \underline{20.76} & 26.60 & 21.55 & 25.42 & 24.76 & 29.24 & 60.33 & 27.61 & 21.72 & \textbf{18.76} \\
CLIP-L14-WIT-12k@336 & 47.64 & 42.43 & 44.92 & 44.18 & 34.30 & 69.08 & 43.93 & 39.61 & 38.27 & 32.51 & 38.27 & 34.56 & 38.48 & 35.68 & 40.51 & 53.63 & 33.38 & \underline{31.76} & \textbf{28.40} \\
CLIP-H14-L2B-12k@336 & 31.43 & 26.96 & 35.02 & 25.78 & 23.88 & 46.32 & 25.35 & 34.33 & 25.32 & 21.45 & 28.20 & 22.31 & 26.43 & 25.80 & 30.51 & 53.14 & 26.57 & \underline{21.31} & \textbf{20.98} \\
\midrule
EVA2-T14-22k@336 & 64.36 & 62.65 & 60.09 & 65.78 & 57.34 & 74.29 & 66.36 & 71.96 & 69.36 & 48.79 & 66.05 & 57.22 & 63.71 & 52.07 & 60.31 & 69.22 & 50.59 & \underline{47.67} & \textbf{39.57} \\
EVA2-S14-22k@336 & 51.79 & 49.04 & 49.47 & 53.08 & 41.24 & 70.61 & 52.69 & 54.39 & 49.95 & \underline{34.17} & 48.42 & 39.26 & 46.81 & 38.14 & 43.48 & 61.73 & 36.08 & 34.86 & \textbf{30.16} \\
EVA2-B14-22k-ft22k@448 & 31.84 & 28.15 & 36.56 & 26.20 & 23.65 & 47.69 & 25.54 & 24.38 & 26.58 & 21.14 & 27.90 & 24.61 & 27.03 & \underline{18.98} & 28.91 & 55.79 & 24.87 & 20.27 & \textbf{17.41} \\
EVA2-B14-22k@448 & 42.61 & 37.97 & 40.98 & 39.37 & 29.68 & 60.12 & 39.51 & 37.07 & 35.41 & \underline{22.39} & 35.00 & 28.13 & 35.04 & 28.33 & 31.97 & 48.92 & 24.25 & 23.87 & \textbf{21.28} \\
EVA2-L14-M-ft22k@448 & 26.43 & 23.67 & 31.06 & 22.02 & 19.53 & 33.76 & 21.76 & 23.71 & 22.20 & 16.98 & 23.13 & 21.29 & 23.11 & 18.51 & 24.93 & 49.81 & 18.83 & \underline{16.75} & \textbf{15.29} \\
EVA2-L14-M@448 & 39.22 & 36.18 & 38.43 & 37.90 & 25.02 & 54.75 & 38.04 & 37.42 & 34.69 & \textbf{18.26} & 32.75 & 24.93 & 32.49 & 27.49 & 28.48 & 46.02 & 20.58 & 20.53 & \underline{19.37} \\
\midrule
BEiTv2-B16-1k & 55.99 & 53.54 & 54.62 & 58.54 & 45.30 & 76.86 & 53.73 & 84.25 & 51.60 & 42.66 & 50.65 & 46.49 & 50.12 & 61.90 & 49.32 & 69.02 & 45.52 & \underline{35.45} & \textbf{31.44} \\
\midrule
Swin-T-1k & 66.66 & 67.16 & 62.82 & 74.07 & 62.42 & 82.85 & 71.94 & 71.63 & 68.31 & 55.49 & 69.18 & 65.14 & 67.99 & 82.41 & 71.48 & 82.28 & 62.17 & \underline{42.58} & \textbf{33.62} \\
SwinV2-S-1k@256 & 60.87 & 60.60 & 58.83 & 67.81 & 52.26 & 80.37 & 61.69 & 99.28 & 60.03 & 50.57 & 60.22 & 53.49 & 59.38 & 86.97 & 57.98 & 72.74 & 51.96 & \underline{38.53} & \textbf{32.73} \\
SwinV2-B-1k@256 & 61.93 & 59.93 & 59.22 & 65.75 & 49.37 & 80.17 & 57.63 & 59.07 & 57.61 & 49.41 & 56.33 & 50.71 & 56.05 & 86.99 & 54.36 & 68.17 & 47.53 & \underline{39.70} & \textbf{37.38} \\
SwinV2-B-22k@384 & 43.08 & 34.87 & 45.03 & 35.04 & 31.35 & 62.93 & 30.34 & 72.97 & 34.00 & 35.28 & 37.89 & 31.89 & 34.28 & 48.80 & 39.57 & 66.35 & 41.21 & \underline{26.35} & \textbf{22.08} \\
SwinV2-L-22k@384 & 39.90 & 33.98 & 41.70 & 35.50 & 30.91 & 61.30 & 30.70 & 71.38 & 33.58 & 38.66 & 37.05 & 31.54 & 33.25 & 38.23 & 38.47 & 73.93 & 41.48 & \underline{24.29} & \textbf{20.28} \\
\midrule
\textbf{Average} & 51.29 & 45.57 & 49.64 & 47.06 & 41.28 & 59.76 & 45.35 & 51.87 & 45.55 & 38.88 & 44.91 & 44.01 & 43.88 & 42.92 & 48.90 & 65.49 & 40.03 & \underline{34.06} & \textbf{29.22} \\
\bottomrule
\end{tabular}
\end{table*}

\begin{table*}[p]
\centering
\caption{\textbf{AUROC across 50 pretrained checkpoints with ImageNet-1K ID.} (\%, higher is better).}
\label{tab:benchmark_auroc_imgnet1k}
\footnotesize
\renewcommand{\arraystretch}{1.15}
\setlength{\tabcolsep}{1.30pt}
\begin{tabular}{l|ccccccccccccccccccc}
\toprule
Model & MSP & MLS & KL & EN & GEN & OD & RE & SC & ASC & ViM & fDBD & NNG & NCI & NECO & KNN & KPCA & M & M++ & \textbf{MS} \\
\midrule
DeiT-T16-1k & 78.21 & 79.66 & 77.92 & 78.87 & 80.82 & 76.96 & 78.78 & 71.56 & 71.00 & 81.64 & 75.40 & 80.99 & 73.05 & \underline{84.95} & 76.46 & 76.57 & 75.27 & 83.77 & \textbf{86.92} \\
DeiT3-S16-1k@384 & 84.47 & 84.97 & 84.86 & 84.07 & 88.03 & 68.80 & 83.18 & 70.98 & 86.60 & 88.49 & 86.84 & 86.64 & 85.82 & 83.81 & 83.26 & 84.63 & 88.11 & \underline{89.08} & \textbf{89.10} \\
DeiT3-S16-22k@384 & 80.65 & 79.90 & 82.38 & 79.07 & 85.63 & 65.81 & 81.62 & 68.29 & 85.77 & 87.37 & 85.93 & 87.85 & 85.72 & 80.72 & 86.24 & 87.99 & 88.14 & \underline{89.72} & \textbf{90.25} \\
DeiT3-B16-1k & 83.38 & 81.90 & 84.03 & 78.12 & 87.14 & 68.72 & 75.50 & 80.96 & 84.01 & 87.57 & 85.43 & 81.99 & 84.13 & 80.10 & 80.76 & 82.60 & 87.07 & \underline{87.92} & \textbf{88.79} \\
DeiT3-B16-1k@384 & 83.78 & 79.39 & 85.10 & 69.82 & 87.91 & 65.19 & 63.50 & 83.32 & 82.81 & 88.02 & 86.45 & 79.44 & 85.00 & 74.10 & 83.45 & 84.70 & 88.39 & \underline{89.18} & \textbf{89.84} \\
DeiT3-B16-22k & 81.86 & 78.86 & 83.51 & 75.79 & 87.20 & 59.04 & 81.87 & 83.55 & 86.78 & 89.48 & 86.96 & 89.29 & 87.06 & 79.26 & 88.11 & 88.60 & 89.69 & \underline{91.51} & \textbf{92.38} \\
DeiT3-B16-22k@384 & 82.73 & 78.74 & 85.28 & 75.18 & 87.77 & 56.60 & 82.59 & 82.61 & 88.74 & 90.98 & 89.03 & 90.56 & 88.90 & 79.01 & 89.94 & 90.03 & 91.25 & \underline{92.52} & \textbf{93.36} \\
DeiT3-L16-1k@384 & 83.22 & 80.83 & 84.53 & 76.94 & 88.12 & 61.45 & 66.56 & 72.71 & 83.33 & 87.41 & 87.03 & 80.70 & 85.65 & 76.46 & 84.92 & 85.90 & 89.23 & \underline{90.13} & \textbf{90.91} \\
DeiT3-L16-22k@384 & 84.67 & 83.12 & 85.10 & 81.93 & 89.74 & 60.11 & 87.08 & 80.63 & 89.08 & 92.28 & 89.78 & 91.71 & 89.70 & 79.27 & 91.37 & 91.16 & 92.36 & \underline{93.31} & \textbf{93.92} \\
\midrule
ViT-T16-21k & 80.12 & 85.45 & 81.16 & 85.81 & 84.18 & 86.26 & 87.19 & 83.52 & 82.71 & 86.80 & 85.82 & 80.35 & 84.76 & \textbf{87.69} & 76.14 & 78.16 & 84.40 & 86.80 & \underline{87.68} \\
ViT-T16-21k@384 & 81.85 & 87.41 & 83.12 & 87.70 & 86.44 & 87.25 & \underline{89.03} & 84.90 & 84.79 & 88.77 & 87.67 & 83.05 & 87.00 & \textbf{89.36} & 79.02 & 81.30 & 87.65 & 88.38 & 89.01 \\
ViT-S16-1k & 82.52 & 85.02 & 81.93 & 85.12 & 85.38 & 81.83 & 84.84 & 84.54 & 82.10 & 80.72 & 83.76 & 82.16 & 85.16 & 82.50 & 78.20 & 79.33 & \underline{87.16} & 87.01 & \textbf{89.27} \\
ViT-S16-1k@384 & 83.90 & 86.65 & 83.28 & 86.77 & 87.13 & 81.75 & 86.50 & 86.16 & 83.70 & 83.07 & 85.28 & 84.17 & 86.89 & 84.66 & 80.65 & 81.97 & \underline{88.61} & 88.47 & \textbf{90.42} \\
ViT-S16-21k & 84.71 & 90.30 & 84.81 & 90.73 & 89.41 & 89.74 & 90.28 & 90.76 & 85.12 & 92.00 & 89.64 & 88.36 & 90.14 & \underline{92.29} & 85.51 & 83.80 & 90.72 & 91.77 & \textbf{92.63} \\
ViT-S16-21k@384 & 86.31 & 92.11 & 86.42 & 92.45 & 91.43 & 90.90 & 92.10 & 92.47 & 87.04 & 93.16 & 91.43 & 90.67 & 92.08 & \textbf{93.40} & 87.63 & 86.17 & 91.91 & 92.64 & \underline{93.30} \\
ViT-B8-21k & 89.23 & 93.30 & 88.33 & 93.46 & 93.26 & 91.49 & \underline{94.13} & 92.71 & 93.32 & 93.77 & 92.95 & 90.58 & \textbf{94.18} & 93.90 & 85.58 & 85.07 & 93.80 & 92.74 & 93.84 \\
ViT-B8-21k-AR2 & 83.70 & 83.34 & 84.72 & 82.22 & 89.38 & 69.71 & 88.37 & 38.16 & 89.28 & 87.29 & 87.40 & 89.12 & 87.47 & 88.50 & 87.06 & 87.74 & 89.20 & \underline{90.68} & \textbf{90.81} \\
ViT-B16-1k & 82.96 & 85.94 & 82.11 & 86.04 & 85.92 & 84.02 & 86.69 & 85.10 & 85.57 & 84.34 & 85.09 & 84.29 & 85.82 & 84.03 & 81.59 & 83.07 & 87.67 & \underline{87.82} & \textbf{89.22} \\
ViT-B16-1k@384 & 83.81 & 87.08 & 82.90 & 87.23 & 87.12 & 83.22 & 87.79 & 86.30 & 87.11 & 86.17 & 86.30 & 85.77 & 87.05 & 85.33 & 83.33 & 84.92 & 88.80 & \underline{88.93} & \textbf{90.25} \\
ViT-B16-21k & 87.78 & 92.07 & 87.00 & 92.28 & 91.97 & 91.05 & 91.73 & 92.66 & 91.06 & \textbf{93.91} & 91.83 & 89.40 & 92.94 & 93.28 & 85.92 & 85.24 & 93.73 & 92.82 & \underline{93.85} \\
ViT-B16-21k-AR2 & 84.68 & 85.71 & 84.16 & 84.95 & 88.93 & 78.35 & 87.69 & 61.40 & 87.03 & 86.11 & 84.86 & 89.31 & 86.35 & \underline{90.96} & 86.99 & 85.17 & 87.00 & 90.57 & \textbf{91.52} \\
ViT-B16-21k-MIIL & 88.11 & 90.55 & 86.97 & 91.17 & 91.42 & 85.40 & 91.49 & 90.89 & 90.55 & 92.07 & 89.46 & 91.54 & 90.83 & \underline{93.38} & 88.71 & 85.83 & 89.80 & 92.88 & \textbf{93.79} \\
ViT-B16-21k-orig & 88.36 & 93.06 & 86.00 & 93.48 & 91.47 & 90.53 & 93.42 & 93.58 & 91.46 & 93.80 & 92.37 & 92.26 & 92.42 & 93.47 & 90.75 & 87.36 & 93.06 & \underline{93.87} & \textbf{94.54} \\
ViT-B16-21k-orig@384 & 89.46 & 93.98 & 87.46 & 94.28 & 92.80 & 90.19 & 94.23 & 94.35 & 92.52 & \underline{94.62} & 93.38 & 93.38 & 93.51 & 94.23 & 92.03 & 88.87 & 94.03 & \underline{94.62} & \textbf{95.27} \\
ViT-B16-21k@384 & 88.87 & 93.27 & 88.25 & 93.45 & 93.31 & 91.51 & 93.20 & 93.48 & 92.22 & \textbf{94.71} & 93.06 & 91.26 & 94.17 & 94.21 & 88.16 & 87.40 & 94.43 & 93.72 & \underline{94.66} \\
ViT-L16-21k & 89.99 & 93.29 & 89.05 & 93.41 & 93.39 & 92.59 & 94.52 & 92.70 & 92.24 & 94.97 & 93.49 & 90.81 & 94.23 & 94.04 & 88.18 & 86.62 & \textbf{95.28} & 94.38 & \underline{95.26} \\
ViT-L16-21k@384 & 90.88 & 94.33 & 90.06 & 94.44 & 94.53 & 93.09 & 95.18 & 94.01 & 91.91 & 95.79 & 94.45 & 92.41 & 95.23 & 94.92 & 89.93 & 88.23 & \underline{95.94} & 95.16 & \textbf{96.01} \\
ViT-L32-21k-orig@384 & 89.84 & 93.33 & 87.88 & 93.63 & 92.22 & 91.29 & 93.65 & 93.25 & 92.54 & 93.79 & 92.94 & 93.22 & 92.96 & 93.68 & 92.43 & 85.40 & 93.18 & \underline{94.22} & \textbf{95.57} \\
\midrule
CLIP-B16-L2B & 83.26 & 79.40 & 85.83 & 75.55 & 86.39 & 59.91 & 77.55 & 82.95 & 87.55 & 89.23 & 87.57 & 88.96 & 87.58 & 86.38 & 86.67 & 86.89 & 89.39 & \underline{90.43} & \textbf{92.05} \\
CLIP-B16-L2B-12k & 88.24 & 87.47 & 88.71 & 86.14 & 91.17 & 72.80 & 88.22 & 82.47 & 91.32 & 92.61 & 90.95 & 92.76 & 91.44 & 92.55 & 90.71 & 87.54 & 90.84 & \underline{93.59} & \textbf{94.58} \\
CLIP-B16-L2B-12k@384 & 88.13 & 86.00 & 89.31 & 82.94 & 91.18 & 67.62 & 86.74 & 77.73 & 91.68 & 92.48 & 91.21 & 92.67 & 91.92 & \underline{93.93} & 90.61 & 87.15 & 91.08 & 93.38 & \textbf{94.48} \\
CLIP-B16-L2B@384 & 83.10 & 77.21 & 86.68 & 72.69 & 86.15 & 54.32 & 75.99 & 82.39 & 88.45 & 90.77 & 88.91 & 90.12 & 88.92 & 88.08 & 88.30 & 88.78 & 90.78 & \underline{91.58} & \textbf{92.82} \\
CLIP-B16-WIT & 83.27 & 79.23 & 85.99 & 75.70 & 86.24 & 58.86 & 77.47 & 87.11 & 88.18 & 89.71 & 87.30 & 88.96 & 87.46 & 88.40 & 86.68 & 87.28 & 89.78 & \underline{90.65} & \textbf{91.93} \\
CLIP-B16-WIT-12k@384 & 88.49 & 87.46 & 89.19 & 86.24 & 91.23 & 71.05 & 88.05 & 81.33 & 91.29 & 92.00 & 90.81 & 93.00 & 91.20 & 91.33 & 91.55 & 88.17 & 90.82 & \underline{93.63} & \textbf{94.57} \\
CLIP-B16-WIT@384 & 81.79 & 75.58 & 85.91 & 71.26 & 84.76 & 53.16 & 74.25 & 86.92 & 88.22 & 90.24 & 87.65 & 89.30 & 87.87 & 88.27 & 87.46 & 88.41 & 90.46 & \underline{91.18} & \textbf{92.31} \\
CLIP-L14-L2B-12k@336 & 90.84 & 90.71 & 90.68 & 90.22 & 92.95 & 78.69 & 90.98 & 91.74 & 93.79 & 95.00 & 93.21 & 94.38 & 93.51 & 92.21 & 92.47 & 89.88 & 93.95 & \underline{95.07} & \textbf{95.67} \\
CLIP-L14-WIT-12k@336 & 85.43 & 82.46 & 87.11 & 80.46 & 88.76 & 63.36 & 80.98 & 86.19 & 90.24 & 92.03 & 89.64 & 91.12 & 89.67 & 88.48 & 88.48 & 89.83 & 91.96 & \underline{92.24} & \textbf{92.92} \\
CLIP-H14-L2B-12k@336 & 90.91 & 90.53 & 90.59 & 89.77 & 93.03 & 77.50 & 90.49 & 84.43 & 93.61 & 94.59 & 92.62 & 93.93 & 93.01 & 92.10 & 92.31 & 91.07 & 94.06 & \underline{95.01} & \textbf{95.02} \\
\midrule
EVA2-T14-22k@336 & 81.54 & 81.10 & 82.24 & 79.40 & 85.30 & 68.43 & 79.27 & 76.73 & 75.71 & \underline{87.55} & 80.33 & 85.30 & 81.64 & 86.94 & 82.04 & 84.69 & 86.82 & 87.49 & \textbf{89.49} \\
EVA2-S14-22k@336 & 84.66 & 82.44 & 86.09 & 79.98 & 88.14 & 63.98 & 80.44 & 79.68 & 85.37 & \underline{91.80} & 85.65 & 89.62 & 86.70 & 90.14 & 87.36 & 88.15 & 91.03 & 91.36 & \textbf{92.57} \\
EVA2-B14-22k-ft22k@448 & 91.26 & 91.20 & 90.70 & 90.63 & 93.59 & 77.57 & 91.59 & 93.65 & 93.51 & \underline{95.38} & 93.03 & 93.84 & 93.35 & 94.55 & 92.55 & 90.77 & 94.31 & 95.26 & \textbf{96.13} \\
EVA2-B14-22k@448 & 88.05 & 86.81 & 88.46 & 85.14 & 91.70 & 69.97 & 85.41 & 87.32 & 91.08 & \underline{94.45} & 90.31 & 92.41 & 90.61 & 91.83 & 90.67 & 90.88 & 93.73 & 93.82 & \textbf{94.74} \\
EVA2-L14-M-ft22k@448 & 92.71 & 92.58 & 92.19 & 91.99 & 94.62 & 83.59 & 92.53 & 89.78 & 94.62 & \underline{96.36} & 94.56 & 94.86 & 93.98 & 94.46 & 93.95 & 92.22 & 95.89 & 96.30 & \textbf{96.73} \\
EVA2-L14-M@448 & 87.65 & 85.36 & 89.83 & 82.13 & 92.29 & 67.77 & 82.09 & 82.47 & 90.24 & \underline{95.49} & 89.80 & 93.28 & 89.92 & 92.27 & 92.27 & 91.77 & 95.05 & 95.07 & \textbf{95.52} \\
\midrule
BEiTv2-B16-1k & 84.09 & 81.79 & 85.17 & 78.98 & 87.69 & 59.56 & 82.47 & 58.22 & 85.91 & 88.72 & 86.55 & 88.00 & 86.89 & 79.26 & 85.92 & 85.93 & 88.91 & \underline{90.74} & \textbf{91.50} \\
\midrule
Swin-T-1k & 81.51 & 79.23 & 83.22 & 75.37 & 84.37 & 61.28 & 78.08 & 79.90 & 82.35 & 86.02 & 82.22 & 83.74 & 82.70 & 75.52 & 79.56 & 78.79 & 84.51 & \underline{88.48} & \textbf{89.69} \\
SwinV2-S-1k@256 & 82.54 & 79.08 & 84.59 & 75.00 & 86.69 & 52.95 & 81.66 & 28.92 & 83.20 & 87.26 & 85.99 & 86.91 & 86.31 & 70.22 & 84.63 & 85.28 & 88.16 & \underline{90.20} & \textbf{90.59} \\
SwinV2-B-1k@256 & 82.54 & 79.56 & 84.03 & 76.15 & 87.35 & 56.39 & 83.00 & 83.05 & 85.08 & 86.27 & 86.36 & 87.39 & 86.30 & 67.99 & 85.98 & 86.56 & 88.99 & \textbf{90.33} & \underline{90.20} \\
SwinV2-B-22k@384 & 88.28 & 88.58 & 88.07 & 87.24 & 91.67 & 66.32 & 90.70 & 61.35 & 91.13 & 92.45 & 90.42 & 91.94 & 91.64 & 85.53 & 89.04 & 87.13 & 90.90 & \underline{93.10} & \textbf{93.70} \\
SwinV2-L-22k@384 & 88.89 & 88.30 & 89.37 & 86.85 & 91.77 & 64.74 & 90.91 & 53.70 & 91.81 & 92.16 & 91.10 & 92.32 & 92.21 & 88.06 & 90.06 & 85.76 & 91.34 & \underline{93.95} & \textbf{94.58} \\
\midrule
\textbf{Average} & 85.54 & 85.71 & 86.05 & 84.16 & 89.18 & 73.65 & 85.43 & 80.87 & 87.89 & 90.43 & 88.60 & 88.92 & 88.86 & 87.20 & 86.83 & 86.34 & 90.37 & \underline{91.55} & \textbf{92.48} \\
\bottomrule
\end{tabular}
\end{table*}
Tables~\ref{tab:benchmark_fpr95_imgnet1k} and~\ref{tab:benchmark_auroc_imgnet1k} provide the ImageNet-1K results for all 50 checkpoints. Beyond the aggregate gains reported in Section~\ref{sec:results}, \ours reduces FPR95 over Maha++ on every checkpoint by 0.33--11.66 pp. \ours achieves the lowest FPR95 among the compared methods on 48 of 50 checkpoints, and improves AUROC over Maha++ on 49 checkpoints. These results extend the main comparison across ViT, DeiT, CLIP, EVA-02, BEiTv2, and Swin models.

\subsection{OpenOOD with ImageNet-LT}
\begin{table*}[p]
\centering
\caption{\textbf{FPR95 across 50 pretrained checkpoints with ImageNet-LT ID.}(\%, lower is better).}
\label{tab:benchmark_fpr95_imgnetlt}
\footnotesize
\renewcommand{\arraystretch}{1.15}
\setlength{\tabcolsep}{1.30pt}
\begin{tabular}{l|ccccccccccccccccccc}
\toprule
Model & MSP & MLS & KL & EN & GEN & OD & RE & SC & ASC & ViM & fDBD & NNG & NCI & NECO & KNN & KPCA & M & M++ & \textbf{MS} \\
\midrule
DeiT-T16-1k & 75.31 & 71.50 & 74.29 & 68.86 & 75.95 & 67.60 & 69.85 & 80.21 & 82.80 & 75.32 & 82.20 & 81.89 & 84.82 & \underline{59.48} & 84.72 & 86.30 & 82.10 & 60.92 & \textbf{49.97} \\
DeiT3-S16-1k@384 & 56.07 & 51.13 & 57.87 & 52.58 & \textbf{45.75} & 73.69 & 56.81 & 77.61 & 50.22 & 47.01 & 53.70 & 49.94 & 56.42 & 51.11 & 67.33 & 77.31 & 53.57 & 47.14 & \underline{46.57} \\
DeiT3-S16-22k@384 & 60.13 & 53.92 & 59.75 & 52.92 & 47.14 & 80.30 & 49.63 & 70.40 & 51.73 & 50.30 & 53.66 & 95.20 & 53.28 & 61.43 & 51.44 & 69.83 & 50.54 & \underline{42.61} & \textbf{40.07} \\
DeiT3-B16-1k & 60.53 & 61.14 & 58.23 & 73.92 & \underline{49.35} & 74.87 & 78.41 & 63.90 & 58.51 & 51.86 & 57.52 & 66.72 & 59.72 & 60.45 & 72.53 & 74.62 & 56.78 & 51.36 & \textbf{47.30} \\
DeiT3-B16-1k@384 & 59.20 & 63.45 & 57.21 & 81.15 & \underline{44.98} & 76.83 & 87.69 & 59.40 & 60.10 & 50.38 & 53.99 & 69.73 & 57.19 & 63.85 & 63.22 & 67.57 & 51.98 & 47.25 & \textbf{43.92} \\
DeiT3-B16-22k & 58.63 & 54.13 & 57.73 & 55.82 & 42.93 & 74.95 & 49.50 & 47.74 & 49.16 & 46.17 & 48.05 & 86.54 & 47.40 & 72.72 & 44.79 & 68.15 & 45.32 & \underline{35.81} & \textbf{32.04} \\
DeiT3-B16-22k@384 & 55.79 & 51.91 & 53.02 & 54.31 & 38.50 & 75.79 & 45.54 & 47.96 & 45.13 & 41.44 & 41.66 & 87.06 & 41.97 & 73.37 & 40.42 & 67.61 & 40.21 & \underline{33.24} & \textbf{29.70} \\
DeiT3-L16-1k@384 & 59.70 & 63.44 & 55.09 & 79.70 & 44.13 & 84.49 & 89.41 & 81.38 & 61.38 & 48.21 & 51.53 & 71.04 & 55.83 & 63.34 & 52.81 & 52.27 & 46.10 & \underline{40.45} & \textbf{37.26} \\
DeiT3-L16-22k@384 & 54.44 & 46.12 & 50.80 & 44.75 & 33.97 & 71.32 & 37.48 & 50.00 & 41.99 & 37.17 & 37.66 & 62.62 & 37.71 & 75.51 & 35.38 & 68.83 & 34.98 & \underline{30.32} & \textbf{28.17} \\
\midrule
ViT-T16-21k & 70.34 & 57.41 & 61.85 & 54.32 & 63.74 & 52.41 & \underline{47.53} & 62.62 & 58.90 & 52.63 & 58.11 & 71.75 & 59.80 & 47.71 & 80.62 & 82.25 & 56.38 & 48.93 & \textbf{44.01} \\
ViT-T16-21k@384 & 66.29 & 52.86 & 57.51 & 51.00 & 57.81 & 48.98 & \underline{43.52} & 61.46 & 54.02 & 46.07 & 52.43 & 69.43 & 53.49 & 44.68 & 76.85 & 80.11 & 49.08 & 45.42 & \textbf{40.86} \\
ViT-S16-1k & 64.59 & 59.44 & 59.68 & 58.54 & 61.04 & 59.37 & 60.18 & 60.71 & 63.56 & 69.09 & 64.45 & 70.24 & 59.93 & 61.70 & 73.73 & 84.17 & \underline{50.29} & 50.46 & \textbf{39.79} \\
ViT-S16-1k@384 & 60.45 & 53.93 & 55.94 & 52.71 & 54.98 & 58.27 & 54.63 & 55.07 & 58.88 & 65.91 & 59.36 & 68.33 & 53.72 & 57.68 & 67.67 & 81.61 & 45.93 & \underline{45.78} & \textbf{36.32} \\
ViT-S16-21k & 56.38 & 41.01 & 51.13 & 38.42 & 46.01 & 41.59 & 41.90 & 37.27 & 56.84 & 34.55 & 43.59 & 53.38 & 41.96 & 33.90 & 59.04 & 79.59 & 38.42 & \underline{33.23} & \textbf{28.03} \\
ViT-S16-21k@384 & 51.45 & 34.63 & 45.95 & 32.98 & 38.12 & 37.36 & 35.33 & 32.04 & 50.86 & 29.70 & 36.23 & 46.35 & 34.38 & 29.97 & 52.05 & 74.57 & 32.85 & \underline{29.42} & \textbf{25.64} \\
ViT-B8-21k & 41.25 & 29.27 & 39.09 & 28.72 & 30.26 & 32.98 & 25.64 & 31.28 & 27.80 & 26.47 & 30.62 & 52.66 & 26.35 & 26.65 & 48.09 & 78.68 & \underline{24.13} & 27.42 & \textbf{22.43} \\
ViT-B8-21k-AR2 & 58.53 & 50.83 & 55.90 & 48.31 & 40.94 & 71.16 & \underline{37.50} & 96.15 & 41.97 & 51.03 & 45.67 & 91.72 & 45.63 & 61.92 & 49.58 & 70.48 & 45.15 & 38.71 & \textbf{36.42} \\
ViT-B16-1k & 63.43 & 59.30 & 59.07 & 58.96 & 60.54 & 56.85 & 55.59 & 60.73 & 57.23 & 65.49 & 62.82 & 70.01 & 60.23 & 62.31 & 66.41 & 77.90 & 50.39 & \underline{48.91} & \textbf{41.76} \\
ViT-B16-1k@384 & 60.89 & 56.14 & 57.11 & 54.89 & 56.78 & 55.84 & 51.89 & 57.30 & 52.41 & 59.16 & 59.42 & 66.95 & 56.23 & 58.78 & 62.56 & 75.66 & 47.97 & \underline{46.25} & \textbf{39.62} \\
ViT-B16-21k & 45.97 & 34.20 & 44.00 & 32.93 & 36.05 & 35.65 & 35.33 & 31.15 & 37.80 & 27.68 & 35.90 & 55.19 & 32.38 & 29.23 & 50.85 & 77.65 & \underline{26.81} & 29.60 & \textbf{23.86} \\
ViT-B16-21k-AR2 & 54.69 & 46.65 & 57.39 & 44.53 & 42.39 & 59.00 & 39.93 & 84.52 & 44.46 & 54.96 & 50.98 & 78.77 & 46.16 & 47.23 & 49.91 & 76.97 & 54.22 & \underline{38.32} & \textbf{32.18} \\
ViT-B16-21k-MIIL & 47.64 & 38.20 & 47.50 & 34.52 & 37.74 & 46.46 & 34.06 & 34.93 & 38.21 & 38.87 & 43.36 & 56.44 & 39.79 & 35.26 & 53.91 & 78.36 & 47.18 & \underline{31.62} & \textbf{25.10} \\
ViT-B16-21k-orig & 43.94 & 32.07 & 44.91 & 29.68 & 37.58 & 35.23 & 29.86 & 28.92 & 35.39 & 29.45 & 35.08 & 37.28 & 35.07 & 28.45 & 41.54 & 72.93 & 31.41 & \underline{28.05} & \textbf{23.20} \\
ViT-B16-21k-orig@384 & 40.23 & 27.32 & 40.39 & 25.47 & 31.53 & 33.84 & 25.61 & 24.96 & 30.72 & 25.38 & 29.92 & 34.07 & 29.44 & 24.76 & 36.83 & 69.15 & 26.72 & \underline{24.32} & \textbf{20.02} \\
ViT-B16-21k@384 & 42.16 & 29.62 & 39.65 & 28.61 & 30.59 & 33.41 & 29.45 & 28.07 & 33.10 & 23.28 & 30.43 & 49.94 & 26.30 & 26.37 & 43.32 & 74.25 & \underline{23.24} & 25.33 & \textbf{20.64} \\
ViT-L16-21k & 39.78 & 29.08 & 37.92 & 28.41 & 30.12 & 29.17 & 24.22 & 31.50 & 30.67 & 23.12 & 29.70 & 55.60 & 27.10 & 27.66 & 44.26 & 78.47 & \underline{22.00} & 25.20 & \textbf{19.68} \\
ViT-L16-21k@384 & 37.25 & 24.91 & 34.80 & 24.62 & 25.24 & 27.81 & 21.65 & 26.21 & 30.29 & 19.79 & 25.38 & 52.92 & 22.61 & 24.56 & 38.65 & 76.29 & \underline{19.20} & 22.20 & \textbf{17.16} \\
ViT-L32-21k-orig@384 & 40.25 & 30.22 & 42.31 & 28.65 & 34.54 & 31.94 & 28.61 & 30.70 & 32.46 & 30.68 & 32.14 & 34.00 & 31.95 & 28.25 & 37.13 & 79.05 & 31.25 & \underline{26.87} & \textbf{19.61} \\
\midrule
CLIP-B16-L2B & 54.76 & 54.13 & 52.10 & 59.78 & 45.43 & 79.81 & 57.75 & 51.82 & 49.16 & 48.34 & 48.34 & 52.07 & 48.22 & 56.72 & 54.17 & 72.60 & 44.77 & \underline{40.53} & \textbf{32.50} \\
CLIP-B16-L2B-12k & 42.55 & 37.83 & 44.41 & 38.23 & 33.25 & 59.45 & 36.02 & 42.37 & 36.77 & 38.53 & 38.09 & 64.90 & 36.38 & 37.41 & 39.09 & 75.98 & 44.19 & \underline{30.64} & \textbf{24.52} \\
CLIP-B16-L2B-12k@384 & 41.16 & 38.66 & 43.80 & 41.78 & 31.92 & 66.34 & 37.11 & 47.75 & 35.99 & 37.39 & 35.67 & 62.95 & 33.95 & 35.32 & 36.65 & 76.36 & 41.85 & \underline{28.97} & \textbf{23.40} \\
CLIP-B16-L2B@384 & 53.76 & 53.71 & 49.28 & 60.31 & 42.67 & 83.92 & 56.35 & 49.55 & 46.58 & 41.63 & 43.70 & 52.86 & 43.70 & 52.20 & 44.54 & 68.04 & 39.69 & \underline{36.08} & \textbf{30.30} \\
CLIP-B16-WIT & 55.66 & 53.58 & 52.55 & 57.53 & 45.40 & 82.18 & 56.12 & 49.45 & 49.05 & 46.04 & 49.81 & 50.89 & 49.12 & 53.00 & 52.10 & 72.27 & 44.45 & \underline{40.86} & \textbf{33.80} \\
CLIP-B16-WIT-12k@384 & 41.92 & 36.79 & 42.51 & 37.33 & 32.01 & 62.24 & 35.15 & 44.00 & 36.28 & 36.94 & 36.24 & 63.26 & 34.93 & 38.94 & 36.73 & 74.04 & 41.91 & \underline{28.97} & \textbf{24.18} \\
CLIP-B16-WIT@384 & 55.72 & 55.11 & 52.11 & 59.68 & 44.75 & 86.14 & 56.74 & 48.55 & 48.31 & 42.43 & 47.45 & 48.69 & 47.20 & 55.72 & 45.15 & 67.50 & 40.91 & \underline{37.18} & \textbf{32.13} \\
CLIP-L14-L2B-12k@336 & 31.81 & 27.36 & 35.71 & 26.12 & 24.64 & 46.07 & 25.65 & 25.70 & 28.18 & \underline{22.70} & 27.74 & 29.71 & 26.46 & 26.80 & 29.98 & 71.67 & 29.58 & 23.65 & \textbf{20.75} \\
CLIP-L14-WIT-12k@336 & 48.01 & 42.88 & 45.19 & 44.55 & 35.16 & 69.38 & 44.15 & 40.05 & 38.62 & 35.69 & 38.74 & 44.06 & 38.70 & 51.06 & 39.30 & 60.70 & 34.63 & \underline{33.62} & \textbf{30.00} \\
CLIP-H14-L2B-12k@336 & 32.80 & 28.53 & 36.19 & 28.00 & 25.50 & 47.64 & 27.47 & 35.22 & 31.64 & 24.24 & 29.93 & 33.51 & 27.86 & 28.26 & 31.54 & 65.49 & 28.70 & \underline{23.62} & \textbf{23.53} \\
\midrule
EVA2-T14-22k@336 & 64.65 & 62.77 & 60.50 & 65.62 & 57.33 & 74.27 & 66.31 & 71.58 & 69.03 & 52.79 & 66.34 & 67.03 & 63.68 & 53.59 & 65.47 & 74.84 & 51.80 & \underline{48.99} & \textbf{40.75} \\
EVA2-S14-22k@336 & 51.89 & 49.04 & 49.62 & 53.17 & 41.52 & 70.69 & 52.85 & 54.76 & 50.25 & 38.30 & 48.28 & 54.12 & 46.52 & 42.27 & 43.52 & 69.67 & 37.16 & \underline{35.89} & \textbf{31.47} \\
EVA2-B14-22k-ft22k@448 & 32.06 & 28.59 & 37.36 & 26.88 & 24.22 & 50.28 & 26.18 & 24.67 & 27.69 & 24.57 & 28.05 & 74.23 & 27.31 & 36.89 & 29.31 & 68.28 & 26.32 & \underline{21.99} & \textbf{19.50} \\
EVA2-B14-22k@448 & 42.72 & 37.89 & 40.89 & 39.31 & 29.69 & 60.04 & 39.40 & 37.15 & 35.39 & 32.81 & 35.16 & 45.77 & 34.93 & 42.62 & 31.56 & 62.63 & 25.60 & \underline{25.19} & \textbf{22.81} \\
EVA2-L14-M-ft22k@448 & 27.53 & 24.49 & 31.71 & 23.01 & 20.91 & 34.93 & 22.89 & 24.71 & 24.78 & 24.36 & 24.68 & 84.45 & 24.04 & 38.04 & 24.80 & 65.15 & 20.71 & \underline{18.86} & \textbf{17.68} \\
EVA2-L14-M@448 & 39.54 & 36.30 & 38.35 & 38.01 & 25.11 & 54.49 & 38.15 & 37.53 & 34.09 & 34.98 & 32.82 & 52.63 & 32.49 & 46.38 & 25.81 & 64.24 & 21.38 & \underline{21.37} & \textbf{20.12} \\
\midrule
BEiTv2-B16-1k & 55.54 & 52.46 & 54.39 & 56.74 & 44.79 & 76.33 & 52.19 & 82.97 & 50.45 & 47.28 & 50.33 & 85.62 & 49.62 & 82.18 & 55.08 & 76.36 & 46.56 & \underline{37.45} & \textbf{32.99} \\

\midrule
Swin-T-1k & 66.16 & 65.81 & 63.99 & 71.81 & 61.23 & 81.97 & 69.59 & 69.05 & 66.94 & 58.53 & 69.10 & 79.23 & 67.75 & 87.59 & 76.78 & 85.47 & 63.96 & \underline{43.71} & \textbf{35.86} \\
SwinV2-S-1k@256 & 60.79 & 59.58 & 60.21 & 66.20 & 51.68 & 79.64 & 60.65 & 99.20 & 59.40 & 53.97 & 60.77 & 90.26 & 59.39 & 96.43 & 61.27 & 77.20 & 53.21 & \underline{39.99} & \textbf{33.88} \\
SwinV2-B-1k@256 & 61.83 & 58.73 & 59.52 & 63.90 & 48.54 & 78.65 & 56.41 & 56.51 & 56.84 & 56.72 & 56.16 & 88.91 & 55.81 & 96.98 & 54.19 & 75.33 & 48.42 & \underline{40.51} & \textbf{37.97} \\
SwinV2-B-22k@384 & 43.26 & 35.24 & 45.58 & 35.15 & 31.05 & 62.28 & 30.97 & 72.74 & 34.97 & 36.79 & 38.03 & 48.70 & 34.80 & 66.73 & 43.35 & 73.11 & 42.08 & \underline{28.68} & \textbf{24.14} \\
SwinV2-L-22k@384 & 40.42 & 35.15 & 42.47 & 36.83 & 31.56 & 60.97 & 32.72 & 71.27 & 35.24 & 41.11 & 38.17 & 41.87 & 34.71 & 54.88 & 40.06 & 78.90 & 43.07 & \underline{27.12} & \textbf{22.42} \\

\midrule

\textbf{Average} & 51.40 & 45.57 & 49.89 & 47.00 & 41.34 & 59.90 & 45.35 & 51.82 & 45.64 & 41.95 & 44.98 & 62.03 & 43.89 & 50.37 & 50.12 & 73.53 & 41.10 & \underline{35.38} & \textbf{30.52} \\

\bottomrule
\end{tabular}
\end{table*}

\begin{table*}[p]
\centering
\caption{\textbf{AUROC across 50 pretrained checkpoints with ImageNet-LT ID.}(\%, higher is better).}
\label{tab:benchmark_auroc_imgnetlt}
\footnotesize
\renewcommand{\arraystretch}{1.15}
\setlength{\tabcolsep}{1.30pt}
\begin{tabular}{l|ccccccccccccccccccc}
\toprule
Model & MSP & MLS & KL & EN & GEN & OD & RE & SC & ASC & ViM & fDBD & NNG & NCI & NECO & KNN & KPCA & M & M++ & \textbf{MS} \\
\midrule
DeiT-T16-1k & 78.40 & 80.09 & 77.99 & 79.64 & 81.17 & 77.41 & 79.51 & 72.40 & 71.28 & 76.37 & 75.50 & 68.17 & 73.24 & 82.98 & 75.40 & 73.25 & 74.53 & \underline{83.18} & \textbf{86.47} \\
DeiT3-S16-1k@384 & 84.67 & 85.21 & 84.85 & 84.41 & 88.33 & 69.22 & 83.60 & 71.19 & 86.89 & 86.36 & 86.93 & 86.48 & 85.88 & 83.14 & 85.78 & 80.97 & 87.76 & \textbf{88.77} & \underline{88.75} \\
DeiT3-S16-22k@384 & 80.64 & 79.96 & 82.18 & 79.17 & 85.68 & 65.80 & 81.74 & 68.53 & 85.93 & 83.22 & 85.96 & 60.86 & 85.76 & 76.10 & 87.39 & 83.74 & 87.82 & \underline{89.39} & \textbf{89.90} \\
DeiT3-B16-1k & 83.50 & 82.09 & 84.17 & 78.46 & 87.34 & 68.95 & 75.76 & 81.21 & 84.40 & 83.71 & 85.52 & 82.12 & 84.22 & 78.35 & 83.29 & 79.55 & 86.74 & \underline{87.55} & \textbf{88.34} \\
DeiT3-B16-1k@384 & 83.94 & 79.71 & 85.09 & 70.47 & 88.19 & 65.71 & 64.07 & 83.45 & 83.48 & 83.61 & 86.59 & 80.04 & 85.12 & 71.60 & 85.72 & 81.78 & 88.08 & \underline{88.86} & \textbf{89.46} \\
DeiT3-B16-22k & 81.84 & 78.86 & 83.58 & 75.81 & 87.22 & 58.95 & 81.97 & 83.62 & 86.86 & 87.48 & 86.97 & 66.81 & 87.08 & 71.65 & 89.06 & 85.36 & 89.43 & \underline{91.21} & \textbf{92.05} \\
DeiT3-B16-22k@384 & 82.65 & 78.65 & 85.21 & 75.09 & 87.74 & 56.34 & 82.60 & 82.61 & 88.85 & 88.59 & 89.06 & 65.97 & 88.95 & 70.69 & 90.53 & 85.97 & 90.98 & \underline{92.20} & \textbf{93.03} \\
DeiT3-L16-1k@384 & 83.22 & 80.86 & 84.59 & 77.03 & 88.14 & 62.01 & 66.43 & 72.83 & 83.49 & 85.12 & 87.03 & 81.08 & 85.66 & 75.17 & 86.75 & 83.80 & 88.86 & \underline{89.75} & \textbf{90.48} \\
DeiT3-L16-22k@384 & 84.76 & 83.32 & 85.17 & 82.20 & 89.87 & 60.69 & 87.33 & 80.92 & 89.31 & 88.82 & 89.84 & 74.38 & 89.79 & 69.42 & 92.00 & 83.69 & 92.11 & \underline{93.02} & \textbf{93.60} \\
\midrule
ViT-T16-21k & 80.18 & 85.57 & 81.73 & 85.94 & 84.32 & 85.86 & 87.28 & 83.75 & 82.88 & 86.01 & 85.87 & 77.53 & 84.88 & \textbf{87.63} & 76.39 & 74.56 & 83.87 & 86.25 & \underline{87.31} \\
ViT-T16-21k@384 & 81.81 & 87.40 & 83.58 & 87.68 & 86.45 & 86.89 & \underline{89.01} & 84.97 & 84.83 & 88.08 & 87.68 & 80.14 & 87.06 & \textbf{89.18} & 79.89 & 77.54 & 87.23 & 87.93 & 88.67 \\
ViT-S16-1k & 82.56 & 85.17 & 82.51 & 85.30 & 85.49 & 82.08 & 85.01 & 84.73 & 82.48 & 77.45 & 83.83 & 73.49 & 85.31 & 80.02 & 80.21 & 75.52 & \underline{86.54} & 86.39 & \textbf{88.72} \\
ViT-S16-1k@384 & 83.88 & 86.79 & 83.77 & 86.92 & 87.19 & 82.08 & 86.66 & 86.35 & 84.15 & 79.03 & 85.34 & 74.54 & 87.04 & 81.73 & 82.60 & 78.08 & \underline{88.05} & 87.92 & \textbf{89.90} \\
ViT-S16-21k & 84.72 & 90.37 & 85.35 & 90.80 & 89.46 & 89.56 & 90.32 & 90.91 & 85.53 & 91.15 & 89.68 & 83.72 & 90.17 & \underline{91.62} & 85.32 & 77.86 & 90.12 & 91.14 & \textbf{92.11} \\
ViT-S16-21k@384 & 86.26 & 92.08 & 86.86 & 92.42 & 91.38 & 90.81 & 92.07 & 92.35 & 87.09 & 92.64 & 91.57 & 87.26 & 92.19 & \underline{92.73} & 87.95 & 81.69 & 91.87 & 92.60 & \textbf{93.15} \\
ViT-B8-21k & 89.29 & 93.26 & 89.01 & 93.41 & 93.26 & 91.45 & \underline{94.18} & 92.51 & 93.62 & 93.68 & 93.12 & 83.88 & \textbf{94.30} & 93.09 & 88.80 & 79.59 & 93.88 & 92.86 & 93.75 \\
ViT-B8-21k-AR2 & 83.64 & 83.44 & 84.56 & 82.48 & 89.53 & 68.70 & 88.55 & 38.28 & 89.58 & 83.50 & 87.64 & 59.24 & 87.73 & 76.87 & 87.94 & 84.78 & 88.92 & \underline{90.30} & \textbf{90.41} \\
ViT-B16-1k & 83.03 & 86.06 & 82.80 & 86.16 & 86.04 & 84.17 & 86.77 & 85.25 & 85.97 & 81.78 & 85.13 & 75.66 & 85.95 & 81.73 & 83.16 & 80.47 & 87.26 & \underline{87.39} & \textbf{88.82} \\
ViT-B16-1k@384 & 83.76 & 87.11 & 83.52 & 87.27 & 87.12 & 83.38 & 87.78 & 86.35 & 87.48 & 83.36 & 86.27 & 76.53 & 87.11 & 82.47 & 84.72 & 82.07 & 88.31 & \underline{88.44} & \textbf{89.77} \\
ViT-B16-21k & 87.75 & 92.08 & 87.50 & 92.30 & 91.96 & 90.98 & 91.74 & 92.65 & 91.13 & 93.20 & 91.84 & 82.70 & 92.96 & 92.22 & 87.56 & 79.64 & \underline{93.23} & 92.21 & \textbf{93.32} \\
ViT-B16-21k-AR2 & 84.72 & 85.94 & 84.09 & 85.39 & 89.09 & 77.84 & 88.05 & 61.64 & 87.40 & 83.97 & 84.94 & 71.44 & 86.48 & 84.70 & 87.24 & 81.94 & 86.69 & \underline{90.26} & \textbf{91.09} \\
ViT-B16-21k-MIIL & 87.98 & 90.40 & 87.16 & 91.00 & 91.31 & 84.97 & 91.37 & 90.70 & 90.61 & 90.43 & 89.62 & 81.27 & 90.97 & 89.08 & 87.61 & 82.20 & 89.58 & \underline{92.40} & \textbf{93.34} \\
ViT-B16-21k-orig & 88.40 & 93.13 & 86.70 & 93.55 & 91.53 & 90.47 & 93.49 & \underline{93.65} & 91.58 & 93.05 & 92.45 & 89.15 & 92.51 & 92.33 & 90.24 & 84.31 & 92.80 & 93.59 & \textbf{94.28} \\
ViT-B16-21k-orig@384 & 89.47 & 94.06 & 88.01 & 94.38 & 92.85 & 90.20 & 94.32 & 94.46 & 92.74 & 93.99 & 93.49 & 89.93 & 93.62 & 93.11 & 91.54 & 86.07 & 93.90 & \underline{94.48} & \textbf{95.11} \\
ViT-B16-21k@384 & 88.79 & 93.20 & 88.72 & 93.38 & 93.24 & 91.43 & 93.15 & 93.33 & 92.13 & \textbf{94.56} & 93.16 & 85.12 & 94.30 & 93.17 & 90.03 & 82.86 & 94.43 & 93.73 & \underline{94.51} \\
ViT-L16-21k & 90.00 & 93.33 & 89.45 & 93.45 & 93.43 & 92.64 & 94.55 & 92.75 & 92.52 & 94.55 & 93.50 & 83.80 & 94.28 & 93.20 & 89.69 & 80.22 & \underline{94.91} & 93.90 & \textbf{94.92} \\
ViT-L16-21k@384 & 90.79 & 94.23 & 90.42 & 94.33 & 94.46 & 92.97 & 95.08 & 93.92 & 92.00 & 95.49 & 94.43 & 85.54 & 95.22 & 94.01 & 91.46 & 82.24 & \underline{95.73} & 94.87 & \textbf{95.76} \\
ViT-L32-21k-orig@384 & 89.85 & 93.36 & 88.24 & 93.66 & 92.26 & 91.35 & 93.68 & 93.30 & 92.72 & 93.25 & 92.97 & 90.24 & 93.01 & 92.58 & 91.55 & 81.56 & 92.94 & \underline{93.98} & \textbf{95.33} \\
\midrule
CLIP-B16-L2B & 83.07 & 79.13 & 85.56 & 75.18 & 86.16 & 59.14 & 77.26 & 82.84 & 87.36 & 87.00 & 87.44 & 80.56 & 87.48 & 80.78 & 87.35 & 84.09 & 88.82 & \underline{89.74} & \textbf{91.36} \\
CLIP-B16-L2B-12k & 87.78 & 86.91 & 88.11 & 85.47 & 90.78 & 70.75 & 87.66 & 81.84 & 90.53 & 91.20 & 90.72 & 78.59 & 91.22 & 87.62 & 90.63 & 83.42 & 90.20 & \underline{92.71} & \textbf{93.78} \\
CLIP-B16-L2B-12k@384 & 87.68 & 85.52 & 88.72 & 82.38 & 90.80 & 65.10 & 86.30 & 77.26 & 90.78 & 91.35 & 91.11 & 78.72 & 91.81 & 88.24 & 91.06 & 83.62 & 90.74 & \underline{92.86} & \textbf{93.95} \\
CLIP-B16-L2B@384 & 82.83 & 76.69 & 86.38 & 71.95 & 85.81 & 53.58 & 75.36 & 81.99 & 88.13 & 88.72 & 88.78 & 79.42 & 88.81 & 81.78 & 89.35 & 86.12 & 90.42 & \underline{91.16} & \textbf{92.34} \\
CLIP-B16-WIT & 83.00 & 78.92 & 85.67 & 75.32 & 85.97 & 58.32 & 77.18 & 86.90 & 87.91 & 87.61 & 87.20 & 81.66 & 87.37 & 81.55 & 87.47 & 84.52 & 89.16 & \underline{89.92} & \textbf{91.19} \\
CLIP-B16-WIT-12k@384 & 88.01 & 87.11 & 88.60 & 85.93 & 90.97 & 69.73 & 87.93 & 80.58 & 90.58 & 91.15 & 91.01 & 78.44 & 91.39 & 86.44 & 91.30 & 84.66 & 90.69 & \underline{93.01} & \textbf{93.85} \\
CLIP-B16-WIT@384 & 81.57 & 75.21 & 85.69 & 70.77 & 84.48 & 52.59 & 73.83 & 86.59 & 87.90 & 88.52 & 87.52 & 81.47 & 87.73 & 80.10 & 88.86 & 85.95 & 90.13 & \underline{90.82} & \textbf{91.89} \\
CLIP-L14-L2B-12k@336 & 90.27 & 90.03 & 89.96 & 89.43 & 92.36 & 77.25 & 90.19 & 90.81 & 92.09 & 93.54 & 92.71 & 88.44 & 92.94 & 90.16 & 92.85 & 85.85 & 93.38 & \underline{94.45} & \textbf{94.98} \\
CLIP-L14-WIT-12k@336 & 85.22 & 82.20 & 86.88 & 80.16 & 88.50 & 63.05 & 80.69 & 85.98 & 89.95 & 90.00 & 89.45 & 86.75 & 89.49 & 81.16 & 90.25 & 87.49 & 91.48 & \underline{91.72} & \textbf{92.40} \\
CLIP-H14-L2B-12k@336 & 90.24 & 89.97 & 89.72 & 89.23 & 92.37 & 75.92 & 89.91 & 84.18 & 90.25 & 92.61 & 92.09 & 87.05 & 92.54 & 89.76 & 92.32 & 87.48 & 93.28 & \textbf{94.17} & \underline{94.15} \\
\midrule
EVA2-T14-22k@336 & 81.48 & 81.09 & 82.28 & 79.42 & 85.32 & 68.40 & 79.30 & 76.86 & 75.83 & 84.64 & 80.27 & 74.37 & 81.65 & 85.46 & 83.73 & 81.77 & 86.38 & \underline{87.06} & \textbf{88.98} \\
EVA2-S14-22k@336 & 84.54 & 82.31 & 85.95 & 79.83 & 88.06 & 63.78 & 80.30 & 79.46 & 85.17 & 88.15 & 85.70 & 81.93 & 86.77 & 86.26 & 89.04 & 84.85 & 90.67 & \underline{90.98} & \textbf{92.09} \\
EVA2-B14-22k-ft22k@448 & 90.93 & 90.88 & 90.20 & 90.31 & 93.29 & 75.57 & 91.31 & 93.42 & 93.03 & 93.50 & 92.87 & 73.84 & 93.15 & 86.04 & 93.00 & 87.31 & 93.82 & \underline{94.64} & \textbf{95.43} \\
EVA2-B14-22k@448 & 87.92 & 86.67 & 88.34 & 84.99 & 91.63 & 69.67 & 85.28 & 87.19 & 90.99 & 90.31 & 90.27 & 84.03 & 90.62 & 84.90 & 91.76 & 87.55 & 93.31 & \underline{93.39} & \textbf{94.24} \\
EVA2-L14-M-ft22k@448 & 92.32 & 92.27 & 91.46 & 91.73 & 94.18 & 82.87 & 92.21 & 89.68 & 93.61 & 93.58 & 94.05 & 69.27 & 93.61 & 84.86 & 94.28 & 88.43 & 95.24 & \underline{95.63} & \textbf{96.04} \\
EVA2-L14-M@448 & 87.53 & 85.24 & 89.62 & 81.99 & 92.19 & 67.89 & 81.96 & 82.35 & 90.59 & 89.64 & 89.81 & 80.03 & 89.93 & 82.99 & 93.61 & 87.23 & 94.76 & \underline{94.77} & \textbf{95.17} \\
\midrule
BEiTv2-B16-1k & 84.29 & 82.28 & 85.24 & 79.75 & 88.06 & 60.08 & 83.18 & 59.06 & 86.28 & 84.74 & 86.71 & 64.93 & 87.09 & 66.80 & 86.73 & 82.61 & 88.52 & \underline{90.23} & \textbf{90.96} \\
\midrule

Swin-T-1k & 81.81 & 80.12 & 83.14 & 76.88 & 85.00 & 61.72 & 79.45 & 81.12 & 82.66 & 83.20 & 82.41 & 69.62 & 82.91 & 69.99 & 79.76 & 75.32 & 83.91 & \underline{87.81} & \textbf{89.10} \\
SwinV2-S-1k@256 & 82.69 & 79.60 & 84.44 & 75.90 & 87.08 & 53.25 & 82.35 & 29.68 & 83.27 & 82.48 & 86.03 & 63.58 & 86.38 & 56.52 & 86.23 & 82.56 & 87.76 & \underline{89.79} & \textbf{90.29} \\
SwinV2-B-1k@256 & 82.73 & 80.14 & 83.96 & 77.10 & 87.78 & 56.65 & 83.74 & 84.18 & 85.23 & 80.21 & 86.54 & 61.21 & 86.51 & 52.42 & 87.46 & 82.61 & 88.73 & \underline{90.00} & \textbf{90.00} \\
SwinV2-B-22k@384 & 88.21 & 88.41 & 87.80 & 87.03 & 91.82 & 65.95 & 90.49 & 61.83 & 90.77 & 90.56 & 90.49 & 80.85 & 91.65 & 75.58 & 89.15 & 84.35 & 90.48 & \underline{92.52} & \textbf{93.17} \\
SwinV2-L-22k@384 & 88.61 & 87.87 & 88.86 & 86.31 & 91.60 & 64.26 & 90.37 & 53.93 & 91.29 & 90.53 & 90.88 & 83.39 & 91.96 & 78.72 & 90.22 & 82.34 & 90.78 & \underline{93.27} & \textbf{93.95} \\

\midrule

\textbf{Average} & 85.46 & 85.69 & 86.07 & 84.18 & 89.17 & 73.37 & 85.45 & 80.93 & 87.82 & 88.11 & 88.60 & 78.10 & 88.88 & 82.37 & 87.72 & 82.63 & 89.98 & \underline{91.10} & \textbf{92.03} \\

\bottomrule
\end{tabular}
\end{table*}

Tables~\ref{tab:benchmark_fpr95_imgnetlt} and~\ref{tab:benchmark_auroc_imgnetlt} provide the corresponding ImageNet-LT results. FPR95 improves over Maha++ on every checkpoint by 0.09--10.95 pp, and \ours achieves the lowest FPR95 among the compared methods on 49 of 50 checkpoints. Although average FPR95 is higher than with ImageNet-1K calibration, the improvement over Maha++ remains comparable: 4.86 versus 4.84 pp. Thus, the benefit persists under class-imbalanced calibration.

\subsection{Additional Far-OOD Benchmarks}
\label{app:additional_farood}

\begin{table*}[t]
\centering
\caption{\textbf{Evaluation on additional far-OOD datasets.} FPR95 (\%, lower is better) on Places, SUN, and ImageNet-O (IN-O), using ImageNet-1K calibration. Bold and underlining indicate the best and second-best methods in each column. \colorbox{patchgreen}{Green} cells in the \ours row indicate improvements over Mahalanobis++.}
\label{tab:extra_farood_benchmark}
\footnotesize
\renewcommand{\arraystretch}{1.15}
\setlength{\tabcolsep}{3pt}
\begin{tabular}{lccc|c|ccc|c|ccc|c|ccc|c}
\toprule
& \multicolumn{4}{c|}{ViT-B/16} & \multicolumn{4}{c|}{CLIP ViT-B/16} & \multicolumn{4}{c|}{DeiT-3-B/16} & \multicolumn{4}{c}{EVA-02-Ti/14} \\
Method & Places & SUN & IN-O & Avg. & Places & SUN & IN-O & Avg. & Places & SUN & IN-O & Avg. & Places & SUN & IN-O & Avg. \\
\midrule
ReAct & 51.79 & 44.77 & 50.98 & 49.18 & 62.58 & 58.04 & 73.33 & 64.65 & 83.10 & 77.83 & 84.64 & 81.86 & 72.84 & 70.14 & 85.09 & 76.02 \\
fDBD & 49.35 & 44.03 & 53.86 & 49.08 & 58.03 & 54.46 & 71.47 & 61.32 & 65.17 & 62.24 & 82.54 & 69.98 & 74.57 & 74.66 & 85.44 & 78.22 \\
ViM & \underline{47.26} & \underline{37.83} & 41.58 & \textbf{42.22} & \underline{53.34} & 49.59 & 69.38 & 57.44 & \textbf{55.93} & \textbf{49.53} & \textbf{76.00} & \textbf{60.49} & \underline{64.37} & 62.71 &
\underline{80.65} & \underline{69.24} \\
NCI & \textbf{44.02} & \textbf{36.50} & 52.03 & 44.18 & 55.58 & 51.48 & 72.62 & 59.89 & 64.00 & 60.94 & 83.76 & 69.57 & 69.44 & 68.13 & 87.18 & 74.92 \\
NECO & 50.01 & 42.80 & 43.64 & 45.48 & 55.40 & \underline{48.28} & \underline{65.07} & \underline{56.25} & 64.94 & 61.08 & 84.28 & 70.10 & 65.25 & \underline{62.42} & 83.76 & 70.48 \\
NNGuide & 53.35 & 46.44 & 54.44 & 51.41 & 56.91 & 53.41 & 67.82 & 59.38 & 68.65 & 63.31 & 81.53 & 71.16 & 70.73 & 70.21 & 83.68 & 74.87 \\
KNN & 65.84 & 61.73 & 57.34 & 61.64 & 58.29 & 56.60 & 69.61 & 61.50 & 74.61 & 72.73 & 86.47 & 77.94 & 75.32 & 76.00 & 81.57 & 77.63 \\
KPCA & 76.15 & 74.20 & 71.61 & 73.99 & 70.83 & 69.05 & 73.41 & 71.10 & 74.01 & 72.72 & 87.36 & 78.03 & 79.00 & 78.31 & 82.22 & 79.84 \\ 
Maha & 52.91 & 46.76 & \underline{40.83} & 46.83 & 54.59 & 52.39 & 68.35 & 58.44 & 64.52 & 62.97 & 82.49 & 69.99 & 65.65 & 64.67 & 84.37 & 71.56 \\
\midrule
Maha++ & 56.39 & 50.47 & 40.93 & 49.26 & 55.27 & 51.20 & 67.25 & 57.91 & 63.06 & 60.87 & 80.65 & 68.19 & 64.83 & 63.21 & 82.93 & 70.32 \\
\ours & \improved53.90 & \improved45.24 & \improved\textbf{32.78} & \improved\underline{43.97} & \improved\textbf{51.85} & \improved\textbf{46.01} & \improved\textbf{57.77} & \improved\textbf{51.88} & \improved\underline{61.75}
& \improved\underline{58.41} & \improved\underline{77.13} & \improved\underline{65.76} & \improved\textbf{60.35} & \improved\textbf{57.89} & \improved\textbf{73.72} & \improved\textbf{63.99} \\
\bottomrule
\end{tabular}
\end{table*}

Table~\ref{tab:extra_farood_benchmark} extends the comparison in Section~\ref{sec:results} to Places~\citep{huang2021mos} (10{,}000 images), SUN~\citep{sundatabase} (10{,}000 images), and ImageNet-O~\citep{hendrycks2021nae} (2{,}000 images). We use ImageNet-1K calibration and the same four backbones as in the main comparison.  Each ImageNet-O results in the table is a mean over its 200 classes. Patch evidence consistently lowers FPR95 relative to Maha++ on every dataset and backbone setting. Averaged over the three datasets, the improvement is 5.29\,pp on ViT-B/16, 6.03\,pp on CLIP ViT-B/16, 2.43\,pp on DeiT-3-B/16, and 6.33\,pp on EVA-02-Ti/14. Against the strongest baselines, \ours achieves the lowest average FPR95 on CLIP ViT-B/16 and EVA-02-Ti/14, 4.37\,pp below NECO and 5.25\,pp below ViM, respectively, while ViM remains ahead on ViT-B/16 (by 1.75\,pp) and
  DeiT-3-B/16 (by 5.27\,pp), where \ours ranks second.

\subsection{Applicability without ImageNet-1K fine-tuning.}
\label{app:applicability_pretrained_backbones}

All 50 checkpoints evaluated in Section~\ref{app:extended_benchmark} are fine-tuned on ImageNet-1K. Here we evaluate whether \ours also applies to Vision Transformers without ImageNet-1k specific supervised fine-tuning. This setting is more challenging because the penultimate-layer representations have not undergone ID-specific supervised fine-tuning to improve separation between ID classes, resulting in less compact and less discriminative class-conditional feature distributions.

We evaluate across two backbones: ViT-B/16 pretrained on ImageNet-21k with supervised AugReg training (\texttt{vit\_base\_patch16\_224.augreg\_in21k}) and Self-supervised DINOv2 ViT-B/14 (\texttt{vit\_base\_patch14\_dinov2.lvd142m})~\citep{oquab2024dinov2}.

Table~\ref{tab:pretrained_backbones} shows that \ours improves average FPR95 over global-only scoring on both backbones: by 16.09\,pp on the ImageNet-21k ViT-B/16 and 4.93\,pp on DINOv2. Compared with ImageNet-1K fine-tuned (ViT-B/16) results in Table~\ref{tab:openood5_in1k_fpr_4models}, only ImageNet-21K pretrained checkpoint degrades Mahalanobis++ substantially by 14.90\,pp (27.68\% to 42.58\% ). Adding patch descriptor and scoring improves OOD performance by 16.09\,pp (42.58\% to 26.49\% ). The same is observed across Self-supervised DINOv2 evaluations. 

\begin{table}[t]
\centering
\small
\setlength{\tabcolsep}{2pt}
\renewcommand{\arraystretch}{1.15}
\caption{\textbf{OOD detection without ImageNet-1K-specific
backbone fine-tuning.} FPR95 (\%, lower is better), ImageNet-1k as ID.}  
\label{tab:pretrained_backbones}
\begin{tabular}{@{}lrrrrrr@{}}
\toprule
Method & NIN & SSB & TxT & OpO & iNat & Avg \\
\midrule
\multicolumn{7}{@{}l}{\textit{ViT-B/16, ImageNet-21k}} \\
\quad Maha++
& 56.53 & 83.29 & 25.79 & 33.63 & 13.68 & 42.58 \\
\quad \textbf{\ours}
& \textbf{36.35} & \textbf{66.69} & \textbf{9.17} & \textbf{15.27} & \textbf{5.00} & \textbf{26.49} \\
\midrule
\multicolumn{7}{@{}l}{\textit{DINOv2 ViT-B/14}} \\
\quad Maha++
& 46.99 & \textbf{63.06} & 29.17 & 18.97 & \textbf{0.84} & 31.81 \\
\quad \textbf{\ours}
& \textbf{42.73} & 70.25 & \textbf{5.12} & \textbf{15.45} & 0.86 & \textbf{26.88} \\
\bottomrule
\end{tabular}
\end{table}

\subsection{Applicability to CNN-based backbones.}
\label{app:applicability_cnn}

Although \ours is primarily proposed for Vision Transformers, whose final layer outputs one embedding per image patch token, we adapt it to CNN architectures. A CNN exposes the same structure as its last spatial feature map: each of the $H\times W$ grid is a $d$-dimensional embedding of a local image region, i.e., a patch representation in the sense of Section~\ref{sec:patch_representation}. We therefore apply \ours to CNNs without changing the detector. Each grid-location of the final-layer feature map is considered as a patch token, and the classifier's pre-logit feature is considered as global embedding $\mathbf z_{\mathrm g}(x)$.

For ResNet-50~\citep{he2016deep}, the last stage outputs a $2048\times7\times7$ map after the final ReLU. The global embedding is its spatial average (the pooled feature the classifier uses), and the patch embedding is the channel-wise max over the $49$ positions, i.e., global max pooling. Unlike ViTs, ConvNeXt~\citep{liu2022convnet} applies its LayerNorm \emph{after} pooling. For ConvNeXt-B we take the classifier's pre-logit feature as the global embedding. For the patch embedding, we apply the same head LayerNorm to each of the $7\times7$ positions of the $1024$-channel map and then apply the channel-wise max pooling. Both global and patch descriptors are $\ell_2$-normalized, each gets class means and a tied covariance fitted on the full ImageNet-1K training set, and the two scores are aggregated (Eq.~\ref{eq:score}). We use the timm checkpoints \texttt{resnet50.tv\_in1k} and \texttt{convnext\_base.fb\_in22k\_ft\_in1k}.

Table~\ref{tab:cnn_backbones} shows that our patch descriptor also complements global evidence in CNNs and  outperforms patch-level anomaly detectors proposed on CNN. On ConvNeXt-B, \ours reduces average FPR95 from 23.92\% to 18.01\% (5.91\,pp) and improves every OOD dataset. On ResNet-50, \ours improves average FPR95 by 1.41\,pp (53.19\% to 51.78\%). 

\begin{table}[t]
\centering
\small
\setlength{\tabcolsep}{2pt}
\renewcommand{\arraystretch}{1.15}
\caption{\textbf{Applying global--patch scoring to CNN backbones.}
  FPR95 (\%, lower is better). ImageNet-1K as ID.}  
\label{tab:cnn_backbones}
\begin{tabular}{@{}lrrrrrr@{}}
\toprule
Method & NIN & SSB & TxT & OpO & iNat & Avg \\
\midrule
\multicolumn{7}{@{}l}{\textit{ResNet-50}} \\
\quad PatchCore~\citep{RothEtAl2022}
& 96.82 & 98.84 & 94.11 & 95.89 & 99.00 & 96.93 \\
\quad PaDiM~\citep{defard2021padim}
& 97.59 & 98.85 & 96.34 & 97.30 & 98.32 & 97.68 \\
\quad Maha++
& \textbf{74.15} & 89.73 & 5.10 & 46.63 & 50.36 & 53.19 \\
\quad \textbf{\ours}
& 74.51 & \textbf{88.51} & \textbf{4.92} & \textbf{45.57} & \textbf{45.40} & \textbf{51.78} \\
\midrule
\multicolumn{7}{@{}l}{\textit{ConvNeXt-B}} \\
\quad PatchCore~\citep{RothEtAl2022}
& 86.17 & 78.23 & 97.13 & 83.26 & 86.35 & 86.23 \\
\quad PaDiM~\citep{defard2021padim}
& 97.13 & 97.33 & 98.24 & 96.57 & 94.21 & 96.69 \\
\quad Maha++ 
& 30.05 & 54.53 & 22.77 & 9.80 & 2.43 & 23.92 \\
\quad \textbf{\ours}
& \textbf{22.97} & \textbf{50.36} & \textbf{8.20} & \textbf{6.55} & \textbf{1.97} & \textbf{18.01} \\
\bottomrule
\end{tabular}
\end{table}

\subsection{Statistical Tests}
\label{app:statistical_tests}

\begin{table*}[t]
\centering
\caption{\textbf{Statistical significance of patch contribution.} FPR95 (\%, lower is better) with ImageNet-1K calibration. Each ``+ Patch'' row is compared with the preceding global-only baseline. Subscripts report standard deviations from 2,000 paired bootstrap replicates. Superscripts indicate significant differences after Holm correction within each backbone: $^{\ast}p<0.05$, $^{\ast\ast}p<0.01$, and $^{\ast\ast\ast}p<0.001$.}
\label{tab:significance_patch_contribution}
\small
\setlength{\tabcolsep}{3pt}
\renewcommand{\arraystretch}{1.15}
\begin{tabular}{lcccccc}
\toprule
Method & SSB & NIN & iNat & TxT & OpO & Avg. \\
\midrule
\multicolumn{7}{@{}l}{\textit{ViT-B/16}} \\
\quad Maha & 57.97$_{\pm.36}$ & 31.87$_{\pm.60}$ & 2.12$_{\pm.15}$ & 20.35$_{\pm.60}$ & 12.83$_{\pm.36}$ & 25.03$_{\pm.27}$ \\
\quad\quad + Patch & 54.04$^{\ast\ast\ast}_{\pm.34}$ & 25.77$^{\ast\ast\ast}_{\pm.60}$ & 2.29$_{\pm.16}$ & 10.47$^{\ast\ast\ast}_{\pm.45}$ & 11.74$^{\ast\ast\ast}_{\pm.32}$ & 20.86$^{\ast\ast\ast}_{\pm.24}$ \\
\quad Maha++ & 62.37$_{\pm.39}$ & 36.09$_{\pm.71}$ & 3.55$_{\pm.19}$ & 20.47$_{\pm.62}$ & 15.92$_{\pm.42}$ & 27.68$_{\pm.33}$ \\
\quad\quad + Patch (\ours) & 56.06$^{\ast\ast\ast}_{\pm.34}$ & 27.80$^{\ast\ast\ast}_{\pm.59}$ & 3.21$_{\pm.19}$ & 10.47$^{\ast\ast\ast}_{\pm.44}$ & 13.12$^{\ast\ast\ast}_{\pm.36}$ & 22.13$^{\ast\ast\ast}_{\pm.25}$ \\
\midrule
\multicolumn{7}{@{}l}{\textit{CLIP ViT-B/16}} \\
\quad Maha & 73.21$_{\pm.42}$ & 59.30$_{\pm.73}$ & 12.91$_{\pm.43}$ & 41.22$_{\pm.89}$ & 25.58$_{\pm.51}$ & 42.45$_{\pm.46}$ \\
\quad\quad + Patch & 72.09$^{\ast\ast\ast}_{\pm.36}$ & 53.60$^{\ast\ast\ast}_{\pm.74}$ & 10.50$^{\ast\ast\ast}_{\pm.36}$ & 24.73$^{\ast\ast\ast}_{\pm.66}$ & 20.23$^{\ast\ast\ast}_{\pm.45}$ & 36.23$^{\ast\ast\ast}_{\pm.36}$ \\
\quad Maha++ & 69.13$_{\pm.39}$ & 53.89$_{\pm.70}$ & 10.32$_{\pm.34}$ & 35.47$_{\pm.87}$ & 23.15$_{\pm.49}$ & 38.39$_{\pm.41}$ \\
\quad\quad + Patch (\ours) & 67.64$^{\ast\ast\ast}_{\pm.37}$ & 46.93$^{\ast\ast\ast}_{\pm.75}$ & 8.17$^{\ast\ast\ast}_{\pm.29}$ & 17.97$^{\ast\ast\ast}_{\pm.59}$ & 17.43$^{\ast\ast\ast}_{\pm.40}$ & 31.63$^{\ast\ast\ast}_{\pm.33}$ \\
\bottomrule
\end{tabular}
\end{table*}

In Table~\ref{tab:significance_patch_contribution}, we assess the patch contribution to Maha++ using a paired bootstrap ($B{=}2000$) for ViT-B/16 and CLIP ViT-B/16. In each bootstrap replicate, ID and OOD images are resampled with replacement, and both detectors are evaluated on the same resampled images. The table reports bootstrap standard deviations and Holm-adjusted significance per backbone. Maha with patch augmentation improves FPR95 in 9 of 10 evaluation settings, with statistically significant improvements in 9. Similarly, \ours improves FPR95 across all 10 settings, with statistically significant improvements in 9.
Adding the patch score reduces average FPR95 by 5.55 pp and 6.76 pp, respectively, with $p<0.001$ for both averages. Improvements are significant on four of five OOD datasets for ViT-B/16 and all five for CLIP ViT-B/16.

\section{Additional Ablations}
\label{app:additional_ablations}

\subsection{Sensitivity of Fusion Weights}
\label{app:fusion_weights}

Section~\ref{sec:patch_analysis} compares score aggregation rules with equal branch weights. Here, we vary the relative contribution of the patch score:
\[
\mathcal S_\alpha(x)
=s_{\mathrm g}(x)+\alpha s_{\mathrm p}(x),
\]
where $\alpha=0$ recovers global Mahalanobis++ and $\alpha=1$ corresponds to \ours.

\begin{figure}[t]
  \centering
  \includegraphics[width=\columnwidth]{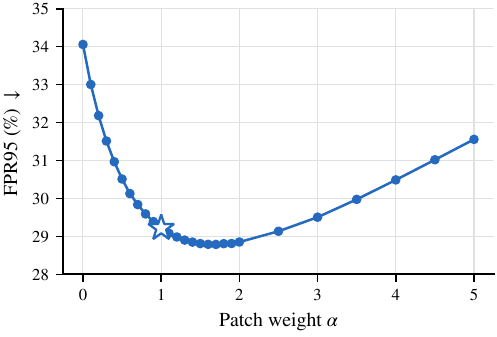}
  \caption{\textbf{Sensitivity to patch-score weight.}
  Mean FPR95(\%, lower is better) over five OOD datasets and 50 checkpoints with ImageNet-1K calibration.
  At $\alpha=0$, only the global branch contributes; the hollow star at $\alpha=1$ marks the equal-weight fusion used by \ours.}
  \label{fig:fusion-weight}
\end{figure}

Figure~\ref{fig:fusion-weight} averages FPR95 over 50 checkpoints under ImageNet-1K calibration. FPR95 decreases from 34.06\% at $\alpha=0$ to 29.22\% at $\alpha=1$. Increasing the weight to $\alpha=2$ gives a further 0.37 pp reduction. Further weighting of the patch score worsens performance. Equal weighting captures most of the observed gain without tuning on OOD data.

We also examine branch scales under covariance regularization. For an auxiliary Gaussian model with precision $w_b\widetilde\Sigma_b^{-1}$ and fixed calibration class assignments, the fitted scale is
\[
\kappa_b =
\frac{\operatorname{tr}(\widetilde\Sigma_b^{-1}\Sigma_b)}{D},
\qquad
w_b^*=\frac{1}{\kappa_b},
\]
where $\Sigma_b$ and $\widetilde\Sigma_b$ denote the empirical and Ledoit--Wolf-regularized covariance matrices, respectively.

Table~\ref{tab:fusion_ablation} shows that the ratio of the branch scales is near 1 ($1.0019$). A common positive rescaling of the two scores preserves their ranking, so only the relative scale affects AUROC and FPR95. Across the other evaluated checkpoints, this ratio ranges from $1.0004$ to $1.0054$, with a median of $1.0020$. These diagnostics indicate similar branch scales; they do not establish that equal weights optimize OOD detection.

\begin{table}[H]
\centering
\small
\setlength{\tabcolsep}{5pt}
\caption{\textbf{Covariance-based diagnostics of relative branch scales.} ViT-B/16 with ImageNet-1K calibration.
$\delta_b$ is the Ledoit--Wolf shrinkage intensity; $\kappa_b=\operatorname{tr} (\widetilde\Sigma_b^{-1}\hat\Sigma_b)/D$ measures empirical residual variance under the regularized precision. The auxiliary Gaussian scale estimate is $w_b^*=1/\kappa_b$, with calibration class assignments fixed. The final column compares the estimated global and patch scales.}
\label{tab:fusion_ablation}
\begin{tabular}{lcccc}
  \toprule
  Branch & $\delta_b$ & $\kappa_b$ & $w_b^*$ & $w_{\mathrm g}^*/w_{\mathrm p}^*$ \\
  \midrule
  Global, $\mathrm g$ & $1.23\times10^{-3}$ & 0.99795 & 1.00205 & \multirow{2}{*}{\textbf{1.0019}} \\
  Patch, $\mathrm p$ & $2.75\times10^{-4}$ & 0.99984 & 1.00016 & \\
  \bottomrule
\end{tabular}
\end{table}

\subsection{Additional Gaussianity Diagnostics.}
\label{app:gaussianity}

\begin{table}[t]
\centering
\caption{\textbf{Gaussianity of within-class residuals for global
and patch representations.} ImageNet-1K ID.}
\label{tab:gaussianity_1k_global_patchmax_clip}
\small
\setlength{\tabcolsep}{2pt}
\renewcommand{\arraystretch}{1.05}
\begin{tabular}{@{}lccccc@{}}
\toprule
& \multicolumn{2}{c}{Global}
& \multicolumn{2}{c}{Patch}
& \makecell{Ideal} \\
\cmidrule(lr){2-3}
\cmidrule(lr){4-5}
Metric & Raw & $\ell_2$ & Raw & $\ell_2$
& Gaussian \\
\midrule
\multicolumn{6}{@{}l}{\textbf{CLIP ViT-B/16}} \\
Abs. skew $\downarrow$
& 0.022 & 0.018 & 0.012 & 0.012 & 0 \\
Abs. excess kurt. $\downarrow$
& 1.924 & 1.287 & 0.214 & 0.137 & 0 \\
Mardia ratio $\rightarrow 1$
& 1.619 & 1.408 & 1.056 & 1.032 & 1 \\
\bottomrule
\end{tabular}
\end{table}

\begin{figure}[t]
\centering
\includegraphics[width=\columnwidth]{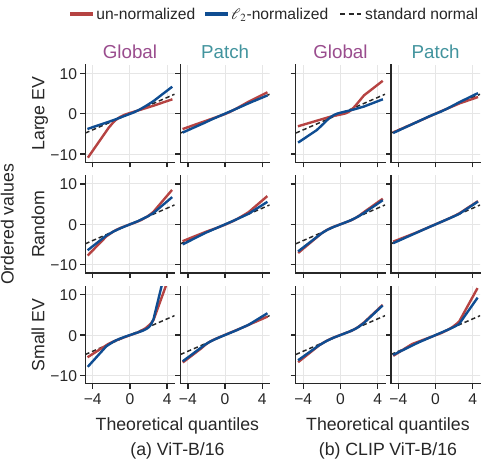}
\caption{\textbf{Gaussian Q--Q plots of within-class global and patch residuals.}
ImageNet-1K calibration; (a) ViT-B/16 and (b) CLIP ViT-B/16. Columns show global and patch descriptors.
Rows show projections onto the leading covariance eigenvector (Large EV), randomly selected eigenvector (Random), and the smallest non-degenerate covariance eigenvector (Small EV). Standardized empirical quantiles are plotted against standard-normal quantiles. Red: raw features; blue: $\ell_2$-normalized features; dashed black: the standard-normal reference. Departures from the reference reveal non-Gaussian shape
or tail behavior in the displayed projection.}
\label{fig:qq_gaussianity_lt}
\end{figure}

Following the analysis in Section~\ref{sec:patch_analysis}, Figure~\ref{fig:qq_gaussianity_lt} compares standardized residual projections with standard-normal quantiles across large, random, and the small eigenvectors. Curves close to the reference line indicate approximately Gaussian behavior in that projection. Patch residuals generally follow the normal reference more closely than global residuals, particularly in the leading directions. Tail departures remain in some projections, including the smallest-variance direction of CLIP ViT-B/16. Additionally, $\ell_2$-normalized patch residual is more aligned and reduces the heavy-tails of un-normalized patch representation. 

\section{Computational Cost and Overhead}
\label{app:computational_cost}

We evaluate computational efficiency using ViT-B/16 on ImageNet-1K with an NVIDIA RTX A5000 GPU. As shown in Table~\ref{tab:overhead}, \ours incurs only 1.9\% inference overhead over the backbone and
0.7\% over global-only Maha++, while reducing FPR95 from 27.7\% to 22.1\%. At batch size 256, \ours maintains a throughput of 319 images/s. Offline calibration takes 9.6 s using cached training
features, excluding the shared forward pass for feature extraction. Moreover, \ours requires only 10.4 MB of storage, compared with 5.2 MB for Maha++ and 3.67 GB for a full KNN feature bank.
These results demonstrate improved OOD detection with minimal computational overhead and storage requirements.

\begin{table}[t]
\centering
\caption{\textbf{Calibration, storage, and inference costs.}
  ViT-B/16 with ImageNet-1K calibration. (a) Offline calibration time uses cached FP64 features, excluding backbone feature extraction. (b) End-to-end batch latency and throughput using FP32
  inference with batch size 256. FPR95 (\%, lower is better) is averaged over the five
  OpenOOD datasets. The backbone-only row provides the inference-cost reference.}
\label{tab:overhead}
\small
\setlength{\tabcolsep}{5pt}

\textbf{(a) Offline calibration}
\vspace{3pt}

\begin{tabular}{lcc}
\toprule
Method & Time (s) & Storage \\
\midrule
KNN & -- & 3.67 GB \\
Maha++ & 4.9 & 5.2 MB \\
\textbf{\ours} & 9.6 & 10.4 MB \\
\bottomrule
\end{tabular}

\vspace{8pt}
\textbf{(b) Online inference}
\vspace{3pt}

\setlength{\tabcolsep}{2pt}
\begin{tabular}{lccc}
\toprule
Method & Latency (ms) & Throughput (img/s) & FPR95 \\
\midrule
Backbone & 787.5 & 325 & -- \\
Maha++ & 796.7 & 321 & 27.7 \\
\textbf{\ours} & 802.5 & 319 & 22.1\\
\bottomrule
\end{tabular}

\vspace{3pt}
\end{table}

\section{Implementation Details}
\label{sec:implementation}

\textbf{Setup and notation.}
We explain each method's implementation, using frozen
\texttt{timm} checkpoints and the calibration set $\mathcal D$. The raw global descriptor is
$f_{\mathrm g}(x)=\mathbf z_{\mathrm g}(x)\in\mathbb R^d$; $f_{\mathrm p}(x)$
is the patch-max descriptor, and $z_{\mathrm g}(x),z_{\mathrm p}(x)$ are their
$\ell_2$-normalised versions. Let
$\ell(x)=Wf_{\mathrm g}(x)+\mathbf b$, $\pi(x)=\mathrm{softmax}(\ell(x))$,
and $\hat c=\arg\max_c\ell_c(x)$. We write $w_c$ for row $c$ of $W$ and
$\bar\mu$ for the mean training global feature. Higher scores indicate ID inputs.

\textbf{Calibration.}
Statistics use the full ID training set unless specified otherwise
(1{,}281{,}167 images for ImageNet-1K); its 50{,}000 validation images form
the ID test set. 

\textbf{Gaussian notation.}
For a descriptor $v$, write
\[
    d_c(v)=(v-\hat\mu_c)^\top\Lambda(v-\hat\mu_c),
\]
where $\hat\mu_c$ is its class mean and $\Lambda$ is the tied precision.
Each method fits these statistics in its own descriptor space, with the
covariance estimator specified below.

\textbf{\ours (ours).}
Combines independent Mahalanobis confidence scores from normalized global
and patch-max descriptors:
\[
    \begin{aligned}
        \mathcal S_{\mathrm{\ours}}(x)
        &=s_{\mathrm g}(x)+s_{\mathrm p}(x),\\
        s_b(x)&=-\min_c r_{c,b}(x)^\top
        \widetilde\Sigma_b^{-1}r_{c,b}(x),
        \quad b\in\{\mathrm g,\mathrm p\}.
    \end{aligned}
\]
Here $r_{c,b}(x)=z_b(x)-\hat\mu_{c,b}$. We fit
$\widetilde\Sigma_b$ with Ledoit--Wolf shrinkage~\cite{ledoit2004well}, independently on each
branch's class-centered training descriptors.  Both descriptors can be extracted in one forward pass. Both $\ell_2$ normalizations use $\epsilon=10^{-10}$. Class minima are independent, and score fusion
uses no standardization or learned weights. We store two $d\times d$ precision matrices.

\textbf{Maha}~\cite{lee2018simple}.
Measures proximity to the nearest class-conditional Gaussian in raw feature space:
\[
    \mathcal S_{\mathrm{Maha}}(x)=-\min_c d_c(f_{\mathrm g}(x)).
\]
We fit class means and a tied within-class covariance.

\textbf{Maha++}~\cite{mueller2025mahalanobisPP}.
Removes feature-magnitude dependence before Mahalanobis scoring:
\[
    \mathcal S_{\mathrm{Maha++}}(x)=-\min_c d_c(z_{\mathrm g}(x)).
\]

\textbf{rMaha}~\cite{ren2021simple}.
Adjusts class-conditional confidence by a class-independent background distance:
\[
    \mathcal S_{\mathrm{rMaha}}(x)
    =-\min_c d_c(f_{\mathrm g}(x))+d_0(f_{\mathrm g}(x)).
\]
The background distance is
$d_0(v)=(v-\hat\mu_0)^\top\hat\Sigma_0^{+}(v-\hat\mu_0)$.

\textbf{rMaha++}~\cite{ren2021simple}.
Applies relative Mahalanobis scoring to normalised features:
\[
    \mathcal S_{\mathrm{rMaha++}}(x)
    =-\min_c d_c(z_{\mathrm g}(x))+d_0(z_{\mathrm g}(x)).
\]
We refit both the class-conditional and background Gaussians on
$\ell_2$-normalised training features.

\textbf{MSP}~\cite{hendrycks2017baseline}.
Uses the largest class probability as confidence:
\[
    \mathcal S_{\mathrm{MSP}}(x)=\max_c\pi_c(x).
\]
We apply softmax to the checkpoint logits at unit temperature.

\textbf{MaxLogit}~\cite{hendrycks2022scaling}.
Uses the strongest unnormalised classifier response:
\[
    \mathcal S_{\mathrm{MaxLogit}}(x)=\max_c\ell_c(x).
\]
We use the frozen classifier's unmodified logits.

\textbf{KL-Matching}~\cite{hendrycks2022scaling}.
Compares the predicted probability vector with class-specific probability templates:
\[
    \mathcal S_{\mathrm{KL}}(x)
    =-\min_c\mathrm{KL}(\pi(x)\,\|\,\bar\pi_c).
\]
We compute each $\bar\pi_c$ by averaging training softmax vectors with
true label $c$.

\textbf{Energy}~\cite{liu2020energy}.
Aggregates all logits into an unnormalised confidence score:
\[
    \mathcal S_{\mathrm{Energy}}(x)
    =T\log\sum_c\exp(\ell_c(x)/T).
\]
We fix $T=1$ and write $\mathcal E(a)=\log\sum_c\exp(a_c)$ for this
function of arbitrary logits $a$.

\textbf{GEN}~\cite{liu2023gen}.
Uses negative generalised entropy of the largest predicted probabilities:
\[
    \mathcal S_{\mathrm{GEN}}(x)
    =-\sum_{j=1}^{K_{\mathrm G}}
    \pi_{(j)}(x)^\gamma(1-\pi_{(j)}(x))^\gamma.
\]
Probabilities are sorted in descending order. We set $K_{\mathrm G}=100$
and $\gamma=0.1$.

\textbf{ODIN}~\cite{liang2018enhancing}.
Combines temperature scaling with an input perturbation that increases confidence:
\[
    \begin{aligned}
        \mathcal S_{\mathrm{ODIN}}(x)
        &=\max_c[\mathrm{softmax}(\ell(\tilde x)/T)]_c,\\
        \tilde x&=x-\frac{\varepsilon}{\sigma}\,
        \mathrm{sign}\!\left(\nabla_x
        \mathrm{CE}(\ell(x)/T,\hat c)\right).
    \end{aligned}
\]
We use $T=1000$ and pixel-space $\varepsilon=0.0014$; division by the
checkpoint's per-channel normalisation standard deviation $\sigma$
rescales the perturbation.

\textbf{ReAct}~\cite{sun2021react}.
Clips large activations before computing energy confidence:
\[
    \mathcal S_{\mathrm{ReAct}}(x)
    =\mathcal E\!\left(W\min(f_{\mathrm g}(x),\tau_{\mathrm R})+\mathbf b\right).
\]
We set $\tau_{\mathrm R}$ to the 0.99 quantile of training activations
pooled over samples and feature dimensions.

\textbf{SCALE}~\cite{xu2024scaling}.
Rescales all activations using the relative contribution of their largest values:
\[
    \begin{aligned}
        r_p(v)&=\frac{\sum_{j=1}^{d}v_j}
        {\sum_{j\in\mathcal I_{k(p)}(v)}v_j},\\
        \mathcal S_{\mathrm{SCALE}}(x)
        &=\mathcal E\!\left(W e^{r_p(f_{\mathrm g}(x))}
        f_{\mathrm g}(x)+\mathbf b\right).
    \end{aligned}
\]
Here $\mathcal I_k(v)$ indexes the $k$ largest coordinates. We use
$k(p)=d-\mathrm{round}(pd/100)$ with fixed percentile $p=85$.

\textbf{AdaSCALE}~\cite{regmi2026adascale}.
Adapts SCALE's percentile to the activation shift caused by an input perturbation:
\[
    \begin{aligned}
        p(x)&=p_{\min}+[1-F_{Q'}(Q'(x))](p_{\max}-p_{\min}),\\
        \mathcal S_{\mathrm{AdaSCALE}}(x)
        &=\mathcal E\!\left(W e^{r^+_{p(x)}(x)}
        f_{\mathrm g}(x)+\mathbf b\right).
    \end{aligned}
\]
Here $r^+_p(x)=r_p(\max\{f_{\mathrm g}(x),0\})$ and $Q'$ combines shifts
in top activations with a correction from positive perturbed activations.
We use the A-variant with $[p_{\min},p_{\max}]=[75,85]$, $k_1=1$,
$k_2=5$, and $\lambda=10$. We perturb the 5\% of pixels with smallest
predicted-logit gradient magnitude by $0.5\,\mathrm{sign}(\nabla)$.

\textbf{ViM}~\cite{wang2022vim}.
Combines logit confidence with distance from a principal feature subspace:
\[
    \mathcal S_{\mathrm{ViM}}(x)
    =\mathcal E(\ell(x))
    -\alpha\|P^\perp(f_{\mathrm g}(x)-u)\|_2.
\]
We set $u=-W^+\mathbf b$ and fit the covariance of training
$f_{\mathrm g}-u$. The retained dimension is 512 for $768\le d<2048$,
1000 for $d\ge2048$, and $d/2$ otherwise; $P^\perp$ projects onto the
remaining subspace. We set $\alpha$ to the mean training max-logit
divided by the mean training residual norm.

\textbf{NECO}~\cite{neco2024}.
Weights classifier confidence by the fraction of feature norm retained in a principal subspace:
\[
    \mathcal S_{\mathrm{NECO}}(x)
    =\frac{\|\mathrm{PCA}_{q}(v(x))\|_2}{\|v(x)\|_2}
    \max_c\ell_c(x).
\]
We standardise $f_{\mathrm g}$ to $v$ using training statistics and fit
PCA with $q=100$. Following the reference code, the denominator uses
$\|f_{\mathrm g}(x)\|_2$ for DeiT and Swin.

\textbf{NCI}~\cite{liu2025detecting}.
Combines alignment with the predicted class weight and feature magnitude:
\[
    \mathcal S_{\mathrm{NCI}}(x)
    =\frac{\langle w_{\hat c},f_{\mathrm g}(x)-\bar\mu\rangle}
    {\|f_{\mathrm g}(x)-\bar\mu\|_2}
    +\alpha\|f_{\mathrm g}(x)\|_1.
\]
We estimate $\bar\mu$ on the full training set and fix $\alpha=10^{-4}$.

\textbf{fDBD}~\cite{liu2024fast}.
Normalises average distance to classifier decision boundaries by feature distance from the training mean:
\[
    \mathcal S_{\mathrm{fDBD}}(x)
    =\frac{1}{(C-1)\|f_{\mathrm g}(x)-\bar\mu\|_2}
    \sum_{c\ne\hat c}
    \frac{|\ell_{\hat c}(x)-\ell_c(x)|}{\|w_{\hat c}-w_c\|_2}.
\]
We use all competing classes and the full training mean; no
hyperparameter is tuned.

\textbf{NNGuide}~\cite{park2023nearest}.
Guides energy confidence using similarities to confident ID examples:
\[
    \begin{aligned}
        a_i(x)&=\mathcal S_{\mathrm{Energy}}(x_i)
        z_{\mathrm g}(x_i)^\top z_{\mathrm g}(x),\\
        \mathcal S_{\mathrm{NNGuide}}(x)
        &=\mathcal S_{\mathrm{Energy}}(x)
        \frac{1}{k}\sum_{i\in\mathcal N_k(x)}a_i(x).
    \end{aligned}
\]
We sample a bank containing 1\% of training images and set $k=10$;
$\mathcal N_k(x)$ contains the largest confidence-weighted similarities.

\textbf{KNN}~\cite{sun2022knn}.
Uses distance to the $K$-th nearest normalised training feature as OOD evidence:
\[
    \mathcal S_{\mathrm{KNN}}(x)
    =-\|z_{\mathrm g}(x)-z_{\mathrm g,(K)}(x)\|_2^2.
\]
Here $z_{\mathrm g,(K)}(x)$ is the $K$-th neighbour of the query. We use
$K=1000$ for class-balanced ImageNet-1k and  $K=5$ for long-tailed ImageNet-LT. We applied an exact \texttt{faiss} index over all training features,
retaining its squared-distance convention.

\textbf{KPCA}~\cite{fang2024kpcaood}.
Uses reconstruction error after mapping normalised features into a kernel feature space:
\[
    \mathcal S_{\mathrm{KPCA}}(x)
    =-\|(I-U_qU_q^\top)(\Phi(z_{\mathrm g}(x))-\mu_\Phi)\|_2.
\]
We use CoRP with 4096 Gaussian random Fourier features and $\gamma=3$.
The mapped training mean is $\mu_\Phi$; $U_q$ retains the leading
components explaining 50\% of training variance.

\textbf{Computing Infrastructure.}
Unless otherwise stated, all experiments are performed on machine equipped with NVIDIA A100 GPUs.

\subsection{Model Checkpoints}
\begin{table*}[htb]
\centering
\caption{\textbf{Exact pretrained checkpoints used in the benchmark.} Each abbreviated model name maps to its \texttt{timm} checkpoint identifier.}
\label{tab:checkpoint_mapping}
\small
\setlength{\tabcolsep}{4pt}
\begin{tabular}{ll}
\toprule
Name & \texttt{timm} checkpoint \\
\midrule
DeiT-T16-1k & \texttt{deit\_tiny\_patch16\_224.fb\_in1k} \\
DeiT3-S16-1k@384 & \texttt{deit3\_small\_patch16\_384.fb\_in1k} \\
DeiT3-S16-22k@384 & \texttt{deit3\_small\_patch16\_384.fb\_in22k\_ft\_in1k} \\
DeiT3-B16-1k & \texttt{deit3\_base\_patch16\_224.fb\_in1k} \\
DeiT3-B16-1k@384 & \texttt{deit3\_base\_patch16\_384.fb\_in1k} \\
DeiT3-B16-22k & \texttt{deit3\_base\_patch16\_224.fb\_in22k\_ft\_in1k} \\
DeiT3-B16-22k@384 & \texttt{deit3\_base\_patch16\_384.fb\_in22k\_ft\_in1k} \\
DeiT3-L16-1k@384 & \texttt{deit3\_large\_patch16\_384.fb\_in1k} \\
DeiT3-L16-22k@384 & \texttt{deit3\_large\_patch16\_384.fb\_in22k\_ft\_in1k} \\
\midrule
ViT-T16-21k & \texttt{vit\_tiny\_patch16\_224.augreg\_in21k\_ft\_in1k} \\
ViT-T16-21k@384 & \texttt{vit\_tiny\_patch16\_384.augreg\_in21k\_ft\_in1k} \\
ViT-S16-1k & \texttt{vit\_small\_patch16\_224.augreg\_in1k} \\
ViT-S16-1k@384 & \texttt{vit\_small\_patch16\_384.augreg\_in1k} \\
ViT-S16-21k & \texttt{vit\_small\_patch16\_224.augreg\_in21k\_ft\_in1k} \\
ViT-S16-21k@384 & \texttt{vit\_small\_patch16\_384.augreg\_in21k\_ft\_in1k} \\
ViT-B8-21k & \texttt{vit\_base\_patch8\_224.augreg\_in21k\_ft\_in1k} \\
ViT-B8-21k-AR2 & \texttt{vit\_base\_patch8\_224.augreg2\_in21k\_ft\_in1k} \\
ViT-B16-1k & \texttt{vit\_base\_patch16\_224.augreg\_in1k} \\
ViT-B16-1k@384 & \texttt{vit\_base\_patch16\_384.augreg\_in1k} \\
ViT-B16-21k/ViT-B16 & \texttt{vit\_base\_patch16\_224.augreg\_in21k\_ft\_in1k} \\
ViT-B16-21k-AR2 & \texttt{vit\_base\_patch16\_224.augreg2\_in21k\_ft\_in1k} \\
ViT-B16-21k-MIIL & \texttt{vit\_base\_patch16\_224\_miil.in21k\_ft\_in1k} \\
ViT-B16-21k-orig & \texttt{vit\_base\_patch16\_224.orig\_in21k\_ft\_in1k} \\
ViT-B16-21k-orig@384 & \texttt{vit\_base\_patch16\_384.orig\_in21k\_ft\_in1k} \\
ViT-B16-21k@384 & \texttt{vit\_base\_patch16\_384.augreg\_in21k\_ft\_in1k} \\
ViT-L16-21k & \texttt{vit\_large\_patch16\_224.augreg\_in21k\_ft\_in1k} \\
ViT-L16-21k@384 & \texttt{vit\_large\_patch16\_384.augreg\_in21k\_ft\_in1k} \\
ViT-L32-21k-orig@384 & \texttt{vit\_large\_patch32\_384.orig\_in21k\_ft\_in1k} \\
\midrule
CLIP-B16-L2B & \texttt{vit\_base\_patch16\_clip\_224.laion2b\_ft\_in1k} \\
CLIP-B16-L2B-12k & \texttt{vit\_base\_patch16\_clip\_224.laion2b\_ft\_in12k\_in1k} \\
CLIP-B16-L2B-12k@384 & \texttt{vit\_base\_patch16\_clip\_384.laion2b\_ft\_in12k\_in1k} \\
CLIP-B16-L2B@384 & \texttt{vit\_base\_patch16\_clip\_384.laion2b\_ft\_in1k} \\
CLIP-B16-WIT & \texttt{vit\_base\_patch16\_clip\_224.openai\_ft\_in1k} \\
CLIP-B16-WIT-12k@384 & \texttt{vit\_base\_patch16\_clip\_384.openai\_ft\_in12k\_in1k} \\
CLIP-B16-WIT@384 & \texttt{vit\_base\_patch16\_clip\_384.openai\_ft\_in1k} \\
CLIP-L14-L2B-12k@336 & \texttt{vit\_large\_patch14\_clip\_336.laion2b\_ft\_in12k\_in1k} \\
CLIP-L14-WIT-12k@336 & \texttt{vit\_large\_patch14\_clip\_336.openai\_ft\_in12k\_in1k} \\
CLIP-H14-L2B-12k@336 & \texttt{vit\_huge\_patch14\_clip\_336.laion2b\_ft\_in12k\_in1k} \\
\midrule
EVA2-T14-22k@336 & \texttt{eva02\_tiny\_patch14\_336.mim\_in22k\_ft\_in1k} \\
EVA2-S14-22k@336 & \texttt{eva02\_small\_patch14\_336.mim\_in22k\_ft\_in1k} \\
EVA2-B14-22k-ft22k@448 & \texttt{eva02\_base\_patch14\_448.mim\_in22k\_ft\_in22k\_in1k} \\
EVA2-B14-22k@448 & \texttt{eva02\_base\_patch14\_448.mim\_in22k\_ft\_in1k} \\
EVA2-L14-M-ft22k@448 & \texttt{eva02\_large\_patch14\_448.mim\_m38m\_ft\_in22k\_in1k} \\
EVA2-L14-M@448 & \texttt{eva02\_large\_patch14\_448.mim\_m38m\_ft\_in1k} \\
\midrule
BEiTv2-B16-1k & \texttt{beitv2\_base\_patch16\_224.in1k\_ft\_in1k} \\
\midrule 

Swin-T-1k & \texttt{swin\_tiny\_patch4\_window7\_224.ms\_in1k} \\
SwinV2-S-1k@256 & \texttt{swinv2\_small\_window16\_256.ms\_in1k} \\
SwinV2-B-1k@256 & \texttt{swinv2\_base\_window16\_256.ms\_in1k}\\
SwinV2-B-22k@384 & \texttt{swinv2\_base\_window12to24\_192to384.ms\_in22k\_ft\_in1k} \\
SwinV2-L-22k@384 & \texttt{swinv2\_large\_window12to24\_192to384.ms\_in22k\_ft\_in1k} \\
\bottomrule
\end{tabular}
\end{table*}

Model checkpoint names and the corresponding names used are shown in Table~\ref{tab:checkpoint_mapping}.

\end{document}